\pdfoutput=1
\documentclass{article}

\usepackage{microtype}
\usepackage{graphicx}
\usepackage{booktabs}
\usepackage{multirow}
\usepackage[table]{xcolor}
\definecolor{dprow}{HTML}{EBF3FA}
\usepackage{enumitem}
\usepackage{tabularx}
\usepackage{placeins}

\usepackage[hyperfootnotes=false]{hyperref}

\usepackage[preprint]{preprint}
\hypersetup{pdfsubject={Preprint}}
\makeatletter
\renewcommand{\icmlcorrespondingauthor}[2]{\gdef\icmlcorrespondingauthor@text{#1}}
\makeatother

\usepackage{amsmath}
\usepackage{amssymb}
\usepackage{mathtools}
\usepackage{amsthm}
\usepackage[capitalize,noabbrev]{cleveref}

\graphicspath{{figures/}}
\theoremstyle{plain}
\newtheorem{theorem}{Theorem}
\newtheorem{proposition}{Proposition}
\newtheorem{lemma}{Lemma}
\newtheorem{corollary}{Corollary}
\theoremstyle{definition}
\newtheorem{definition}{Definition}
\newtheorem{assumption}{Assumption}

\icmltitlerunning{DeltaPass: Measuring How Weight Updates Interact}

\renewcommand{\dbltopfraction}{0.85}
\renewcommand{\topfraction}{0.85}
\renewcommand{\bottomfraction}{0.85}
\renewcommand{\textfraction}{0.10}
\begin{document}

\twocolumn[
\icmltitle{DeltaPass: Measuring How Weight Updates Interact}

\begin{icmlauthorlist}
\icmlauthor{Zhongqi Zhao}{fudan}
\icmlauthor{Yonghu Cui}{termitech}
\icmlauthor{Lizheng Liu}{fudan}
\end{icmlauthorlist}

\icmlaffiliation{fudan}{Fudan University}
\icmlaffiliation{termitech}{TermiTech}
\icmlcorrespondingauthor{Lizheng Liu}{}

\icmlkeywords{weight update interactions, finite-increment transport, predictive KL divergence, numerical stability, computational divided differencing, Transformers, parameter-efficient fine-tuning}

\vskip 0.28in
]
\printAffiliationsAndNotice{}
\begin{abstract}
When two weight updates act on a Transformer together, their predictive KL drift departs from adding separate logit changes by a signed interaction $N$. Shrinking the updates sharpens the local law governing $N$—its cubic coefficient is the Fisher inner product of the joint tangent and mixed response, which also selects which mixed-response errors reach the readout—yet drives $N$ deeper beneath total drift. How many bits does it take to measure an interaction? Identical drift curves can require different precision depending on representation and computation: our finite-perturbation precision law exhibits three splits of one quartic curve costing zero, half or one extra bit per halving under componentwise perturbations, with the half-bit barrier arising from second-order rounding coupling. Guided by this law, \textbf{DeltaPass} propagates $O(t)$ finite increments under one read-only base-weight copy, while \textbf{Mixed DeltaPass} forms and propagates the $O(t^2)$ mixed response inside each layer with a direct signed readout. Across $7$B--$72$B Transformers, DeltaPass preserves small-step resolution where endpoint subtraction collapses. On $15$ small-projection cases in Qwen and Llama at $t=1/64$, propagating the mixed response cuts median relative error from $13.87\%$ to $0.44\%$ at fixed FP32 arithmetic, and three-slice BF16 projections bring it to $0.12\%$. On a $24$-point Qwen2.5-14B timing subset on A100, Mixed DeltaPass and streaming FP64 both resolve every interaction, with a $2.05\times$ speedup for Mixed DeltaPass.
\end{abstract}

\section{Introduction}\label{sec:intro}
An attention update changes the input to an MLP. How does that affect an update to the MLP? In a $64$-step Qwen2.5-14B LoRA update, modest total nonadditivity ($+6.54\%$) masks a $+50.92\%$ alignment gain cancelled by a $-44.38\%$ joint interaction (\S\ref{sec:dual-cancel}). Testing this geometry requires measuring signed interactions at small scales—where standard floating-point computation breaks down.

Consider one passage in our Llama-3.1-8B study. We add the two separately measured logit changes and compare the resulting prediction with the joint model. At $t=1/64$ along a reweighted update, both predictions move about $7.06\times10^{-7}$ nats per token from the base distribution. Superposition overstates the drift by $1.56\times10^{-12}$ nats. Two FP32 computations agree on the direction of this correction. One recovers a sixth of its magnitude. The other recovers it to within $1\%$. We trace this discrepancy to a single projection of the logit error in \S\ref{sec:proj}.

What distinguishes the two computations is the quantity they carry through the network. Write $a,b$ for the separate logit increments and $j$ for the joint increment. The \emph{mixed response} $r$ and its signed contribution $N$ to forward KL drift $F$ are
{\setlength{\abovedisplayskip}{7pt}\setlength{\belowdisplayskip}{7pt}\[
 r=j-a-b,\qquad N=F(a+b+r)-F(a+b).
\]}
One can propagate $a,b,j$ independently and form $r$ at the end. \textbf{Mixed DeltaPass} computes $r$ inside each layer and carries it forward alongside $a$ and $b$. Both procedures evaluate the same finite update in exact arithmetic.

Shrinking the updates sharpens a basic tension: local interaction laws grow more accurate, yet the signal needed to test them shrinks faster than the drift itself. At step size $t$, separate responses scale as $t$, the mixed response as $t^2$, and its drift correction as $t^3$ against an $O(t^2)$ total drift. One Fisher inner product selects both the leading signal in $r$ and the component of error in $r$ that reaches the readout.

\begin{figure*}[t]
\centering
\includegraphics[width=\linewidth]{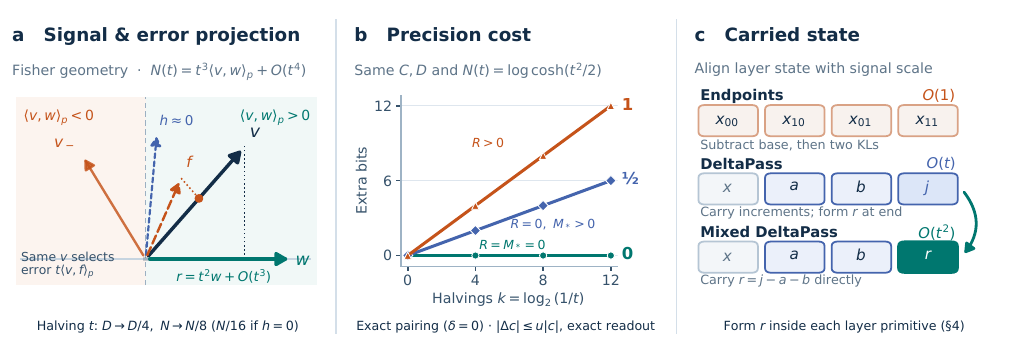}
\caption{\textbf{The signal, its precision cost, and the quantities a network carries.}
\textbf{a}~For $r=t^2 w+O(t^3)$, the Fisher projection onto the joint tangent $v$ sets both the leading cubic correction $N(t)=t^3\langle v,w\rangle_p+O(t^4)$ (halving $t$ divides $D$ by $4$ and $N$ by $8$, or by $16$ when $h=0,Q\ne 0$) and the error projection $t\langle v,f\rangle_p$ reaching the readout (\S\ref{sec:dual-cancel}, \S\ref{sec:proj}).
\textbf{b}~Three splits share identical $C,D$ and $N(t)=\log\cosh(t^2/2)$, yet at exact pairing ($\delta=0$) under independent componentwise perturbations and exact readout, a fixed small relative tolerance requires $0$ ($R=M_*=0$), $1/2$ ($R=0,M_*>0$) or $1$ ($R>0$) extra bit per halving (\S\ref{sec:theory}).
\textbf{c}~Carrying finite increments (\textbf{DeltaPass}, $O(t)$) and the mixed response $r$ directly (\textbf{Mixed DeltaPass}, $O(t^2)$) aligns layer state with signal scale (\S\ref{sec:algebra}). Across 15 small-projection measurements in Qwen and Llama at $t=1/64$ under a fixed FP32 direct readout, propagating $r$ instead of $j$ raises accuracy within $10\%$ of FP64 from $6/15$ to $15/15$.}
\label{fig:overview}
\end{figure*}

\emph{What determines whether a weak signed interaction can be resolved?} Even complete knowledge of how an interaction varies with update size can leave its precision requirements undetermined (Fig.~\ref{fig:overview}). Under componentwise perturbations, three splits of one quartic drift curve cost zero, half or one extra bit per halving—the half-bit barrier arising from second-order rounding coupling—realized along a deterministic rounding path. Resolution thus depends on representation and where the mixed term is formed.

These results yield a unified principle: \emph{compute each response at the scale at which it first appears.} The \textbf{DeltaPass} family defaults to FP32 working states with a shared three-slice BF16 linear kernel, comprising first-order \textbf{DeltaPass} ($O(t)$ increments across $7$B--$72$B models; DeltaPass32/64 when contrasting precisions) and \textbf{Mixed DeltaPass} ($O(t^2)$ mixed response inside each layer). We establish the geometry (\S\ref{sec:dual-cancel}), precision law (\S\ref{sec:theory}), operator family (\S\ref{sec:algebra}), and $7$B--$72$B measurements (\S\ref{sec:experiments}).\par\vspace{0pt plus 36pt}

\section{What Determines the Sign?}
\label{sec:dual-cancel}

Weight-space composition combines updates through addition, reweighting or selection~\citep{Ilharco2023TaskArithmetic,Yadav2023TIES,Matena2022Fisher}. Tangent-space methods study the superposition of linearized responses~\citep{OrtizJimenez2023Tangent}. Here we retain the full response to each individual update. Jensen--Shannon divergence measures how far the superposed and joint predictions lie apart~\citep{Zhu2026}. We ask which one lies farther from the base distribution.

\begin{figure*}[t]
\centering
\includegraphics[width=.94\textwidth]{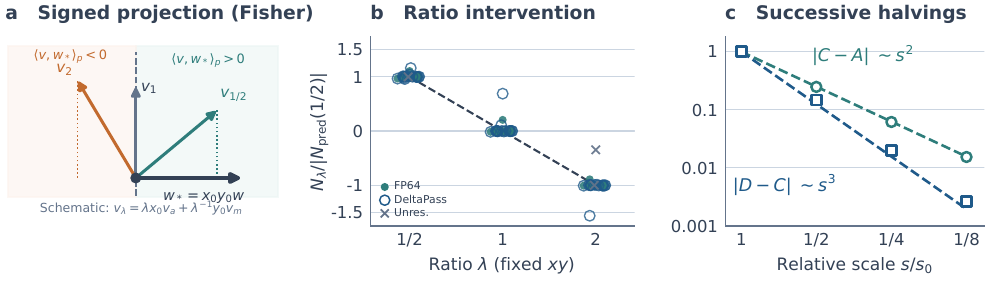}
\caption{\textbf{A fixed leading mixed response can raise or lower drift.} (a) Changing $\lambda$ varies the joint tangent while preserving the leading mixed vector. (b) Eight runs on two passages each. Values are normalized by the absolute cubic prediction at $\lambda=1/2$. The dashed line joins predictions. Crosses mark three unresolved side measurements. (c) A $64$-step update split into $336$ projections, normalized at $s_0=0.07467$. Dashed lines show the quadratic and cubic predictions.}
\label{fig:directional}
\end{figure*}

\subsection{The signed error of superposition}
Fix input $x$, weights $\theta$ and updates $u_i$ in effective weight space. For $U=\sum_{i\in\mathcal S}u_i$, define the logit response
\begin{equation}
\label{eq:response_def}
d(U) := z_{\theta+U}(x) - z_\theta(x),
\end{equation}
and write $d_i:=d(u_i)$ and $d_U:=d(U)$.
With $p_\tau=\operatorname{softmax}(z_\theta(x)_\tau)$ at each position $\tau$, the \emph{predictive drift} is the mean forward KL divergence~\citep{Kullback1951,Schulman2015},
\begin{equation}
\label{eq:drift_def}
F_p(d) := \frac{1}{T}\sum_{\tau=1}^T \Big(\log \mathbb{E}_{p_\tau}\!\big[\exp d_\tau\big] - \mathbb{E}_{p_\tau}[d_\tau]\Big),
\end{equation}

in nats per position. Write $K_x(U)=F_p(d_U)$. Following the decomposition of \citet{XuYu2026}, write $y=\sum_{i\in\mathcal S}d_i$ and define
\[
 A=\sum_{i\in\mathcal S} F_p(d_i),\quad C=F_p(y),\quad D=F_p(d_U).
\]
Adding individual drifts omits alignment among responses. Adding the responses before computing KL restores that effect. Applying all updates together changes the responses themselves. These two contributions add exactly,
\begin{equation}\label{eq:four_level}
 D-A=\underbrace{(C-A)}_{S}+\underbrace{(D-C)}_{N}.
\end{equation}
Positive $N$ means superposition underestimates the joint drift; negative $N$ means it overestimates it. In the opening $64$-step Qwen2.5-14B Text-to-SQL LoRA split (attention vs.\ MLP, FP64), $(D-A)/D=+6.54\%$ decomposes into $(C-A)/D=+50.92\%$ and $(D-C)/D=-44.38\%$ (second run: $+25.57\%=+44.05\%-18.48\%$; App.~\ref{app:heldout}).

To see why a distance between the two predictions cannot supply this sign, let $r_{\rm int}=d_U-y$. Let $q$ and $q_J$ be the predictive distributions from adding $y$ and $d_U$ to the base logits. The Bregman three-point identity for KL~\citep{ChenTeboulle1993} gives
\begin{equation}
\label{eq:three_point}
N = \frac{1}{T}\sum_{\tau=1}^T \Big(D_{\mathrm{KL}}(q_\tau\|q_{J,\tau}) + (q_\tau - p_\tau)^\top r_{\mathrm{int},\tau}\Big).
\end{equation}

The inner product can have either sign, even though the divergence is nonnegative. For example, take a uniform binary base. Predictions $(0.8,0.2)$ and $(0.2,0.8)$ have equal drift $\log(1.25)$ although they prefer different tokens.

\subsection{The projection that sets the sign}

Write $\langle a,b\rangle_p=T^{-1}\sum_\tau\operatorname{Cov}_{p_\tau}(a_\tau,b_\tau)$ for the Fisher inner product modulo positionwise constants. 
\begin{theorem}[Scaling of update interactions]
\label{thm:interaction-scaling}
Fix $x$ and $\{u_i\}_{i\in\mathcal S}$. Suppose $u\mapsto z_{\theta+u}(x)$ is $C^3$ near zero. Scale each update by a signed scalar $s$. With $v=J_\theta U$ and $w=\sum_{i<k}\nabla^2 z_\theta[u_i,u_k]$, the mixed response obeys $r_{\mathrm{int}}=s^2 w+\mathcal{O}(s^3)$ as $s\to 0$, and
\begin{equation}
\label{eq:net_inter}
\begin{aligned}
C - A &= s^2 \sum_{i<k} \langle J_\theta u_i, J_\theta u_k \rangle_p + \mathcal{O}(s^3), \\[-2pt]
D - C &= s^3 \langle v, w \rangle_p + \mathcal{O}(s^4).
\end{aligned}
\end{equation}
If $\langle v,v\rangle_p>0$, then $(D-C)/D=\mathcal O(s)$.
\end{theorem}

Subtracting individual responses cancels curvature along each individual direction. Taking the difference of the two KL values then cancels their shared cubic readout term. The surviving coefficient $h=\langle v,w\rangle_p$ measures the projection of the mixed response onto the joint tangent. Two models with identical single-update responses and identical mixed-response norms can have opposite $h$ (Appendix~\ref{app:math}).

Changing the grouping changes the question. Grouping all attention updates together absorbs interactions within attention into the individual response. The joint drift stays fixed, while $w$ loses the corresponding cross terms. In one trained model, grouping 336 projections into attention and MLP changes $C/D$ from $2.30$ to $1.44$ (Appendix~\ref{app:heldout}).

Reversing both updates flips $v$ and preserves $w$. With nonzero leading coefficients and $t=|s|$, the reverse half-step obeys
\begin{equation}\label{eq:reverse}
 S(-t/2)\approx S(t)/4,\qquad N(-t/2)\approx -N(t)/8 .
\end{equation}
Under $C^4$ smoothness, when $h=0$ a further expansion gives $N(s)=Qs^4+O(|s|^5)$ with a four-term quartic coefficient $Q$ combining third-order responses, second-order tangents, mixed curvature, and third central moments (Appendix~\ref{app:math}). For $Q\ne 0$, reversal then preserves the sign and the half-step gives a factor of $1/16$.

\citet{Ji2026} use symmetric rectangles to cancel cubic terms and isolate fourth-order normal curvature. Here the tangential projection gives the leading sign.

\subsection{Varying the projection at fixed mixed response}
\label{sec:forecast}
The geometry suggests an intervention. Split a trained update into attention and MLP directions $u_a,u_b$. Choose $x_0,y_0$ so the leading Fisher projection vanishes. Now apply
\[
 U_\lambda=s(\lambda x_0u_a+\lambda^{-1}y_0u_b).
\]
The product of the two weights stays fixed, so the leading mixed response $w$ stays fixed. The tangent rotates. The cubic coefficient is proportional to $\lambda-\lambda^{-1}$, predicting opposite signs at $1/2$ and $2$ (Fig.~\ref{fig:directional}).

We tested this prediction on two passages from each of five Qwen2.5-14B and three Llama-3.1-8B runs~\citep{Yang2024Qwen25,Grattafiori2024}. We used base derivatives to set the weights and measured the responses at $1/16$ of the reference scale of a 64-step update (Appendix~\ref{app:heldout}). The finite mixed vector varied by at most $3.56\%$. The projection predicted the sign on all 29 sides resolved by the reference. Three sides lay below its resolution threshold. Both side forecasts and center suppression held together on 14 of 16 pairs. Directly measuring the resolved sides within $10\%$ of FP64, DeltaPass32 recovered $27/29$ corrections compared with $0/29$ for Three-Slice Endpoints using the same sliced products and KL readout.

The center of this intervention brings the measurement problem into focus. A substantial mixed response can have a vanishingly small projection onto the drift gradient. How many bits does that projection require?
\section{How Many Bits Does an Interaction Need?}
\label{sec:theory}

\paragraph{One curve, three precision requirements.} A four-state construction first shows why drift curves alone leave precision requirements undetermined.
Take two equally weighted positions with uniform four-state bases. Write $d=(1,-1,0,0)$ and $z=(0,0,1,-1)$. At the first position set $a=b=td/2$ and $r=0$. At the second set
\[
 a=t\boldsymbol{\rho},\quad b=-t\boldsymbol{\rho},\quad r=t^2z,\qquad \boldsymbol{\rho}\in\{0,d,z\}.
\]
All three splits give identical $y=a+b$, $j=y+r$, $C,D$ and
\[
 N(t)=\log\cosh(t^2/2)=t^4/8+O(t^8).
\]
Store $(a,b,r)$ and perturb each component independently by at most a fraction $u$ of its magnitude. For $\boldsymbol{\rho}=0$ the second position has one nonzero channel. For $\boldsymbol{\rho}=d$ the two cancelling increments can couple to a perturbation in $r$ through softmax normalization. For $\boldsymbol{\rho}=z$ perturbing a single increment already changes the leading interaction. These three cases cost zero, half and one extra bit per halving, respectively (Table~\ref{tab:precision-law}).

\subsection{Two cancellations and differential accuracy}

A small signed correction is sensitive to two subtractions. Computing increments from separate forward passes subtracts two large logits, a source of error also observed in activation patching~\citep{Baligar2026}. Computing the correction from two KL values then amplifies any difference in their relative errors. Write $\widehat D=D(1+e_D)$, $\widehat C=C(1+e_C)$, and $\chi=(D-C)/(D+C)$. For nonzero $N$ and $\langle v,v\rangle_p>0$,
\begin{equation}
\label{eq:resolution}
\chi = s\,\frac{\langle v,w\rangle_p}{\langle v,v\rangle_p}+\mathcal{O}(s^2),\qquad
\frac{\widehat N-N}{N} = e_+ + \frac{e_-}{\chi},
\end{equation}
where $e_\pm=(e_D\pm e_C)/2$ and $\widehat N=\widehat D-\widehat C$. Common bias $e_+$ enters unamplified. For $C,D>0$, independent errors in $[-\varepsilon,\varepsilon]^2$ preserve the strict sign of $N$ if and only if $\varepsilon<|\chi|$ (Appendix~\ref{app:math}).

\begin{corollary}[Differential accuracy]\label{cor:differential}
Suppose $D+C=\Theta(t^2)$, $|N|=\Theta(t^\nu)$, $e_+=O(u)$ and subtraction is exact. Then
\[
 \frac{\widehat N-N}{N}=O(u)
 \quad\Longleftrightarrow\quad e_-=O(ut^{\nu-2}).
\]
\end{corollary}
Because $|\chi|=\Theta(t^{\nu-2})$, each halving tightens the required differential accuracy by one bit at cubic order ($\nu=3$) and two bits at quartic order ($\nu=4$).

\subsection{First-order and finite-perturbation precision laws}

Consider a third stored channel $c_3=r+\delta y$. At $\delta=1$ it holds the joint change $j$. At $\delta=0$ it holds the mixed response $r$, which we call exact pairing. Varying $\delta$ controls how much first-order response enters the mixed channel. We use componentwise conditioning~\citep{Gohberg1993,Higham2002,Rump2003} to ask how this choice affects the number of bits needed for a given accuracy.

\begin{proposition}[Representation-dependent condition number]
\label{prop:codeword-cond}
Fix base distribution $p$, write $g(y):=\nabla F_p(y)$ and $H:=\nabla^2 F_p(0)$, and consider $d_a=ta_1+\mathcal{O}(t^2)$, $d_b=tb_1+\mathcal{O}(t^2)$ with $y=d_a+d_b=tv+\mathcal{O}(t^2)$ and $d_U=y+t^2 w+\mathcal{O}(t^3)$ ($v^\top Hv>0$). For bounded leakage $\delta\in\mathbb{R}$, encode $\mathbf{c}=(d_a,d_b,c_3)$ with $c_3:=r_{\mathrm{int}}+\delta y$ and decode $d_U=(1-\delta)(d_a+d_b)+c_3$ before exact KL readout $N=F_p(d_U)-F_p(y)$. Under $|\Delta c_i|\le u|c_i|$ (zero entries unperturbed), the first-order relative condition number
\begin{equation}
\label{eq:codeword-cond}
\begin{aligned}
\kappa_\delta(t)
:= |N|^{-1}\!\Big(&\langle |d_a|{+}|d_b|,\,|(1{-}\delta) g(d_U){-}g(y)|\rangle \\[-2pt]
 &+ \langle |c_3|,\,|g(d_U)|\rangle\Big)
\end{aligned}
\end{equation}
satisfies
\begin{equation}
\label{eq:kappa_factor}
\kappa_\delta = \frac{B_\delta}{|\chi|},\qquad
B_\delta:=\frac{\|\mathbf{c}\odot\nabla_{\mathbf{c}}N\|_1}{C+D}.
\end{equation}
Two regimes follow.
\begin{enumerate}[leftmargin=*,nosep]
\item If $h:=\langle v,w\rangle_p\ne 0$, then $\kappa_\delta(t)=\Theta(1+|\delta|/t)$. Hence $\limsup_{t\downarrow 0}\kappa_\delta(t)<\infty$ iff $|\delta|=\mathcal{O}(t)$, and for $|\delta|=\Theta(t^\alpha)$ ($\alpha\ge 0$) the first-order bit schedule is $B_{\min}(t)=(1-\alpha)_+\log_2(1/t)+\mathcal{O}(1)$.
\item If $h=0$ and $N=Qt^4+\mathcal{O}(t^5)$ with $Q\ne 0$, let $R:=\langle |a_1|+|b_1|,|Hw|\rangle+\langle |w|,|Hv|\rangle$. Then $\kappa_\delta(t)=\Theta(1+R/t+|\delta|/t^2)$ (Appendix~Prop.~\ref{prop:quartic}), staying bounded iff $R=0$ and $|\delta|=\mathcal{O}(t^2)$.
\end{enumerate}
\end{proposition}
The scalar contrast $\chi$ is fixed by the responses, whereas encoding controls the numerator $B_\delta$. Proportional leakage $\delta=t/32$ shrinks $B_\delta$ at the same rate as the cubic contrast, keeping $\kappa_\delta$ bounded without requiring exact zero leakage; by contrast, fixed nonzero leakage costs one extra bit per halving at cubic order and up to two bits per halving in the strict quartic regime.

At finite precision, errors in two stored channels can interact. Define the largest bilinear coupling allowed by the leading componentwise perturbations:
\[
 M_*=\max_{\substack{|\xi|\le |a_1|+|b_1|\\ |\zeta|\le |w|}}
          |\xi^\top H\zeta|.
\]
The sum of magnitudes accounts for errors in both increments, even where $a_1+b_1=0$. Appendix~\ref{app:roundpath} bounds $M_*$ within a factor of three in linear time.

\begin{figure*}[t]
\centering
\includegraphics[width=.92\textwidth]{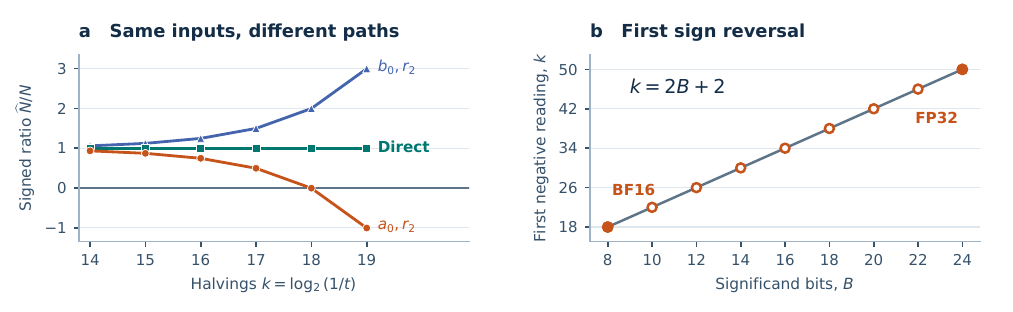}
\caption{\textbf{Two coordinate errors reverse the sign.} \textbf{a}~BF16 coordinate formation on the middle split ($\boldsymbol{\rho}=d$). Labels identify the two coordinates evaluated by $L(x)=\mathrm{RN}(\mathrm{RN}(5x/3)-\mathrm{RN}(2x/3))=(1-u)x$; direct storage preserves the exact curve while changing both coordinates flips the sign at $k=18$. \textbf{b}~First negative reading for the $(a_0,r_2)$ path across nine even widths $B\in\{8,\dots,24\}$, matching $k=2B+2$ exactly (filled circles verify CPU BF16/FP32 arithmetic; open circles use exact simulated significands; KL readout is high precision).}
\label{fig:roundpath}
\end{figure*}

\begin{theorem}[Finite-perturbation interaction resolution]
\label{thm:finite-perturbation}
Under Proposition~\ref{prop:codeword-cond}, fix the response paths and let
$E=\sup_{|\Delta\mathbf c|\le u|\mathbf c|}|\widehat N-N|/|N|$
with exact decoding and readout. Uniformly for sufficiently small $u,t>0$ and bounded leakage,
\[
 E=\begin{cases}
 \Theta(u\kappa_\delta), & h\ne0,\\
 \Theta(u\kappa_\delta+u^2M_*/t), & h=0,\ Q\ne0 .
 \end{cases}
\]
\end{theorem}
\emph{Why half a bit?} At exact pairing, perturbations of $y$ and $r$ have sizes $O(ut)$ and $O(ut^2)$. Their product can change the drift by $O(u^2t^3)$. Relative to a quartic correction this costs $O(u^2/t)$. Taking a perturbation and its negative separates this even term from the linear one and gives a matching lower bound when $M_*>0$ (Appendix~\ref{app:math}). When $R=0$ and $M_*>0$, first-order sensitivity stays bounded yet $u$ must shrink as $O(\sqrt t)$; Theorem~\ref{thm:finite-perturbation} thus separates the first-order branch ($R>0$) from the second-order coupling boundary ($R=0, M_*>0$).

\begin{table}[ht]
\centering
\caption{\textbf{Precision at exact pairing.} Orders of worst-case relative error for $u\asymp 2^{-B}$. The last column gives the coefficient of $\log_2(1/t)$ in the minimum bit count at fixed small tolerance, up to additive $O(1)$ bits.}
\label{tab:precision-law}
\small
\begin{tabularx}{\linewidth}{@{}Xccc@{}}
\toprule
Signal & $\kappa_0$ & $E$ & Bits/halving\\
\midrule
Cubic & $1$ & $u$ & $0$\\
Quartic, $R=M_*=0$ & $1$ & $u$ & $0$\\
\rowcolor{dprow}Quartic, $R=0, M_*>0$ & $1$ & $u+u^2/t$ & $1/2$\\
Quartic, $R>0$ & $1/t$ & $u/t$ & $1$\\
\bottomrule
\end{tabularx}
\end{table}

\subsection{What the drift curves reveal}

\begin{corollary}[Precision from drift curves]\label{cor:curves}
Consider the three splits above at $\delta=0$. A rule given the entire exact curves $C,D$ that guarantees a fixed small relative tolerance throughout the perturbation box spends at least $\log_2(1/t)-O(1)$ excess bits on the easiest split.
\end{corollary}
\begin{proof}
All three splits give the rule identical inputs. The hardest split requires $\log_2(1/t)+O(1)$ bits and the easiest requires $O(1)$ by Theorem~\ref{thm:finite-perturbation}.
\end{proof}

\paragraph{How two errors interact.}
The middle split gives a particularly sharp test. For $t=2^{-k}$, direct storage preserves $b=-a$ exactly in the normal range. Now form a coordinate $x$ as $5x/3-2x/3$, rounding each product and the subtraction separately to nearest, ties to even. For even significand width $B$ and the nonzero coordinates in this example, the result is $(1-u)x$ with $u=2^{-B}$.

Use this expression for the first coordinate of $a$ and the third of $r$ at the second position. Write $N_a,N_r,N_{ar}$ for the readings when we change each coordinate separately or both together. The contribution of their coupling is
\begin{equation}\label{eq:crosspath}
 \frac{N_{ar}-N_a-N_r+N}{N}
 =-\frac{u^2}{4t}\big(1+O(ut+t^2)\big).
\end{equation}
Each individual change preserves the sign throughout our sweep. Together they reverse it. Across nine even widths from 8 to 24 bits the first negative reading occurs at $k=2B+2$ (Appendix~\ref{app:roundpath}). Two more bits buy four more halvings along this path (Fig.~\ref{fig:roundpath}).

The perturbation box describes which errors the representation admits. The computation determines which of them occur. We now build a computation around the scales of the responses themselves.

\section{Computing the Mixed Response}
\label{sec:algebra}

Computational divided differencing gives rules for propagating finite changes through a program~\citep{Reps2003}. For activation interventions, Finite Interaction Lens shares projections of the individual changes and analyzes how errors enter a local mixed difference~\citep{Fujisawa2026}. With weight updates, each layer both receives a mixed response and creates a new one as its weights act on the incoming changes.

\subsection{Carrying one update}\label{sec:operators}
DeltaPass advances a base activation $x$ and its finite change $\Delta x$ using one read-only copy of the base weights. For $y=xW+b$, the change is exactly
\begin{equation}\label{eq:linear}
 \Delta y=(\Delta x)W+(x+\Delta x)\Delta W+\Delta b.
\end{equation}
Each product contains a small factor. The same principle applies to attention. Let $P$ be a base attention row, $V$ its values, and $g=\operatorname{expm1}(\Delta M-\mathbb E_P\Delta M)$ for score change $\Delta M$. Then
\begin{equation}\label{eq:cov-attn}
 \Delta O=\mathbb E_P[\Delta V]+
 \frac{\operatorname{Cov}_P(g,V+\Delta V)}{1+\mathbb E_P g}.
\end{equation}
The linear identities hold for arbitrary weight increments (applied via low-rank factors for LoRA) under one read-only BF16 or block-scaled FP8 base-weight copy. To reach near-FP32 accuracy without duplicating weights, linear contractions split activations into three BF16 (or two FP16) slices and accumulate tiles via outer round-to-nearest-even reduction (App.~Prop.~\ref{prop:bf16s3}). RMSNorm decomposes $\Delta x$ into radial and orthogonal components and rationalizes the stabilizer difference to avoid radial cancellation~\citep{Zhang2019}, while causal attention anchors values at the first token before summation (App.~\ref{app:kl}, Eq.~\eqref{eq:attn}).

At the logits, subtracting two $O(1)$ log-partition functions can erase an $O(t^2)$ KL signal~\citep{Higham2020}. Our readout, \textbf{CumulantKL}, centers $c_\tau=\Delta z_\tau-\hat\mu_\tau\mathbf{1}$ under $p_\tau$, isolates the residual mean $m_\tau=\mathbb E_{p_\tau}[c_\tau]$ through $\operatorname{log1pmx}(m_\tau)$, and sums nonnegative terms $p_{\tau,v}\phi_2(c_{\tau,v})$ across vocabulary chunks (App.~Def.~\ref{def:cumulant-kl}, Eq.~\eqref{eq:kl}). DeltaPass32 and DeltaPass64 use FP32 and FP64 working states respectively; Appendix~\ref{app:operators} gives the full operator family, including SiLU/GELU and Top-$k$ MoE routing.

\subsection{Carrying the mixed response}\label{sec:mixed}
To keep first-order terms out of the mixed response, \textbf{Mixed DeltaPass} propagates four quantities,
\[
 (x,a,b,r),\qquad r=x_{11}-x_{10}-x_{01}+x_{00},
\]
where $x=x_{00}$, $a=x_{10}-x$, and $b=x_{01}-x$.
The subscripts indicate which updates are active. The input starts at $(x,0,0,0)$. For weights $(W,U,V,0)$, the mixed channel of a linear map is
\begin{equation}\label{eq:mixedlinear}
 r'=rW+(b+r)U+(a+r)V .
\end{equation}
The first term carries the interaction from earlier layers. The other two create it where each update acts on the response to the other. All three terms are $O(t^2)$, even when both updates modify the same projection.

A nonlinear map also creates a mixed response when none enters. With $E(z):=\operatorname{expm1}(z)$, the mixed increment of the exponential is
\[
 r'=e^x\big[E(a)E(b)+e^{a+b}E(r)\big].
\]
The first product creates a new second-order term. The second transports the incoming response. Analogous finite-difference identities propagate $r$ through normalization, attention, and gating (App.~\ref{app:mixed}).

\paragraph{Reading the signed correction directly.}
Center $y=a+b$ and $r$ under $p$ at each position to obtain $c,d$. Write $m=\operatorname{expm1}(c)$, $\bar{m}=\mathbb E_p[m]$, $\mu=\mathbb E_p[d]$, $\phi_2(z)=e^z-1-z$ and
\[
 W_* = \mathbb E_p[m d + e^c\phi_2(d)],\qquad Q_*=\frac{\mu+W_*}{1+\bar{m}}.
\]
The ratio of exponential moments is $1+Q_*$. The contribution to $N$ is $\log(1+Q_*)-\mu$. We cancel the linear part analytically before rounding and evaluate
\begin{equation}\label{eq:mixedread}
 \operatorname{log1pmx}(Q_*)+\frac{W_*-\bar{m}\mu}{1+\bar{m}}.
\end{equation}
Here $\operatorname{log1pmx}(z)=\log(1+z)-z$. The formula retains any residual mean $\mu$ from numerical centering; its leading product $md$ is cubic. Mixed DeltaPass shares DeltaPass's three-slice BF16 linear kernel (matched FP32 linear projections are used in the mechanism ablations of \S\ref{sec:switch}--\S\ref{sec:proj} and Table~\ref{tab:efficiency}b).

For $K$ additive updates, let $y=\sum_i a_i$ and $r=x_{\rm all}-x-y$. Computing $r'=rW+\sum_i(y-a_i+r)U_i$ takes $O(K)$ matrix applications for the aggregate. The bound below covers dense and fixed-route layers. DeltaPass also handles discrete expert switches (App.~\ref{app:moe-gates}).

\begin{figure*}[t]
\centering
\includegraphics[width=\linewidth]{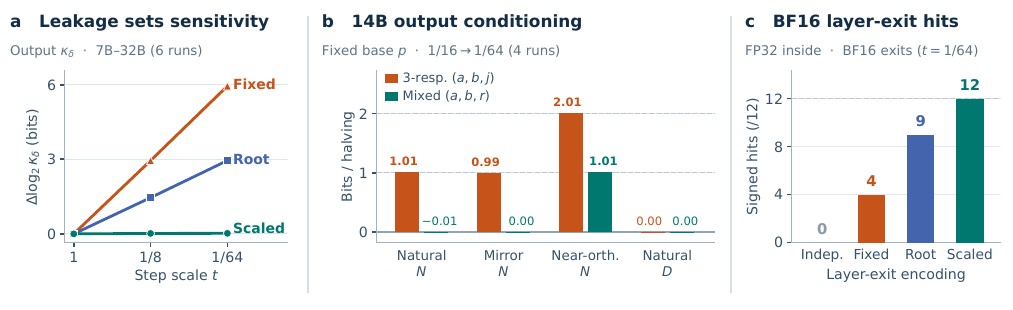}
\caption{\textbf{Output conditioning predicts sensitivity; representation controls fixed-width recovery.}
\textbf{a}~Run-median $\log_2\kappa_\delta$ growth over six halvings (six $7$B--$32$B runs, $\delta\in\{1/32,\sqrt{t}/32,t/32\}$, fixed $p$).
\textbf{b}~Per-halving $\log_2\kappa$ growth ($1/16\to 1/64$, four Qwen2.5-14B GSM8K runs, fixed $p$) for $(a,b,j)$ vs.\ $(a,b,r)$; dashed lines mark $1$ and $2$ bits/halving.
\textbf{c}~Signed hits ($/12$) at $t=1/64$ under BF16 layer-exit rounding with FP32 inside layers (Indep.\ is $\delta=1$). Panels \textbf{a--b} show exact output conditioning; \textbf{c} shows layer-exit rounding.}
\label{fig:leakage}
\end{figure*}

\subsection{Resolution of the mixed channel}
\begin{theorem}[Conditional mixed propagation]\label{thm:mixed}
On a fixed finite computation graph, assume the bounded domain, scaled input accuracy and arithmetic conditions of Appendix~\ref{app:mixed}. For sufficiently small $t>0$, the mixed rules and Eq.~\eqref{eq:mixedread} give
\[
 \|\widehat r-r\|=O(ut^2),\qquad |\widehat N-N|=O(ut^3),
\]
where $u$ bounds local errors. The relative bound is $O(u)$ for $|N|=\Theta(t^3)$ and $O(u/t)$ for $|N|=\Theta(t^4)$.
\end{theorem}
\emph{Proof idea.} Divide the four channels by $1,t,t,t^2$. The resulting layer maps have bounded derivatives and local errors of order $u$. At readout the first-order and mixed errors enter products of order $t^3$. Appendix~\ref{app:mixed} gives the primitive rules and the induction.

For $r$, the absolute error bound improves from $O(u)$ for endpoint subtraction to $O(ut)$ for three increments and $O(ut^2)$ for mixed propagation (Fig.~\ref{fig:overview}c).

Forward- or Taylor-mode automatic differentiation targets local asymptotic coefficients rather than finite updates: for $h=0$, $Q\ne 0$ and $C^4$ logits, a fourth-order expansion incurs $O(t)$ truncation error ($3/4$ vs.\ $4/4$ at unit scale; App.~\ref{app:mixedtests}) and assumes fixed routing, whereas Mixed DeltaPass evaluates exact finite updates with $O(u/t)$ roundoff.

\section{Measuring Interactions in Transformers}
\label{sec:experiments}

We evaluate our framework on $7$B--$72$B dense Transformers (\mbox{Qwen2.5}, \mbox{Llama-3.1}) with rank-16 LoRA~\citep{Hu2022} trained on Text-to-SQL and GSM8K~\citep{Cobbe2021}, evaluated on WikiText-2~\citep{Merity2017WikiText} and held-out GSM8K. Runs are replicates; passages and scales are repeated measures. Unless noted, a hit requires the reference sign and $\le 10\%$ error against independent FP64, verified by DeltaPass64 at a tenfold noise threshold (App.~\ref{app:protocols}).

\subsection{From endpoint subtraction to DeltaPass across 7B--72B}
\label{sec:scale-sweep}

We first compare \textbf{DeltaPass32} with three endpoint baselines across two 16-step Text-to-SQL runs per size ($7$B--$32$B), two WikiText-2 passages and seven scales ($84$ points): \emph{Native FP32}, \emph{Matched-Backend} (DeltaPass's kernels and CumulantKL in separate passes), and \emph{Output-Subtracted} (adding DeltaPass increments to base logits in FP32 before subtracting).

\begin{table}[t]
\centering
\caption{\textbf{Direct signed hits across 7B--32B.} Counts within $10\%$ of independent FP64 over seven scales (two runs and two passages per size; $84$ points total). Matched-Backend shares DeltaPass's exact kernels and CumulantKL readout.}
\label{tab:dual-scale-detail}
\footnotesize
\setlength{\tabcolsep}{2.2pt}
\begin{tabularx}{\linewidth}{@{}Xrrrr@{}}
\toprule
Model & \textbf{DeltaPass} & Out.-Sub. & Native & Matched \\
\midrule
Qwen2.5-7B  & $28$ & $15$ & $6$  & $1$ \\
Qwen2.5-14B & $28$ & $17$ & $12$ & $7$ \\
Qwen2.5-32B & $28$ & $15$ & $8$  & $7$ \\
\midrule
\rowcolor{dprow}\textbf{Total ($/84$)} & $\mathbf{84}$ & $47$ & $26$ & $15$ \\
\bottomrule
\end{tabularx}
\end{table}

DeltaPass32 resolves all $84/84$ corrections, whereas sharing its kernels and CumulantKL across separate passes leaves Matched-Backend at $15/84$ ($73/84$ signs; below Native FP32's $26/84$ as uncoupled per-pass roundoff is amplified by $1/\chi$), and output subtraction drops hits to $47/84$ (Table~\ref{tab:dual-scale-detail})—isolating incremental propagation as the source of recovery. On the first two unscaled AdamW steps of nine $7$B--$32$B runs ($72$ points), DeltaPass32 and Native FP32 Endpoints both measure $A,C,D$ within $1\%$ on the same $67$ points yet score $72/72$ versus $5/72$ on $N$; on two cross-task adapter pairs (Qwen2.5-14B, $24$ points), DeltaPass32 scores $24/24$ versus $15/24$ (Output-Subtracted) and $11/24$ (Matched-Backend; App.~\ref{app:matched-detail}, \ref{app:additional}).

The same scaling--resolution tension holds at $72$B and in FP64. Across three 16-step Qwen2.5-72B runs ($2$ passages each), shrinking updates $16\times$ cuts FP64 reverse half-step forecast error from $85.10\%$ to $7.77\%$, while DeltaPass32 retains $6/6$ direct hits versus $1/6$ for Matched-Backend (App.~\ref{app:matched-detail}). Even at FP64 width on twelve random two-layer Transformers at $t=2^{-30}$ against a $130$-digit reference, endpoint subtraction scores $0/12$ on $N$ while \textbf{DeltaPass64} scores $12/12$ (App.~Fig.~\ref{fig:profiles}).

\subsection{Output conditioning and fixed-width layer-exit encoding}
\label{sec:precision-intervention}

\begin{figure*}[t]
\centering
\includegraphics[width=\linewidth]{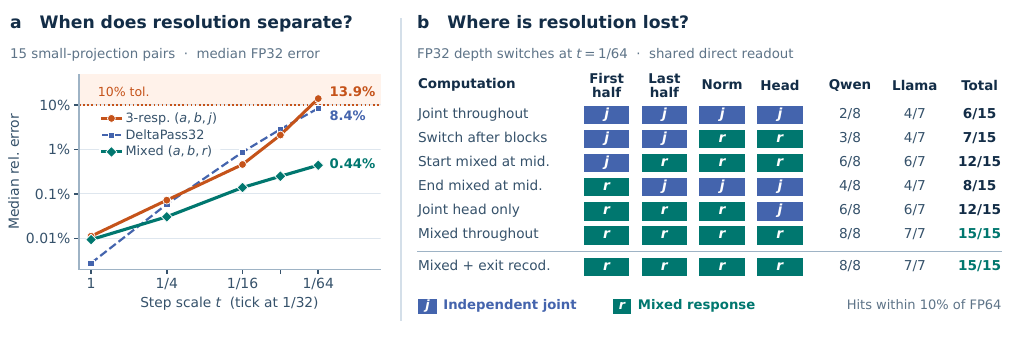}
\caption{\textbf{When resolution separates and where it is lost.}
\textbf{a}~Median FP32 relative error on $N$ across five scales (15 small-projection pairs: 8 Qwen2.5-14B, 7 Llama-3.1-8B) for matched $(a,b,j)$ and $(a,b,r)$ under a shared direct readout, plus production DeltaPass32 (dashed).
\textbf{b}~Depth-switch and exit-recoding hits at $t=1/64$ (shared direct readout); the bottom row rounds recomposed $j$ to FP32 at each block exit with FP64 assembly/decoding.}
\label{fig:switch}
\end{figure*}

Holding FP64 outputs fixed on the six $7$B--$32$B runs, varying $\delta\in\{1/32,\sqrt{t}/32,t/32\}$ in $c_3=r_{\mathrm{int}}+\delta y$ at identical $C,D,N$ grows $\log_2\kappa_\delta$ over six halvings by median $5.947$, $2.949$ and $0.022$ bits (Fig.~\ref{fig:leakage}a), matching first-order rates of $1$, $1/2$ and $0$ bits/halving (distinct from Theorem~\ref{thm:finite-perturbation}'s second-order $u^2 M_*/t$ coupling at $\delta=0$).

Output conditioning separates targets and directions just as cleanly. Across four Qwen2.5-14B GSM8K runs ($1/16\to 1/64$, fixed $p$; Fig.~\ref{fig:leakage}b), the relative condition number of total drift $D$ stayed nearly constant in both encodings ($0.003$ vs.\ $-0.003$ bits/halving). For $N$, three-response $(a,b,j)$ grew by $1.013$ (natural), $0.992$ (mirror) and $2.014$ bits/halving (near-orthogonal); mixed $(a,b,r)$ cut every slope by one bit to $-0.006$, $0.001$ and $1.015$. Over the two measured halvings, the near-orthogonal directions followed the $2$-to-$1$ slope pattern predicted for the quartic branch with positive overlap (App.~\ref{app:mixedtests}).

Rounding $(a,b,c_3)$ to BF16 at every layer exit (FP32 inside layers) confirms that representation alone controls recovery. On the six $7$B--$32$B runs at $t=1/64$, independent storage ($\delta=1$) scores $0/12$, fixed leakage $4/12$, square-root leakage $9/12$, and both proportional leakage ($\delta=t/32$) and exact pairing ($\delta=0$) recover $12/12$ at unchanged BF16 width (Fig.~\ref{fig:leakage}c; App.~Table~\ref{tab:cond-table}). On six $14$B/$32$B GSM8K runs ($12$ near-orthogonal/mirror pairs), BF16 pairing recovers scaling order on $12/12$ pairs and lifts $s=-1/32$ reverse forecasts ($25\%$ tolerance, known directions) from $0/12$ to $9/12$ (vs.\ $11/12$ DeltaPass32, $12/12$ FP64), while resolving pointwise $1/64$ amplitudes along near-orthogonal directions ($0/12$ under BF16 exit rounding) requires in-layer mixed propagation (\S\ref{sec:switch}; App.~Tables~\ref{tab:scale-bits}, \ref{tab:parity-main}).

\subsection{Scale separation, mixed propagation, and depth switches}
\label{sec:switch}

We trained rank-16 GSM8K LoRA adapters in four runs each of \mbox{Qwen2.5-14B} and \mbox{Llama-3.1-8B} (two held-out 512-token passages per run, 64 readout positions). Base FP64 derivatives choose near-orthogonal attention/MLP weights and negating MLP gives a mirror; excluding one ill-conditioned pair leaves eight Qwen and seven Llama pairs across $t\in\{1,1/4,1/16,1/32,1/64\}$ (App.~\ref{app:mixedtests}).

\paragraph{Scale separation, propagation, and readout.}
On the 15 small-projection pairs (Fig.~\ref{fig:switch}a), matched FP32 three-response and mixed propagation start together at $t=1$ ($0.0112\%$ vs.\ $0.0094\%$ median error) and diverge rapidly: across $1/4, 1/16, 1/32, 1/64$, three-response error rises through $0.0723\%, 0.4582\%, 2.1021\%$ to $13.8732\%$, while mixed propagation holds at $0.0306\%, 0.1390\%, 0.2493\%$ and $0.4406\%$—roughly doubling per halving below $1/16$, tracking Theorem~\ref{thm:mixed}'s $O(u/t)$ bound. Crossing propagation against readout at $t=1/64$ isolates the gain (Table~\ref{tab:factor}): carrying $(a,b,r)$ lifts two-KL hits from $6/15$ to $14/15$, direct readout (Eq.~\eqref{eq:mixedread}) recovers the final Llama case ($15/15$), and FP64 output reconstruction after separate FP32 propagation stays at $6/15$. On 2,048-token passages (four Qwen2.5-14B runs), mixed propagation likewise lifts hits from $2/8$ to $8/8$. Plugging DeltaPass's three-slice BF16 outer-RTNE kernel (App.~Prop.~\ref{prop:bf16s3}) into Mixed DeltaPass retains $230/230$ hits across all eight runs and cuts the 15-pair $1/64$ median error to $0.12\%$ (max $0.30\%$; App.~\ref{app:mixedtests}).

\begin{table}[t]
\centering
\caption{\textbf{What should the network propagate?} Corrections within $10\%$ of FP64 on the 15 small-projection cases at $t=1/64$. Each column holds the scalar readout fixed inside one common FP32 implementation.}
\label{tab:factor}
\small
\begin{tabularx}{\linewidth}{@{}Xcc@{}}
\toprule
Propagated increments & Two KLs & Direct \\
\midrule
Separate responses $a,b,j$ & $6/15$ & $6/15$\\
\rowcolor{dprow}Mixed response $a,b,r$ & $14/15$ & $15/15$\\
\bottomrule
\end{tabularx}
\end{table}

\paragraph{Switching at a block boundary and exit recoding.}
Holding direct readout fixed at $t=1/64$, switching to mixed arithmetic after the last block resolves $7/15$, from the midpoint $12/15$, and from block one $15/15$ ($13.87\%\to 0.44\%$ median error; Fig.~\ref{fig:switch}b). Carrying $r$ only in the first half resolves $8/15$, and through final normalization $12/15$ with an independent head. Computing $r$ inside blocks while recomposing and rounding $j$ to FP32 at each exit (FP64 assembly/decoding) still resolves $15/15$ ($0.592\%$ error), keeping resolution inside layer primitives.

\begin{figure}[t]
\centering
\includegraphics[width=.96\linewidth]{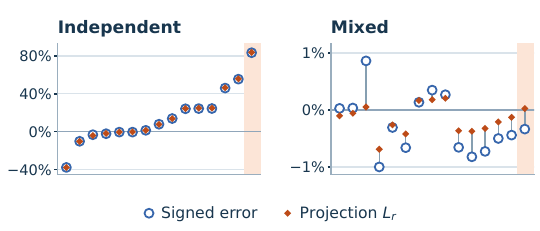}
\caption{\textbf{Which errors reach the measurement?} Signed error $\widehat N-N$ and its linear contribution $L_r$, both divided by $|N|$. Each panel shows the same 15 cases ordered by independent-propagation error; vertical scales differ. Shading marks the opening Llama example.}
\label{fig:projection}
\end{figure}

\subsection{The same projection selects signal and error}
\label{sec:proj}

At fixed base distribution $p$, with $g=\nabla F_p$, logit errors $e=\widehat y-y$ and $f=\widehat r-r$ perturb $N$ as
\begin{equation}\label{eq:projecterrors}
 \Delta N = {\underbrace{[g(j){-}g(y)]^\top e}_{L_y}}
 + {\underbrace{g(j)^\top f}_{L_r}} + e^\top H f + \cdots .
\end{equation}
Because $g(j)=tHv+O(t^2)$, the leading term of $L_r$ is $t\langle v,f\rangle_p$: the Fisher direction that sets the cubic signal $\langle v,w\rangle_p$ also selects which mixed-response error enters $N$.

Evaluating Eq.~\eqref{eq:projecterrors} offline with FP64 gradients confirms this directly (Fig.~\ref{fig:projection}). In the opening Llama-3.1-8B passage (\S\ref{sec:intro}), independent propagation understated $|N|$ by $83.48\%$ ($L_r$ alone: $83.84\%$), while Mixed DeltaPass cut $|L_r|/|N|$ to $0.025\%$. Across all nine independent-path misses, $|L_r|/|N|$ spanned $10.27\%$--$83.84\%$ ($|L_y|/|N|\le 0.465\%$); under mixed propagation, $|L_r|/|N|\le 0.70\%$ on all 15 cases. At $t=1/64$, $|e^\top H f|/|N|$ stayed below $0.0031\%$ (independent) and $0.00015\%$ (mixed), and $L_r$ tracked the sign of all 15 independent-path errors (App.~\ref{app:stages}).

\subsection{Diagnostic efficiency and choosing between tiers}
\label{sec:decision}

\begin{table}[tb]
\centering
\caption{\textbf{End-to-end diagnostic cost and two-tier accuracy on A100.} \textbf{(a)}~Locating and quantifying the largest $|N|$ among four 2,048-token passages across 12 unscaled Text-to-SQL steps on Qwen2.5-14B (App.~Table~\ref{tab:triage}). \textbf{(b)}~24 fixed-direction 512-token measurements across four Qwen2.5-14B GSM8K runs ($t\in\{1/16,1/64\}$; App.~Table~\ref{tab:cost}).}
\label{tab:efficiency}
\footnotesize
\setlength{\tabcolsep}{3.8pt}
\begin{tabularx}{\linewidth}{@{}Xrrr@{}}
\toprule
\multicolumn{4}{@{}l}{\textbf{(a) Peak interaction triage (12 requests, 4 passages each)}}\\
\midrule
Method & Loc.\ $/12$ & Quant.\ $/12$ & Sec.\\
\midrule
Three-Slice Endpoints & 6 & 1 & 273.34\\
Native $D$, top-2 FP64 recheck & 12 & 12 & 733.95\\
Streaming FP64 & 12 & 12 & 811.94\\
\rowcolor{dprow}\textbf{DeltaPass32} & \textbf{12} & \textbf{12} & \textbf{473.41}\\
\midrule
\multicolumn{4}{@{}l}{\textbf{(b) Fixed-direction sweep (24 points, 512 tokens)}}\\
\midrule
Method & All $/24$ & Sec. & GiB\\
\midrule
DeltaPass32 & 21 & 50.22 & 29.02\\
Mixed DeltaPass (FP32 linear) & 24 & 95.93 & 31.76\\
\rowcolor{dprow}\textbf{Mixed DeltaPass} & \textbf{24} & \textbf{46.32} & \textbf{29.60}\\
Streaming FP64 & 24 & 95.04 & 34.93\\
\bottomrule
\end{tabularx}
\end{table}

Table~\ref{tab:efficiency} contrasts two complementary workloads. On unscaled training steps—locating and quantifying peak $|N|$ across four 2,048-token passages in six Qwen2.5-14B runs (12 requests)—$D$-ranking chose the peak in $9/12$ requests; on the three misses it retained $93.9\%$, $4.76\%$ and $0.55\%$ of peak $|N|$, the last with $49.5\%$ more drift (App.~\ref{app:triage}). \textbf{DeltaPass32} resolved all $12/12$ peaks in $473.41$\,s—cutting wall time by $35.50\%$ relative to native FP32 $D$ screening plus top-2 FP64 recheck ($733.95$\,s) and by $41.69\%$ relative to Streaming FP64 ($811.94$\,s).

For two-group sweeps including small-projection directions (Table~\ref{tab:efficiency}b), \textbf{Mixed DeltaPass} resolves all $24/24$ points on Qwen2.5-14B in $46.32$\,s and $29.60$\,GiB—$2.05\times$ faster than Streaming FP64 ($95.04$\,s, $4/4$ runs) at $15.3\%$ lower peak allocated memory, and faster than three-pass DeltaPass32 ($50.22$\,s, $21/24$). Ablating to eager FP32 linear projections confirms the mechanism: SIMT projections take $79.8\%$ of wall time ($95.93$\,s, $31.76$\,GiB), whereas the shared three-slice BF16 kernel cuts linear time $2.83\times$ and near-orthogonal $1/64$ median error from $0.69\%$ to $0.20\%$ (App.~\ref{app:mixedtests}).

\paragraph{Resolution targets and choosing between tiers.}
Required precision depends on the scientific target~\citep{Baligar2026}: on the same $15$ small-projection pairs, DeltaPass32 and Mixed DeltaPass both order all $15/15$ decay exponents above mirrors and match all $15/15$ signs at $1/64$, while Mixed DeltaPass lifts signed amplitude accuracy ($\le 10\%$) from $8/15$ to $15/15$. Use \textbf{DeltaPass32} for single-update paths, shared-base scans, multi-passage peak triage (Table~\ref{tab:efficiency}a), and routine natural, mirror or same-task merge sweeps; use \textbf{Mixed DeltaPass} directly for two-group sweeps or to verify flagged small-projection cases (App.~\ref{app:mixedtests}).

\section{Conclusion}
Numerical resolution depends on what we measure, how the signal vanishes, and what the computation preserves. Shrinking updates sharpens local interaction laws while driving $N$ deeper beneath total drift. Identical drift curves can require zero, half or one extra bit per halving under componentwise perturbations, and the same Fisher projection sets both leading signal and readout error. \textbf{DeltaPass} carries finite changes of order $t$ through Transformers from $7$B to $72$B parameters, and on $8$B and $14$B models \textbf{Mixed DeltaPass} also carries the order-$t^2$ mixed response inside each layer—operationalizing one principle: \emph{compute each response at the scale at which it first appears.}

\clearpage

\setlength{\bibsep}{0.6pt plus 0.3pt}
\bibliographystyle{preprint}
\bibliography{main}

\newpage
\appendix
\numberwithin{theorem}{section}
\numberwithin{proposition}{section}
\numberwithin{lemma}{section}
\numberwithin{corollary}{section}
\onecolumn
\makeatletter
\setlength{\@fptop}{0pt}
\makeatother
\setcounter{topnumber}{6}
\setcounter{bottomnumber}{6}
\setcounter{dbltopnumber}{6}
\setcounter{totalnumber}{8}
\renewcommand{\topfraction}{0.96}
\renewcommand{\bottomfraction}{0.96}
\renewcommand{\dbltopfraction}{0.96}
\renewcommand{\textfraction}{0.04}
\renewcommand{\floatpagefraction}{0.85}
\setlength{\floatsep}{7pt plus 2pt minus 2pt}
\setlength{\intextsep}{7pt plus 2pt minus 2pt}
\setlength{\abovedisplayskip}{7pt plus 2pt minus 2pt}
\setlength{\belowdisplayskip}{7pt plus 2pt minus 2pt}

\noindent\textbf{Guide to the appendices.}
Appendix~\ref{app:math} derives the signed correction and its conditioning.
Appendix~\ref{app:operators} gives the operators, error bounds and routing checks.
Appendix~\ref{app:protocols} describes references and evaluation protocols.
Appendix~\ref{app:interactions} tests geometry and measurement across scales.
Appendix~\ref{app:rep-prec} examines coding and reverse forecasts.
Appendix~\ref{app:additional} reports complete measurement costs and passage selection. Appendix~\ref{app:mixed} proves the mixed bound and details the corresponding tests.

\section{Interaction Geometry and Conditioning}
\label{app:math}

\subsection{Interaction Scaling and Sign Reversal}

\paragraph{Proof of Theorem~\ref{thm:interaction-scaling}.}
Fix the input $x$ and write $H=\nabla^2 z_\theta$. The local $C^3$ assumption gives
\begin{align*}
d_i(s)&=sJ_\theta u_i+\tfrac12s^2H[u_i,u_i]+\mathcal O(s^3),\\
d_U(s)&=sJ_\theta U+\tfrac12s^2H[U,U]+\mathcal O(s^3).
\end{align*}
Let $y(s)=\sum_i d_i(s)$, $v=J_\theta U$, and $w=\sum_{i<k}H[u_i,u_k]$. The diagonal Hessian terms cancel in the difference:
\[
y(s)=sv+\mathcal O(s^2),\qquad
r_{\mathrm{int}}(s)=d_U(s)-y(s)=s^2 w+\mathcal O(s^3).
\]
Thus $E_{\mathrm{net}}(s)=\sqrt{\langle r_{\mathrm{int}},r_{\mathrm{int}}\rangle_p}=\mathcal O(s^2)$.

The KL readout has zero gradient at the origin and Hessian
$\langle a,b\rangle_p=T^{-1}\sum_\tau\operatorname{Cov}_{p_\tau}(a_\tau,b_\tau)$ there. Taylor expansion at zero and then at $y$ gives
\begin{align*}
F_p(y)&=\tfrac12\langle y,y\rangle_p+\mathcal O(\|y\|^3),\\
F_p(y+r)-F_p(y)&=\langle y,r\rangle_p+\mathcal O(\|y\|^2\|r\|+\|r\|^2).
\end{align*}
Applying the first expansion to $y$ and the $d_i$, and the second to $r=r_{\mathrm{int}}$, yields
\begin{align*}
C(s)-A(s)&=s^2\sum_{i<k}\langle J_\theta u_i,J_\theta u_k\rangle_p+\mathcal O(s^3),\\
D(s)-C(s)&=s^3\langle v,w\rangle_p+\mathcal O(s^4).
\end{align*}
Since $D(s)=\tfrac12s^2\langle v,v\rangle_p+\mathcal O(s^3)$, the relative residual $N/D$ is $\mathcal O(s)$ when $\langle v,v\rangle_p>0$.
Reversing all updates preserves the quadratic term of $S=C-A$ but negates the cubic term of $N=D-C$. In particular, $N(s)=D(s)-C(s)$ satisfies $N(-s/2)=-N(s)/8+\mathcal O(s^4)$. \hfill$\square$

\paragraph{Quartic expansion when $h=0$.}
Assuming $C^4$ smoothness, write $y(s)=sv+s^2v_2+\mathcal O(s^3)$ and $r_{\mathrm{int}}(s)=s^2w+s^3w_3+\mathcal O(s^4)$. Expanding $F_p(y+r)-F_p(y)=g(y)^\top r+\tfrac12 r^\top\nabla^2 F_p(y)r+\mathcal O(\|r\|^3)$ with $g(y)=Hy+\tfrac12\mathcal T[y,y,\cdot]+\mathcal O(\|y\|^3)$ yields $N(s)=s^3 h + s^4 Q + \mathcal O(|s|^5)$, where
\[
 Q = v^\top H w_3 + v_2^\top H w + \tfrac{1}{2} w^\top H w + \tfrac{1}{2}\mathcal T[v,v,w].
\]
When $h=0$ and $Q\ne 0$, the reverse half-step obeys $N(-t/2)=+N(t)/16+\mathcal O(t^5)$.

\paragraph{Grouping and the mixed response.}
Let $\mathcal P$ partition the updates and let $\mathcal Q$ merge some of its groups. For each group $G$ put $u_G=\sum_{i\in G}u_i$. The joint drift is independent of the partition, so $N_{\mathcal P}-N_{\mathcal Q}=C_{\mathcal Q}-C_{\mathcal P}$. By bilinearity of the Hessian,
\[
 w_{\mathcal P}-w_{\mathcal Q}
 =\sum_{B\in\mathcal Q}\ \sum_{\substack{G<H,\ G,H\in\mathcal P\\G,H\subset B}}
 \nabla^2 z_\theta[u_G,u_H] .
\]
Each pair inside a merged group moves into a single response. Theorem~\ref{thm:interaction-scaling} gives $s^3\langle v,w_{\mathcal P}-w_{\mathcal Q}\rangle_p+O(s^4)$ for the difference in corrections. Its sign depends on the projection.

\paragraph{Reverse prediction.}
Write $R(s)=N(s)-c_\nu s^\nu$ with $|R(s)|\le K|s|^{\nu+1}$. Writing $P_m-Y=(P_*-Y)+(P_m-P_*)$ (App.~\ref{app:rep-prec}, Eq.~\eqref{eq:split}), substitution cancels the monomial and gives $|L|\le K(2^{-\nu}+2^{-\nu-1})t^{\nu+1}$. For small $t>0$, $|Y|\ge |c_\nu|t^\nu/2^{\nu+1}$. The relative local error is therefore $O(t)$. The measurement contribution satisfies $|M_m|/|P_*|=|\widehat N_m(t)/N(t)-1|$. These two ratios use different denominators. The additive identity holds for signed errors before normalization.

\paragraph{Minimal counterexample and sharp sign-recovery threshold (Eq.~\eqref{eq:resolution}).}
Following the eight-state construction of \citet{Ji2026}, label outputs by independent uniform signs $X,Y,Z\in\{-1,+1\}$ and set $\ell_\pm(a,b)=aX+bY+ab(\kappa Z\pm cX)$ with $c>0$. At base $(0,0)$ the distribution is uniform, so all single-axis finite responses, the Fisher matrix (identity), the mixed-response norm $\sqrt{\kappa^2+c^2}$, and the normal curvature $\|(I-P_T)w_\pm\|_p^2=\kappa^2$ relative to $T=\operatorname{span}\{X,Y\}$ coincide. Along $a=b=s$, independence yields $N_\pm=\log\cosh(s\pm cs^2)-\log\cosh(s)+\log\cosh(\kappa s^2)=\pm cs^3+\tfrac12(c^2+\kappa^2)s^4+\mathcal O(s^5)$, giving strictly opposite signs at small $s>0$; conversely, setting $c=0$ makes the cubic term vanish while $\kappa^2$ can be arbitrarily large. For Eq.~\eqref{eq:resolution}, writing $D e_D - C e_C = \frac{D-C}{2}(e_D+e_C) + \frac{D+C}{2}(e_D-e_C)$ and dividing by $N=D-C\ne 0$ gives $(\widehat N-N)/N=(e_D+e_C)/2+(e_D-e_C)/(2\chi)$. When $C,D>0$ and $D>C$, the infimum of $D(1+e_D)-C(1+e_C)$ over $|e_D|,|e_C|\le\varepsilon$ is $(D+C)(\chi-\varepsilon)$, attained at $e_D=-\varepsilon,e_C=+\varepsilon$; it is strictly positive iff $\varepsilon<\chi$ (and symmetrically $\varepsilon<|\chi|$ for $D<C$).

Write $v_i=J_\theta u_i$, so $v=\sum_{i\in\mathcal S} v_i$ and $u_i^\top F_xu_k=\langle v_i,v_k\rangle_p$ for the output Fisher matrix $F_x$.

\begin{corollary}[Small-step persistence and random-sign prediction]
\label{cor:interaction}
Under the smoothness condition of Theorem~\ref{thm:interaction-scaling}, for fixed input $x$ and candidate directions $\{u_i\}_{i\in\mathcal{S}}$ with $\sum_{i\in\mathcal{S}}\|v_i\|_p^2>0$, any sign assignment $\sigma\in\{-1,+1\}^{|\mathcal{S}|}$ satisfies
\begin{equation}
\label{eq:joint_cross}
R_0(\sigma)
:= \lim_{s\to 0}\frac{K_x\!\big(s\sum_{i\in\mathcal{S}} \sigma_i u_i\big)}{\sum_{i\in\mathcal{S}} K_x(s\sigma_i u_i)}
= \frac{\big\|\sum_{i\in\mathcal{S}}\sigma_i v_i\big\|_p^2}{\sum_{i\in\mathcal{S}}\|v_i\|_p^2},
\end{equation}
and under independent uniform random signs $\sigma_i\in\{-1,+1\}$, $\mathbb{E}_\sigma[R_0(\sigma)] = 1$.
\end{corollary}

\paragraph{Proof of Corollary~\ref{cor:interaction}.}
The same expansion gives $K_x(su)=\tfrac12s^2 u^\top F_x u+o(s^2)$, where $F_x$ is the output Fisher matrix. With $v_i=J_\theta u_i$, we have $u_i^\top F_xu_k=\langle v_i,v_k\rangle_p$. Assume $\sum_i\|v_i\|_p^2>0$. Replacing $u_i$ by $\sigma_i u_i$ leaves the leading term of $A$ unchanged. Dividing the joint and individual expansions by $s^2/2$ and taking the limit gives
\[
R_0(\sigma)=\frac{\|\sum_i\sigma_i v_i\|_p^2}{\sum_i\|v_i\|_p^2}
=1+\frac{2\sum_{i<k}\sigma_i\sigma_k\langle v_i,v_k\rangle_p}{\sum_i\|v_i\|_p^2}.
\]
Independent uniform signs satisfy $\mathbb E[\sigma_i\sigma_k]=0$ for $i\ne k$, hence $\mathbb E[R_0(\sigma)]=1$. \hfill$\square$

\subsection{Codeword Conditioning and Counterexamples}

\paragraph{Proof of Proposition~\ref{prop:codeword-cond}, finite-perturbation remainder, and fixed-depth propagation.}
Write $a=d_a$, $b=d_b$, $y=a+b$, $j=d_U=y+r$, $c_3=j-(1-\delta)y=\delta y+r$, and $N(a,b,c_3)=F_p((1-\delta)(a+b)+c_3)-F_p(a+b)$. The exact gradients are $\nabla_a N=\nabla_b N=(1-\delta)g(j)-g(y)=(g(j)-g(y))-\delta g(j)$ and $\nabla_{c_3}N=g(j)$. Aligning each perturbation $\Delta c_i\in[-u|c_i|,u|c_i|]$ with the sign of its gradient yields Eq.~\eqref{eq:codeword-cond}, and dividing numerator and denominator by $C+D$ gives Eq.~\eqref{eq:kappa_factor} ($\kappa_\delta=B_\delta/|\chi|$). Since $g(j)=tHv+\mathcal{O}(t^2)$ (with $H=\nabla^2 F_p(0)$, the block diagonal matrix with blocks $(\mathrm{diag}(p_\tau)-p_\tau p_\tau^\top)/T$), $g(j)-g(y)=\mathcal{O}(t^2)$, $|a|+|b|=\mathcal{O}(t)$, and $|c_3|=\mathcal{O}(|\delta|t+t^2)$, the numerator is $\mathcal{O}(|\delta|t^2+t^3)$; dividing by $|N|=\Theta(t^3)$ ($h=v^\top Hw\ne 0$) gives $\kappa_\delta=\mathcal{O}(1+|\delta|/t)$. For the lower bound, first scale all three codewords by $1+\varepsilon$: the directional derivative is $g(j)^\top j-g(y)^\top y=2ht^3+\mathcal{O}(t^4)$, giving $\kappa_\delta\ge 2-\mathcal{O}(t)$. Second, scale only $c_3$ by $1+\varepsilon$: the derivative is $g(j)^\top c_3=\delta t^2 v^\top Hv+\mathcal{O}((1+|\delta|)t^3)$. Because $h\ne 0$ implies $v^\top Hv>0$ by Cauchy--Schwarz, for $|\delta|\ge Kt$ (sufficiently large fixed $K$) this yields $\Omega(|\delta|/t)$; combining both regimes completes the proof. The bit schedule follows from $u\asymp 2^{-B_{\min}}$ and $|\delta|=\Theta(t^\alpha)$. \hfill$\square$

\emph{Finite-perturbation remainder.} Write $\Phi(y,r)=F_p(y+r)-F_p(y)$ under fixed base, bounded derivatives, $h\ne 0$, and bounded $\delta$. Let $e=\delta a+\delta b=\mathcal{O}(ut)$ and $f=\delta c_3-\delta e=\mathcal{O}(u(t^2+|\delta|t))$ be the decoded perturbations to $y$ and $r$ within a small perturbation ball around $(y,r)$. Expanding $\Phi$ along the segment to $(y+e,r+f)$ bounds the second-order remainder by $\mathcal{O}(\|r\|\|e\|^2+\|e\|\|f\|+\|f\|^2)$; dividing by $|N|=\Theta(t^3)$ yields $\mathcal{O}(u^2(1+|\delta|/t))$, which is subdominant to the first-order term $\mathcal{O}(u(1+|\delta|/t))$ whenever $u$ is sufficiently small.

\emph{Fixed-depth boundary-rounding recurrence.} At each layer $\ell$, let $E_{\ell-1}$ bound the single-branch errors, $T_{\ell-1}$ the previous-layer mixed error, and $T_\ell^-$ the pre-rounding mixed error at layer $\ell$. On a smooth, fixed-route path with shared exact base stream and exact sublayer arithmetic, the local mixed map has bounded sensitivity to the incoming mixed state and $\mathcal{O}(t)$ sensitivity to single-branch perturbations, giving $T_\ell^-\le L_\ell T_{\ell-1}+M_\ell t E_{\ell-1}$. Rounding $(a^-,b^-,c_3^-)$ at the layer exit injects $r^+-r^-=\delta c_3-\delta(\delta a+\delta b)=\mathcal{O}(u(t^2+|\delta_\ell|t))$ into the mixed channel, so $T_\ell\le(1+\mathcal{O}(u))T_\ell^-+\mathcal{O}(u(t^2+|\delta_\ell|t))$. Together with $E_\ell=\mathcal{O}(ut)$, induction over fixed depth $L$ yields $T_L=\mathcal{O}(u(t^2+\delta_* t))$ with $\delta_*=\max_\ell|\delta_\ell|$ and hence $|\widehat N/N-1|=\mathcal{O}(u(1+\delta_*/t))$. This sufficient upper bound holds for boundary-only rounding under a shared exact base; hidden-layer matching lower bounds would additionally require suffix sensitivity assumptions.

\begin{proposition}[Resolution when the cubic coefficient vanishes]
\label{prop:quartic}
Use the encoding, perturbation model and fixed base distribution of Proposition~\ref{prop:codeword-cond}. Let $t\downarrow0$, $a=ta_1+O(t^2)$, $b=tb_1+O(t^2)$, $v=a_1+b_1$, $y=a+b$, $j=y+t^2w+O(t^3)$, and $H=\nabla^2 F_p(0)$. Assume $V=v^\top Hv>0$, $v^\top Hw=0$ and $N=F_p(j)-F_p(y)=Qt^4+O(t^5)$ with $Q\ne0$. For fixed logit coordinates and a fixed split, define
\[
 R=\langle |a_1|+|b_1|,|Hw|\rangle+\langle |w|,|Hv|\rangle .
\]
For any bounded leakage schedule, the first-order componentwise condition number obeys
\[
 \kappa_\delta(t)=\Theta\!\left(1+\frac{R}{t}+\frac{|\delta|}{t^2}\right).
\]
It stays bounded exactly when $R=0$ and $|\delta|=O(t^2)$. For $R>0$, exact pairing gives $\kappa_0(t)\sim R/(|Q|t)$. The increase in $\log_2\kappa_0$ per halving tends to one bit.
\end{proposition}

\begin{proof}
Let $L_\delta=|N|\kappa_\delta$. The gradient formula in Eq.~\eqref{eq:codeword-cond} applies also when the cubic coefficient vanishes. At zero leakage, $g(j)-g(y)=t^2Hw+O(t^3)$ and $g(j)=tHv+O(t^2)$ give $L_0=t^3R+O(t^4)$. Changing leakage shifts the two gradients on the single responses by $-\delta g(j)$ and shifts the third codeword by $\delta y$. The triangle inequality gives $|L_\delta-L_0|\le K|\delta|t^2$ for a constant $K$, proving the upper bound.

Scaling just the third codeword gives
\[
 L_\delta\ge |g(j)^\top(j-y+\delta y)|=\big|\delta t^2(V+O(t))+O(t^4)\big|
\]
because the order-$t^3$ term from $j-y$ vanishes. Thus $L_\delta\gtrsim|\delta|t^2$ for $|\delta|\ge M t^2$ and sufficiently large fixed $M$. If $R>0$, for $|\delta|\le c t$ with $c>0$ small enough the bound on $|L_\delta-L_0|$ gives $L_\delta\gtrsim Rt^3$. For larger $|\delta|$ the third-codeword bound controls both terms.

It remains to lower-bound $L_\delta$ for $R=0$ and small leakage. Scale all three codewords together. The directional derivative is $g(j)^\top j-g(y)^\top y$. Writing $\mathcal T=\nabla^3F_p(0)$, Taylor expansion of $x^\top g(x)-2F_p(x)$, whose cubic term is $\mathcal T[x,x,x]/6$, yields
\[
 g(j)^\top j-g(y)^\top y=2N+\tfrac12 t^4\mathcal T[v,v,w]+O(t^5).
\]
Here $F_p$ is the smooth log-partition function minus its linear term. Its third derivative is the third central moment. Let $\bar v_i$ denote the base mean of $v$ at the position containing coordinate $i$. With the position weights included in $H$, we have
$\mathcal T[v,v,w]=\sum_i(v_i-\bar v_i)^2(Hw)_i$. For $R=0$, $v_i(Hw)_i=0$ for every $i$ because $|v_i|\le |a_{1i}|+|b_{1i}|$. The remaining $\bar v_i^2(Hw)_i$ terms sum to zero within each position because the corresponding Hessian block has zero column sums. Hence $L_\delta\ge |2Qt^4+O(t^5)|$. Combining bounds and dividing by $|N|$ proves the claim.
\end{proof}

The overlap $R$ depends on the coordinates in which relative perturbations act. Even a change of logit offset can alter the conditioning of stored values. The proposition addresses exact quartic scaling. In an empirical near-orthogonal direction a small nonzero cubic term can reappear as the step shrinks.

\paragraph{Numerical check.}
We checked the gradient against central differences along its worst componentwise direction in $150$-digit arithmetic. Alongside the uniform example below we used $p=(1,2,3,4)/10$, $v=(2,-1,0,0)$ and $w=(0,0,4,-3)$. We set $a=t(v/2+\lambda w)$, $b=t(v/2-\lambda w)$ and $j=tv+t^2w+\beta t^3v$, for $\lambda,\beta\in\{0,1\}$. For $\delta\in\{0,t^2/32,t/32,-t/32,1/32\}$ and $t=2^{-k}$ with $k\in\{4,8,12,16,24,32\}$, all $240$ relative discrepancies were below $10^{-30}$. Across $40$ curves the last two scales gave growth rates within $4.66\times10^{-6}$ bits per halving of the predicted exponents.

\paragraph{Quartic counterexample and deterministic RTNE checks.}
Take the uniform four-state base with $v=(1,-1,0,0)$, $w=(0,0,1,-1)$, $y=tv$, $r=t^2w$, and $j=y+r$ ($h=0$). The encodings below share $y,j,C,D,\chi$ and $N=\log[(\cosh t+\cosh t^2)/(\cosh t+1)]=t^4/4+\mathcal{O}(t^6)$. Holding the single-branch split fixed at $a=b=tv/2$, exact pairing ($\delta=0$) gives $\kappa_\delta\to 2$ whereas scaled leakage ($\delta=t/32$) gives $t\kappa_\delta\to 1/8$; separately, an overlapping split $a=t(v/2+w)$, $b=t(v/2-w)$ at $\delta=0$ gives $t\kappa_\delta\to 4$. Thus even leakage proportional to $t$ can cost a bit per halving for a quartic signal. In deterministic RTNE across binary precisions $p_{\mathrm{bit}}\in\{8,11,24\}$ and $t=2^{-k}$ ($k=4,8,\dots,32$; $168/168$ points verified in exact rational and $190$-digit arithmetic), the symmetric overlapping pair cancels identically ($Q(-u)=-Q(u)$, $24/24$ hits, zero error), whereas adding a constant shift breaks symmetry and restores third-order absolute error ($8/24$ hits, $5$ sign flips, $E=\Theta(1/t)$); swapping the last two entries leaves fifth-order error ($24/24$ hits, max $E=1.53\times 10^{-5}$). Similarly, with an inexact $(1/3,2/3)t$ split, $\delta=0$ yields fifth-order error ($24/24$) while $\delta=t/32$ yields third-order error ($11/24$, $6$ sign flips).

\paragraph{Proof of Theorem~\ref{thm:finite-perturbation}.}
Write $a=d_a$, $b=d_b$, $r=d_U-y$, $j=y+r$, $c_3=r+\delta y$. Perturb the three words by $u(a\odot\alpha,b\odot\beta,c_3\odot\gamma)$, where the components of all three directions range independently over $[-1,1]$. The decoded errors are
\[
 e=\Delta a+\Delta b=ut\xi+O(ut^2),\qquad
 f=\Delta c_3-\delta e=ut^2\zeta+O(ut^3+u|\delta|t).
\]
Here $\xi=a_1\odot\alpha+b_1\odot\beta$ and $\zeta=w\odot\gamma$. Componentwise addition of the two independent intervals gives the full box $|\xi|\le|a_1|+|b_1|$, independently of $|\zeta|\le|w|$. In particular, $a_{1i}=-b_{1i}$ leaves a radius $2|a_{1i}|$ in $\xi_i$.

Let $L=(g(j)-g(y))^\top e+g(j)^\top f$. For $0\le s\le1$ put $H_j(s)=F_p''(j+s(e+f))$ and $H_y(s)=F_p''(y+se)$. Subtract the two Taylor formulas at the same integration parameter:
\[
 \Delta N-L=\int_0^1(1-s)\left[
 e^\top(H_j(s)-H_y(s))e+2e^\top H_j(s)f+f^\top H_j(s)f\right]ds .
\]
The Hessian is locally Lipschitz. Thus $H_j-H_y=O(t^2+u|\delta|t)$ and $H_j-H=O(t)$. The first integrand term is $O(u^2t^4+u^3|\delta|t^3)$ and the last is $O(u^2(t^4+\delta^2t^2))$. Expanding the middle term gives, uniformly over the box and $|\delta|\le d_0$ for fixed $d_0$,
\[
 \Delta N=L+u^2t^3\xi^\top H\zeta+O(u^2 D_\delta),\qquad D_\delta=t^4+|\delta|t^2.
\]
This shared integral retains the cancellation between the two terms quadratic in $e$.

Let $P=t^3+|\delta|t^2$ in the cubic case and $P=D_\delta+Rt^3$ in the quartic case. Proposition~\ref{prop:codeword-cond} gives $\sup|L|=u|N|\kappa_\delta\asymp uP$ with $P\ge D_\delta$ for $t\le1$. Hence $W=\sup|\Delta N|\lesssim uP+u^2t^3M_*$. To obtain a lower bound, take first a maximizing direction for $|L|$ and its negative. Half the difference of the two output changes cancels the bilinear term, giving $W\ge c uP-Cu^2 D_\delta\ge c uP/2$ for sufficiently small $u$, independently of $t$. Next use a maximizing direction for $M_*$ and its negative. Half the sum cancels $L$, so $u^2t^3M_*\le W+Cu^2 D_\delta\lesssim W$. These two bounds give the claimed orders after division by $|N|$. For $h\ne0$ the linear term absorbs the bilinear bound. Constants may depend on the fixed paths, base and leakage bound. At $\delta=0$, solving the two-sided bounds for the largest admissible $u$ at a fixed sufficiently small tolerance gives Table~\ref{tab:precision-law}. \hfill$\square$

\paragraph{One interaction, three bit costs.}
In the two-position construction of \S\ref{sec:theory}, $v=(d,0)$, $w=(0,z)$, $v^\top Hv=1/4$ and $h=0$. The first position contributes zero correction. The second contributes half of $\log[(1+\cosh(t^2))/2]$, so $Q=1/8$. The second Hessian block is $(I/4-\mathbf1\mathbf1^\top/16)/2$. For $\boldsymbol{\rho}=0$ we have $R=M_*=0$. For $\boldsymbol{\rho}=d$, $R=0$ but $M_*=4\cdot 2/32=1/4$. The four cross entries all equal $-1/32$, the radii are 2 and 1, and constant signs attain the bound. For $\boldsymbol{\rho}=z$, $R=M_*=1/2$. Theorem~\ref{thm:finite-perturbation} gives all three slopes. For example, in the middle case choose perturbations at the second position $\Delta a=ut(1,1,0,0)$ and $\Delta r=ut^2(0,0,1,1)$, with every other perturbation zero. Then
\[
 \widehat N=\frac12\left[\log\frac{e^{ut}+e^{ut^2}\cosh(t^2)}{e^{ut}+1}-\frac{ut^2}{2}\right]
 =-\frac{u^2t^3}{8}+\frac{(u^2+2)t^4}{16}+O_u(t^5).
\]
The next construction realizes the bilinear term with a specified sequence of rounded operations.

\paragraph{Checks of the coefficients.}
For opposite perturbations let $L_\pm=(N_+-N_-)/2$ and $J=(N_++N_-)/2-N$. For $\boldsymbol{\rho}=0$ perturb $r$ by $ur$ at the second position. For $\boldsymbol{\rho}=d$ use the preceding direction. For $\boldsymbol{\rho}=z$ set $\Delta a=ut z$ at the second position. The respective normalized quantities
\[
 \frac{|L_\pm|}{u|N|},\qquad \frac{t|J|}{u^2|N|},\qquad
 \frac{t|L_\pm|}{u|N|}
\]
approach $2,1,2$. We also checked the second ratio in the single-position example above with the same additions to $y$ and $r$, splitting the change in $y$ equally between its two halves. Its limit is 1. At $t=2^{-k}$ for $k=16,24,\ldots,56$ we evaluated each KL from its logits at 150 and 220 decimal digits with $u=2^{-8}$ and with $u=2^{-8}t^\beta$ for the predicted slopes $\beta$. All normalized values agreed across precisions within $10^{-35}$ and were within $10^{-3}$ of their limits at both final scales. The checks probe specific directions. The supremum follows from the proof.

\subsection{A deterministic rounding path}\label{app:roundpath}
Use the $\boldsymbol{\rho}=d$ split from \S\ref{sec:theory}, with second-position coordinates indexed from zero. Write $B$ for the number of significand bits including the leading bit and $u=2^{-B}$. Use round-to-nearest with ties to even, denoted by $\mathrm{RN}$. For even $B$ the rounded values of $5/3$ and $2/3$ differ from their exact values by $-2u/3$ and $u/3$, respectively. Indeed $2^B\equiv1\bmod 3$, and the spacings in the two binades are $2u$ and $u$. Their difference $1-u$ is representable. Scaling by a power of two preserves these ratios within the normal range, as does simultaneous negation. Thus for the dyadic coordinates of the example,
\[
 L(x)=\mathrm{RN}\big(\mathrm{RN}(5x/3)-\mathrm{RN}(2x/3)\big)=(1-u)x .
\]
Products are rounded separately. Both changed coordinates stay in the radius-$u$ componentwise box.

Apply $L$ to $a_0=t$ and $r_2=t^2$. Set $\ell=t^2$, $Z=2+e^\ell+e^{-\ell}$, $x=e^{-ut}-1$ and $z=e^{(1-u)\ell}-e^\ell$. The partition sums for the unmodified, first-only, second-only and joint changes are $Z,Z+x,Z+z,Z+x+z$. The mean terms and the terms in $F(y)$ cancel in the four-way difference. Averaging over the two positions gives
\[
 N_{ar}-N_a-N_r+N
 =\tfrac12\log\frac{Z(Z+x+z)}{(Z+x)(Z+z)}
 =\tfrac12\log\left(1-\frac{xz}{(Z+x)(Z+z)}\right).
\]
Both $x$ and $z$ are negative. Since $x=-ut(1+O(ut))$ and $z=-ut^2(1+O(t^2))$, the difference has leading term $-u^2t^3/32$. Dividing by $N$ proves Eq.~\eqref{eq:crosspath}. Moving the first change to $b_0=-t$ gives $x=e^{ut}-1$ and a positive coupling. These two paths have identical exact inputs and identical componentwise condition numbers.

\paragraph{Computational check.}
We evaluated the five paths at $k=8,\ldots,54$ and $B=8,10,\ldots,24$ using exact rational rounding. CPU BF16 and FP32 agreed coordinate by coordinate at $B=8,24$. We evaluated the four-state KL expressions with 125 and 180 decimal digits. The two sets of normalized readings differed by less than $10^{-45}$. At $B=8,k=18$, changing $a_0$ alone gives $N_a/N=1.000000004$ and changing $r_2$ alone gives $N_r/N=0.99609947$. Changing both gives $N_{ar}/N=-0.00390052$.

Figure~\ref{fig:roundpath} in \S\ref{sec:theory} displays both panels of this check.

\paragraph{A linear-time bound on the coupling.}
For $c=|a_1|+|b_1|$ and $d=|w|$, let $U=c^\top |H|d$. Then
\[
 M_*\le U\le 3 M_* .
\]
The first inequality is the triangle inequality. Write $U=D_0+O_0$ for its diagonal and off-diagonal contributions. Multiply both radii by the same vector of independent uniform signs. The expected bilinear form is $D_0$, so $D_0\le M_*$. Since the Fisher blocks have nonpositive off-diagonal entries, taking all positive signs gives $|D_0-O_0|\le M_*$. Thus $U\le 2D_0+|D_0-O_0|\le3M_*$. Per position the sum is
$\sum_i p_i c_i[(1-p_i)d_i+\sum_{j\ne i}p_jd_j]$ before averaging. Prefix and suffix sums evaluate the inner sums in linear time over the vocabulary. This test separates zero and nonzero coupling for the specified leading responses.

\subsection{Layerwise Suffix-Gradient Sensitivity}
\label{app:suffix}
At layer exit $\ell$, write $(p^a_\ell,p^b_\ell,p^r_\ell)$ for the derivatives of the exact suffix output $N$ with respect to the physical channels $(a_\ell,b_\ell,r_\ell)$, holding the base stream fixed. For $y_\ell=a_\ell+b_\ell$, store $c_\ell=r_\ell+\delta_\ell y_\ell$. Decoding subtracts $\delta_\ell y_\ell$ from $c_\ell$. The chain rule gives the absolute sensitivity
\[
 S_\ell=\langle|a_\ell|,|p^a_\ell-\delta_\ell p^r_\ell|\rangle+
 \langle|b_\ell|,|p^b_\ell-\delta_\ell p^r_\ell|\rangle+
 \langle|c_\ell|,|p^r_\ell|\rangle .
\]
Under independent boundary boxes with radii $u_\ell$, the worst first-order absolute change is $\sum_\ell u_\ell S_\ell$ by independent maximization of the linear terms~\citep{Solovyev2018}. Include only boundaries that undergo rounding. This formula concerns perturbations of stored states with exact intervening arithmetic. With exact states and suffix derivatives fixed, $S_\ell$ is a sum of terms $|A_i+B_i\delta_\ell|$. An optimal leakage is any weighted median of the roots $-A_i/B_i$ for $B_i\ne0$ with weights $|B_i|$, since the total weight on either side is then at most half the total. If all slopes vanish every choice is optimal.

\clearpage
\section{DeltaPass Algorithms and Error Analysis}
\label{app:operators}

\begin{algorithm}[htbp]
\caption{DeltaPass with one copy of the base weights}
\label{alg:deltapass}
\footnotesize\raggedright
\begin{algorithmic}[1]
\REQUIRE Read-only BF16 or block-scaled FP8 weights $\theta$, compact update $\Delta\theta$, input $x$, linear kernel $\textsf{mode}$ (three BF16 slices or two FP16 slices)
\STATE $h\leftarrow \mathrm{Embed}(x)$ (FP32);\; $\Delta h\leftarrow 0$;\; $\widehat{\mathrm{gap}}_{\mathrm{cell}}\leftarrow +\infty$
\FOR{$\ell = 1$ \textbf{to} $L$}
  \STATE $(u,\Delta u)\leftarrow \mathrm{SphericalRMSNorm}(h,\Delta h)$ \hfill \eqref{eq:rms}
  \STATE $(q,\Delta q,k,\Delta k,v,\Delta v)\leftarrow\mathrm{DualLinear}_{\textsf{mode}}(u,\Delta u;\theta_\ell^{\mathrm{qkv}},\Delta\theta_\ell^{\mathrm{qkv}})$; apply RoPE to both streams using FP64 tables \hfill \eqref{eq:linear},\,\eqref{eq:outer_rtne}
  \STATE $(o,\Delta o)\leftarrow \mathrm{RowGatedGQA}(q,\Delta q,k,\Delta k,v,\Delta v)$ \hfill \eqref{eq:attn}
  \STATE $(o_{\mathrm{out}},\Delta o_{\mathrm{out}})\leftarrow \mathrm{DualLinear}_{\textsf{mode}}(o,\Delta o;\theta_\ell^{\mathrm{o}},\Delta\theta_\ell^{\mathrm{o}})$; $(h,\Delta h)\leftarrow (h{+}o_{\mathrm{out}},\Delta h{+}\Delta o_{\mathrm{out}})$ \hfill \eqref{eq:linear}
  \STATE $(u,\Delta u)\leftarrow \mathrm{SphericalRMSNorm}(h,\Delta h)$
  \IF{layer $\ell$ is MoE}
    \STATE $(y,\Delta y,\mathrm{gap}_\ell)\leftarrow \mathrm{GroupedMoE}_{\textsf{mode}}(u,\Delta u;\theta_\ell,\Delta\theta_\ell)$; $\widehat{\mathrm{gap}}_{\mathrm{cell}}\leftarrow \min(\widehat{\mathrm{gap}}_{\mathrm{cell}},\mathrm{gap}_\ell)$ \hfill \eqref{eq:moe}
  \ELSE
    \STATE $(y,\Delta y)\leftarrow \mathrm{CoupledSwiGLU}_{\textsf{mode}}(u,\Delta u;\theta_\ell^{\mathrm{mlp}},\Delta\theta_\ell^{\mathrm{mlp}})$
  \ENDIF
  \STATE $(h,\Delta h)\leftarrow (h{+}y,\Delta h{+}\Delta y)$
\ENDFOR
\STATE $(z,\Delta z)\leftarrow \mathrm{ChunkedHead}(\mathrm{SphericalRMSNorm}(h,\Delta h))$
\STATE \textbf{return} $\widehat K_x=\mathrm{CumulantKL}(z,\Delta z),\;\widehat{\mathrm{gap}}_{\mathrm{cell}}$ \hfill \eqref{eq:kl}
\end{algorithmic}
\end{algorithm}

Algorithm~\ref{alg:deltapass} takes either one update or the combined update $U$. To compute $C$, sum the individual $\Delta z$ values before applying CumulantKL. On MoE models, $\widehat{\mathrm{gap}}_{\mathrm{cell}}$ records the minimum router-logit margin monitored for Assumption~\ref{assump:h}~(H2) (App.~\ref{app:moe-gates}).

\subsection{Attention Workspace and Two-Pass Error}
\label{app:prop1}

\paragraph{Attention workspace.}
Storing both score matrices $(S_{ij},\Delta S_{ij})$ for $H$ query heads and sequence length $S$ takes $\mathcal{O}(HS^2)$ space in GPU memory. For one candidate, the fused Triton kernel streams key and value tiles of width $B_c=32$ twice. Each block holds $\mathcal{O}(B_r B_c)$ score entries on chip for $B_r\in\{16,32\}$ query rows and writes only $(O,\Delta O)$. The PyTorch fallback processes $B_r=128$ rows at a time, using $\mathcal{O}(HB_r S)$ temporary score entries.

\begin{proposition}[Two-point logit-increment error]
\label{prop:tp}
Write $\eta=\|U\|_F/\|\theta\|_F$ for relative update size. Let $z$ and $\Delta z^*$ be exact base logits and logit response, and let $u_{32}=2^{-24}$ denote FP32 unit roundoff. For FP32 forward rounding errors $e_1^{(L)},e_2^{(L)}$ with equal RMS norm $\sigma=\Theta(u_{32}\|z\|_2)$ and correlation $\rho_L$, if $\|\Delta z^*\|_2=\Theta(\eta\|z\|_2)$, then
\begin{equation}
\label{eq:tp_scale}
\frac{\sqrt{\mathbb{E}\|e_1^{(L)}-e_2^{(L)}\|_2^2}}{\|\Delta z^*\|_2} = \Theta\!\left(\frac{\sqrt{1-\rho_L}\,u_{32}}{\eta}\right),
\end{equation}
and whenever $|\Delta\theta_{ij}|<\tfrac{1}{2}\mathrm{ULP}_{\mathrm{dir}}(\theta_{ij})$ everywhere, $\operatorname{fl}(\theta+\Delta\theta)=\theta$ yields weight erasure (relative error $1.0$).
\end{proposition}

\paragraph{Proof of Proposition~\ref{prop:tp}.}

Write $\sigma_i^2=\mathbb E\|e_i^{(L)}\|^2$ and $\rho_L=\mathbb E\langle e_1^{(L)},e_2^{(L)}\rangle/(\sigma_1\sigma_2)$ for positive norms. Expanding the square gives
\[
 \mathbb E\|e_1^{(L)}-e_2^{(L)}\|^2=(\sigma_1-\sigma_2)^2+2\sigma_1\sigma_2(1-\rho_L).
\]
For equal norms $\sigma_1=\sigma_2=\sigma$ the first term vanishes.
Taking the square root and substituting $\sigma=\Theta(u_{32}\|z\|_2)$ and $\|\Delta z^*\|_2=\Theta(\eta\|z\|_2)$ gives Eq.~\eqref{eq:tp_scale}.
Let $\mathrm{ULP}_{\mathrm{dir}}(\theta_{ij})$ be the spacing to the next representable value in the direction of the update. If every perturbed entry moves by less than half this spacing, rounding to nearest yields identical weights for both passes. The computed response is zero, with relative error one for any nonzero exact response. \hfill$\square$

\paragraph{Effect on small KL values.}
For exact centered responses $c_j^*$ and errors $\tilde e_j=\hat c_j-c_j^*$, define
\[
D_{\mathrm{KL}}^{\mathrm{quad}}=\frac{1}{2T}\sum_j\|c_j^*\|_{p_j}^2>0,\qquad
\varepsilon_p^2=\frac{\sum_j\|\tilde e_j\|_{p_j}^2}{\sum_j\|c_j^*\|_{p_j}^2}.
\]
Expanding the quadratic approximation gives
\begin{equation*}
\frac{\widehat{D}_{\mathrm{KL}}^{\mathrm{quad}}-D_{\mathrm{KL}}^{\mathrm{quad}}}{D_{\mathrm{KL}}^{\mathrm{quad}}} = \frac{2\sum_j\langle c_j^*,\tilde{e}_j\rangle_{p_j}}{\sum_j\|c_j^*\|_{p_j}^2} + \varepsilon_p^2.
\end{equation*}

By Cauchy--Schwarz, the first term lies in $[-2\varepsilon_p,2\varepsilon_p]$. For small errors it can move a decision across a threshold in either direction. With mean-zero noise its expectation vanishes, leaving a positive bias of $\mathbb E[\varepsilon_p^2]$. For $\varepsilon_p>2$ the quadratic approximation overestimates $D_{\mathrm{KL}}^{\mathrm{quad}}$ for every noise direction. Weight erasure gives the opposite extreme: $\tilde e_j=-c_j^*$ and the measured KL is zero.

\subsection{Exact Operator Identities and Algorithms}

Our implementation draws on sliced products~\citep{Ogita2005,Ozaki2012,Mukunoki2020,Ootomo2022,Ootomo2024} and stable readouts~\citep{Higham2019,Higham2020}. The recurrence propagates the full finite change. Derivative methods supply separate local controls~\citep{Martins2003,Griewank2008,Fike2011,Bettencourt2019,HoD-Net2022}.
\label{app:kl}

Write $x'=x+\Delta x$, $W'=W+\Delta W$, and $b'=b+\Delta b$. The identities below compute exact finite changes in real arithmetic. Each returns zero when both the input and parameter increments vanish, so the same property holds by composition.

\paragraph{Affine layers and LoRA.}
With row vectors, $x'W'+b'-(xW+b)=\Delta x\,W+x'\Delta W+\Delta b$ includes the product $\Delta x\,\Delta W$.
For $\Delta W=(\alpha_{\mathrm{LoRA}}/r)A^\top B^\top$, we compute $x'\Delta W$ as two rank-$r$ contractions. If the base model already contains an unmerged adapter, apply $A_t^\top B_t^\top$ to both $x$ and $\Delta x$ with the same scaling. For $A_{t+1}=A_t+\Delta A$ and $B_{t+1}=B_t+\Delta B$, the exact update has rank at most $2r$:
\[
\Delta W=\frac{\alpha_{\mathrm{LoRA}}}{r}
\left(A_t^\top\Delta B^\top+\Delta A^\top B_{t+1}^\top\right)
=\frac{\alpha_{\mathrm{LoRA}}}{r}
\begin{bmatrix}A_t^\top & \Delta A^\top\end{bmatrix}
\begin{bmatrix}\Delta B^\top\\ B_{t+1}^\top\end{bmatrix}.
\]
This factorization retains $\Delta A^\top\Delta B^\top$ without forming or subtracting dense adapter matrices.

\paragraph{RMSNorm and LayerNorm.}
Use $\langle u,v\rangle_d=d^{-1}\sum_i u_i v_i$. Let $v_x=\|x\|_d^2$, $\nu=\sqrt{v_x+\epsilon_{\mathrm{ln}}}$, and $\nu'=\sqrt{\|x'\|_d^2+\epsilon_{\mathrm{ln}}}$. For LayerNorm, first subtract the coordinate means from $x$ and $\Delta x$ separately.
When $v_x\ge\epsilon_{\mathrm{ln}}$, write $\alpha_{\mathrm{rad}}=\langle x,\Delta x\rangle_d/v_x$ and $\Pi_x^\perp\Delta x=\Delta x-\alpha_{\mathrm{rad}}x$. Orthogonality gives
\[
(1+\alpha_{\mathrm{rad}})^2\nu^2-{\nu'}^2
=\alpha_{\mathrm{rad}}(2+\alpha_{\mathrm{rad}})\epsilon_{\mathrm{ln}}-\|\Pi_x^\perp\Delta x\|_d^2.
\]
For $1+\alpha_{\mathrm{rad}}\ge0$, rationalizing the radial coefficient gives
\begin{equation}
\label{eq:rms}
\Delta(x/\nu)\!=\!\frac{\Pi_x^\perp\Delta x}{\nu'}\!+\!\frac{\alpha_{\mathrm{rad}}(2{+}\alpha_{\mathrm{rad}})\epsilon_{\mathrm{ln}}{-}\|\Pi_x^\perp\Delta x\|_d^2}{\nu\nu'\big((1{+}\alpha_{\mathrm{rad}})\nu{+}\nu'\big)}x.
\end{equation}
If $1+\alpha_{\mathrm{rad}}<0$, we evaluate the radial coefficient $(1+\alpha_{\mathrm{rad}})/\nu'-1/\nu$ directly because both contributions are negative.
Both branches satisfy $\nu/\sqrt{v_x}\le\sqrt{2}$. For $v_x<\epsilon_{\mathrm{ln}}$, we avoid division by $v_x$ and use
\[
\Delta(x/\nu)=\frac{\Delta x}{\nu'}-\frac{\langle\Delta x,2x+\Delta x\rangle_d}{\nu\nu'(\nu+\nu')}x.
\]

\paragraph{Causal grouped-query attention.}
For score increments $\Delta S_{ij}=((\Delta q_i)k_j^\top+q'_i(\Delta k_j)^\top)/\sqrt{d_h}$ and base attention probabilities $P_{ij}$, center each causal row as $c_{ij}:=\Delta S_{ij}-\mathbb{E}_{P_i}[\Delta S_i]$ for $j\le i$. Anchor the values at the first token, $\tilde V_j:=V_j-V_0$~\citep{Xiao2024StreamingLLM}. With $Z_i:=\sum_{j\le i}P_{ij}\operatorname{expm1}(c_{ij})\ge 0$, $D_i:=\sum_{j\le i}P_{ij}\Delta V_j$, $\tilde O_i:=\sum_{j\le i}P_{ij}\tilde V_j$, and $\tilde A'_i:=\sum_{j\le i}P_{ij}\operatorname{expm1}(c_{ij})(\tilde V_j+\Delta V_j)$, the anchored implementation of Eq.~\eqref{eq:cov-attn} is
\begin{equation}
\label{eq:attn}
\Delta O_i = D_i + \frac{\tilde{A}'_i - Z_i(\tilde{O}_i + D_i)}{1 + Z_i},
\qquad O_i = \tilde{O}_i + V_0,
\end{equation}
where anchoring is disabled for first-token outliers that are not attention sinks. The covariance is invariant to a constant shift of $V$.
Centering the score increments gives $\sum_{j\le i}P_{ij}c_{ij}=0$. By Jensen's inequality, $1+Z_i=\sum_{j\le i}P_{ij}e^{c_{ij}}\ge1$. Both probability rows sum to one, so subtracting the same anchor $V_0$ from the values at both endpoints preserves $\Delta O_i$. In the notation of Eq.~\eqref{eq:attn},
\[
P'_{ij}=\frac{P_{ij}e^{c_{ij}}}{1+Z_i},\qquad
O'_i-V_0=\frac{\tilde O_i+D_i+\tilde A'_i}{1+Z_i}.
\]
Subtracting $\tilde O_i$ gives Eq.~\eqref{eq:attn}, including the correction $-Z_iD_i$ in the numerator.
Since $\operatorname{expm1}(c)=c+\phi_2(c)$, centering also gives $Z_i=\sum_jP_{ij}\phi_2(c_{ij})=\mathcal O(\eta^2)$ for $c_{ij}=\mathcal O(\eta)$.

Algorithm~\ref{alg:attn_cumulant} disables the anchor on rows that assign little probability to an unusually large first value. For both score and value products, the sliced kernel scales each operand row and column by a power of two before the two-slice FP16 contractions and restores the scale in FP32 (Corollary~\ref{cor:attn_2s}).

\paragraph{Activation functions.}
Let $u_{\max}=\max(u,u')$ and $u_{\min}=\min(u,u')$. Then
\[
\Delta\sigma(u)=-\operatorname{sgn}(\Delta u)\sigma(u_{\max})\sigma(-u_{\min})\operatorname{expm1}(-|\Delta u|),
\qquad
\Delta\mathrm{SiLU}(u)=\sigma(u')\Delta u+u\Delta\sigma(u).
\]
The argument of $\operatorname{expm1}$ is always nonpositive.
For $\Delta\mathrm{GELU}=\Phi(x')\Delta x+x\Delta\Phi$, put $m=(x+\Delta x/2)/\sqrt{2}$ and $\delta=\Delta x/(2\sqrt{2})$. In $\Delta\Phi=\tfrac12(\operatorname{erf}(m+\delta)-\operatorname{erf}(m-\delta))$ the even powers cancel. For $|\Delta x|\le0.05$, truncation after degree five gives error at most $2\cdot120|\delta|^7/(7!\sqrt{\pi})\le1.450\times10^{-14}$ since $\sup_z|H_6(z)e^{-z^2}|=120$. For the product $x\Delta\Phi$, the corresponding bound is $1.320\times10^{-14}$, using $\sup_z|\sqrt{2}zH_6(z)e^{-z^2}|\approx103.21$.

\paragraph{Top-$k$ routing.}
In a mixture-of-experts (MoE) layer, let $\mathcal E,\mathcal E'$ be the active expert sets with routing weights $\alpha,\alpha'$. We propagate changes through retained experts and add or subtract the contributions of experts that enter or leave:
\begin{equation}
\label{eq:moe}
\begin{aligned}
\Delta\mathrm{MoE}(x)
&= \sum_{e\in\mathcal{E}\cap\mathcal{E}'}\!\big(\alpha'_e\Delta E_e(x)+\Delta\alpha_e E_e(x)\big)\\[-2pt]
&\quad + \sum_{e\in\mathcal{E}'\setminus\mathcal{E}}\!\alpha'_e E'_e(x')
 - \sum_{e\in\mathcal{E}\setminus\mathcal{E}'}\!\alpha_e E_e(x),
\end{aligned}
\end{equation}
where a centered exponential tilt gives $\Delta\alpha_e$ when the normalization support stays fixed. The last two sums account for expert replacements (App.~\ref{app:moe-gates}).
For softmax normalized over a fixed selected set $\mathcal E$, define
\[
c_e=\Delta g_e-\sum_{j\in\mathcal E}\alpha_j\Delta g_j,\qquad
\Lambda_c=\operatorname{log1p}\!\left(\sum_{j\in\mathcal E}\alpha_j\operatorname{expm1}(c_j)\right).
\]
The exact weight change is $\Delta\alpha_e=\alpha_e\operatorname{expm1}(c_e-\Lambda_c)$. Selecting the top $k$ after softmax and renormalizing gives the same weights. Without renormalization, compute $c_e$ and $\Lambda_c$ over all experts. A gated shared expert contributes the additional increment $\Delta(\sigma(w_s^\top x)E_{\mathrm{sh}}(x))$.

When the selected set changes, Eq.~\eqref{eq:moe} separates retained, entering, and departing experts. For retained experts we use $\alpha'_e-\alpha_e$ and account for the rounding in Corollary~\ref{cor:moe_cross}. For a small replacement jump, an alternative for routing normalized over the selected set is $\Delta\alpha_e=\alpha_e\operatorname{expm1}(\Delta g_e-\log(1+\lambda))$, where $L=\log\sum_{j\in\mathcal E}e^{g_j}$ and
\[
\lambda=\sum_{j\in\mathcal E\cap\mathcal E'}\alpha_j\operatorname{expm1}(\Delta g_j)
+\sum_{j\in\mathcal E'\setminus\mathcal E}e^{g'_j-L}
-\sum_{j\in\mathcal E\setminus\mathcal E'}\alpha_j.
\]
Here $1+\lambda$ is the ratio of the new and old normalizers.

\paragraph{Grouped dispatch.}
For $N$ tokens and $E$ experts, concatenate the two sets of indices into an $N\times 2k$ table. Replace duplicate entries in the second set by the sentinel $E$. A stable sort and a histogram over $[0,E]$ give the token groups and tile schedule for two three-slice kernels: the gate and up projections, then SwiGLU and the down projection. Mask sentinel outputs to zero and invert the permutation to combine the contributions in Eq.~\eqref{eq:moe}.

\paragraph{CumulantKL.}
\begin{definition}[Centered KL readout (CumulantKL)]
\label{def:cumulant-kl}
At readout position $j$ with base logits $z_j$, response $\Delta z_j$, $p_j=\operatorname{softmax}(z_j)$, and $q_j=\operatorname{softmax}(z_j+\Delta z_j)$, let $\hat{\mu}_j:=\operatorname{fl}(\langle p_j,\Delta z_j\rangle)$, $c_j:=\Delta z_j-\hat{\mu}_j\mathbf{1}$, $m_j:=\mathbb{E}_{p_j}[c_j]$, and $r_j:=\mathbb{E}_{p_j}[\phi_2(c_j)]\ge 0$ with $\phi_2(c):=e^c-1-c$. Shift invariance gives $\log(1+m_j+r_j)-m_j$, which factorizes for all $m_j>-1$ as
\begin{equation}
\label{eq:kl}
D_{\mathrm{KL}}(p_j\|q_j)
= \operatorname{log1pmx}(m_j) + \operatorname{log1p}\!\left(\frac{r_j}{1+m_j}\right),
\end{equation}
where $\operatorname{log1pmx}(u):=\log(1+u)-u$. We evaluate $\operatorname{log1pmx}$ and $\phi_2$ by Horner's rule near zero, with a shifted log-domain fallback and selective FP64 summation (App.~Alg.~\ref{alg:attn_cumulant}). We average the resulting KL values over positions.
\end{definition}
The residual mean $m_j=\mathcal{O}(u_{32}\eta)$ can exceed the quadratic signal $r_j$; Eq.~\eqref{eq:kl} isolates its second-order contribution and sums nonnegative terms $p_{j,v}\phi_2(c_{j,v})$ across vocabulary chunks.
For any constant shift of $\Delta z_j$, denoted by $c_j$, shift invariance gives
\[
D_{\mathrm{KL}}(p_j\|q_j)=\log\mathbb E_{p_j}[e^{c_j}]-\mathbb E_{p_j}[c_j]
=\log(1+m_j+r_j)-m_j.
\]
Factoring $1+m_j+r_j=(1+m_j)(1+r_j/(1+m_j))$ gives Eq.~\eqref{eq:kl} for $m_j>-1$.
For $|m|<10^{-2}$ we approximate $\operatorname{log1pmx}(m)$ as $-m^2(\tfrac12-\tfrac13m+\tfrac14m^2-\tfrac15m^3)$ (truncation error $\le1.7\times10^{-13}$).

For each vocabulary entry write $\ell_0=\log p$, $\ell=\ell_0+c$. The FP32 branch evaluates $p\phi_2(c)$ as follows:
\begin{itemize}[leftmargin=*,nosep]
\item For $|c|<0.5$, use a $16$-term Horner series for $\phi_2$ (truncation error $<10^{-16}$).
\item For $c>20$ or $(p<2^{-126}$ and $c\ge0.5)$, use $\exp(\min(\ell,80))-p(1+c)$.
\item Otherwise use $p(\operatorname{expm1}(c)-c)$.
\end{itemize}
For a constant shift $a\mathbf{1}$ and $\sum_v\hat p_v=1+\delta_p$, centering leaves $\zeta=-\delta_p a$. The resulting expression is
\[
\log\!\big(1+(1+\delta_p)(e^\zeta-1)\big)-(1+\delta_p)\zeta
=-\tfrac12\delta_p^3(1+\delta_p)a^2+\mathcal O(\delta_p^4 a^3).
\]
We clamp negative readouts to zero.

\paragraph{FP64 tail criterion.}
Let $\mathcal U_j=\{v:-10{,}000<\ell_{0,v}<\ln(2^{-126}),\ |c_{j,v}|>0\}$ and $n=|\mathcal U_j|$. Algorithm~\ref{alg:attn_cumulant} evaluates the row in FP64 log space if $n>0$ and
\[
\max_{v\in\mathcal U_j}\left\{\ell_{0,v}+
\max\big(\log\phi_2(c_{j,v}),\,\log|\operatorname{expm1}(c_{j,v})|\big)\right\}
+\ln n>\ln(2^{-151}).
\]
The threshold in probability space is one quarter of the smallest positive FP32 subnormal.

\begin{algorithm}[htbp]
\caption{Row-gated attention and CumulantKL}
\label{alg:attn_cumulant}
\footnotesize
\begin{algorithmic}[1]
\REQUIRE Attention tiles $(Q,\Delta Q,K,\Delta K,V,\Delta V)$, logits $(z,\Delta z)$, sequence length $S$, vocabulary size $n_{\mathrm{vocab}}$
\STATE For head $m$, set $o_m=\mathbf{1}[\|V_{m,0}\|_2>4\,\mathrm{med}_{j\ge 1}\|V_{m,j}\|_2]$.
\STATE \textbf{First pass.} Stream causal key and value tiles ($B_c=32$). For row $i$, compute $m_i=\max_j S_{ij}$, $l_i=\sum_j e^{S_{ij}-m_i}$, $e_i=\sum_jP_{ij}\Delta S_{ij}$, $m'_i=\max_j(S_{ij}+\Delta S_{ij})$, and $P_{i,0}=e^{S_{i,0}-m_i}/l_i$.
\STATE Flag row $i$ if $m'_i-m_i-\log l_i-e_i+\log S>40$.
\STATE \textbf{Second pass.} Use anchor $a=V_0$. Set $a=0$ if $o_m=1$ and every row $i>0$ in the block has $P_{i,0}<0.01$.
\STATE Compute $\tilde V_j=V_j-a$, $\tilde V'_j=\tilde V_j+\Delta V_j$ and $\tilde O_i=\sum_j P_{ij}\tilde V_j$. Use row and column scaling for score and value products in both passes.
\IF{row $i$ is unflagged}
\STATE Set $c_{ij}=\Delta S_{ij}-e_i$. For $c_{ij}>80$ or $(P_{ij}<2^{-126}$ and $c_{ij}\ge1)$, evaluate $P_{ij}\operatorname{expm1}(c_{ij})$ as $\exp(S_{ij}-m_i-\log l_i+c_{ij})-P_{ij}$. Compute $\Delta O_i$ by Eq.~\eqref{eq:attn}.
\ELSE
\STATE Compute $w_j=\exp(S_{ij}+\Delta S_{ij}-m'_i)$ and $\Delta O_i=(\sum_j w_j\tilde V'_j)/(\sum_j w_j)-\tilde O_i$.
\ENDIF
\STATE Recover $O_i=\tilde O_i+a$. In mixed blocks with $o_m=1$, recompute rows $i>0$ with $P_{i,0}<0.01$ using $a=0$.
\STATE \textbf{CumulantKL.} For each logit row set $\ell_0=\operatorname{log\_softmax}(z)$, $p=\exp(\ell_0)$, $c=\Delta z-\langle p,\Delta z\rangle\mathbf{1}$, $\ell=\ell_0+c$, $m=\langle p,c\rangle$.
\IF{the FP64 tail criterion in \S\ref{app:kl} holds}
\STATE Evaluate the row in FP64 log space.
\ELSIF{$\max_v\ell_v+\ln n_{\mathrm{vocab}}\le80$ and $m>-0.5$}
\STATE Accumulate $r=\sum_v p_v\phi_2(c_v)$ as in \S\ref{app:kl} and evaluate Eq.~\eqref{eq:kl}.
\ELSE
\STATE Evaluate $\operatorname{logsumexp}(\ell)-m$ with a shift by $\max_v\ell_v$.
\ENDIF
\STATE Clamp the row KL to zero if negative. Average over readout positions.
\end{algorithmic}
\end{algorithm}

\subsection{Numerical Error Bounds}

\paragraph{Single-response bound.}
A rounded base activation affects both streams. For example, if the input $x$ in Eq.~\eqref{eq:linear} has error $e$, the error entering $x\Delta W$ is $e\Delta W$. It shrinks with the update. This coupling allows the base trajectory to carry ordinary rounding error while the change stream resolves a much smaller signal.

For fixed routes or dense layers, Assumption~\ref{assump:h} (App.~\ref{app:thm}) requires bounded layer gains and base error, direct rounding proportional to the increment, and router margins sufficient to recover both supports. From the first changed layer $l^*$, increments scale with $\eta$ relative to layer scale. Weight changes are $\mathcal O(\eta)$.

\begin{theorem}[Same-cell conditioned propagation bound]
\label{thm:bound}
Under Assumption~\ref{assump:h} with fixed expert sets, for $l\ge l^*$ let $\varepsilon_l:=\|\widehat{\Delta h}^{(l)}-\Delta h^{(l)}\|_2/\|\Delta h^{(l)}\|_2$ and $\kappa_l:=L_{\mathrm{tan},l}\|\Delta h^{(l-1)}\|_2/\|\Delta h^{(l)}\|_2$ ($\kappa_{l^*}=0$). Set $\varepsilon_l=0$ for $l<l^*$ by convention. If the bound below stays at most one at each depth,
\begin{equation}
\label{eq:bound}
\varepsilon_L \le u_{32}\sum_{l=l^*}^L\!\left(\prod_{k=l+1}^L\kappa_k\right)\!\big(c_{\mathrm{dir},l}+c_{\mathrm{base},l}\big),
\end{equation}
where the two coefficients bound direct rounding and base error coupling. If $\|\Delta z\|_2\ge c_z\eta$, then $\varepsilon_{\mathrm{logit}}:=\|\widehat{\Delta z}-\Delta z\|_2/\|\Delta z\|_2=\mathcal{O}(u_{32})$.
\end{theorem}

\emph{Proof sketch.} For $l\ge l^*$, split $\widehat{\Delta h}^{(l)}-\Delta h^{(l)}=r_{\mathrm{dir}}+r_{\mathrm{tan}}+r_{\mathrm{base}}$ (direct rounding, tangent transport, base-stream drift). Since $\mathcal{D}_l(h,0;0)=0$, (H1a)--(H4) bound each term at scale $\eta$. Dividing by $\|\Delta h^{(l)}\|_2$ cancels $\eta$ and yields Eq.~\eqref{eq:bound} by induction (App.~\ref{app:thm}).

The bound is uniform in $\eta$ for fixed depth and uniformly bounded gains and coefficients. On the 2,048-token Qwen2.5-14B trajectories at $\eta=10^{-7}$, evaluating the recurrence with measured gains and local errors gave 2.58--4.13 times the observed final-layer error with FP64 rotary tables (App. Table~\ref{tab:ulp-decomp}). At route changes, jump conditioning also matters (Corollary~\ref{cor:moe_cross}).

At readout the relevant size is the standard deviation of the response under $p$. Proposition~\ref{prop:instantiation} gives the variance and range conditions under which the centered readout retains relative accuracy in each drift.

\label{app:thm}

\begin{assumption}[Uniform same-cell regularity]
\label{assump:h}
In MoE layers, a \emph{cell} has a fixed active Top-$k$ expert set $\mathcal{E}$, and $\mu_{\mathrm{cell}}$ is the minimum gap between the $k$-th and $(k{+}1)$-th router logits across both endpoints. Over $\eta\in[10^{-10},10^{-3}]$, let $s_l:=\sqrt{\|h^{(l)}\|_d^2+\epsilon_{\mathrm{ln}}}$ and $l^*$ be the first perturbed layer, with $\eta$-uniform constants:
\begin{itemize}[leftmargin=1.1em,nosep,itemsep=1pt,topsep=1.5pt]
\item \textbf{(H1a)} trajectory regularity: uniform tangent gain $L_{\mathrm{tan},l}$, bounded base-drift coupling and $s_{l-1}/s_l$, and base drift $\|e_{\mathrm{base}}^{(l-1)}\|_2\le B_{l-1}u_{32}s_{l-1}$ (sufficient recursion $B_l=a_l+L_l(s_{l-1}/s_l)B_{l-1}$ below); \textbf{(H1b)} local direct rounding $\|r_{\mathrm{dir}}\|_2\le c_{\mathrm{dir},l}u_{32}\|\Delta h^{(l)}\|_2$;
\item \textbf{(H2)} inductive two-endpoint MoE gap: at each MoE layer $\ell$, $\mu_{\mathrm{cell},\ell}>2\max_{j}\max\{\|e_{g,\ell,j}\|_\infty,\|e_{g',\ell,j}\|_\infty\}$, ensuring $(\widehat{\mathcal{E}}_\ell,\widehat{\mathcal{E}}'_\ell)=(\mathcal{E}_\ell,\mathcal{E}'_\ell)$;
\item \textbf{(H3)} $\|\Delta\theta_l\|\le C_\theta\eta$; \quad \textbf{(H4)} $c_h\eta s_l\le\|\Delta h^{(l)}\|_2\le C_h\eta s_l$ for $l\ge l^*$.
\end{itemize}
\end{assumption}

\subsubsection{Three-Slice BF16 Products and Tile Reduction}

\begin{proposition}[Exact splitting and outer round-to-nearest reduction]
\label{prop:bf16s3}
Let $\tilde{\gamma}_m:=2m u_{32}/(1-2m u_{32})$ and $\gamma_m:=m u_{32}/(1-m u_{32})$.
\begin{enumerate}[leftmargin=*,nosep,itemsep=1.5pt]
\item \emph{Exact splitting.} For $a\in\mathbb F_{32}$ with $a=0$ or $2^{-110}\le|a|<(2-2^{-8})2^{127}$, greedy BF16 splitting gives $a_0+a_1+a_2=a$ exactly. For BF16 weights $w$, each product $a_rw$ is exact in FP32 if it is zero or in the normal FP32 range. The same holds for finite E4M3FN weights converted to BF16 (Corollary~\ref{cor:fp8_embed}).
\item \emph{Tile reduction.} Model the block fused multiply-add~\citep{Fasi2021} within each tile of width $B_K$ by $3B_K$ sequential round-toward-zero (RTZ) steps. Assume $6B_K u_{32}+N_K u_{32}<\tfrac12$ and that products and partial sums are zero or in the normal FP32 range. Starting each tile at zero and summing $N_K$ tiles in FP32 with round-to-nearest, ties-to-even (RTNE), gives
\begin{equation}
\label{eq:bf16s3_det}
|\hat{y}_i{-}\langle a,w_i\rangle|
\le \big((1{+}2^{-7}{+}2^{-15})(1{+}\gamma_{N_K})\tilde{\gamma}_{3B_K} + \gamma_{N_K}\big)\|a\|_2\|w_i\|_2
\end{equation}
and $\hat y_i=0$ for $a=0$. A general FP32 scale per FP8 tile replaces $\gamma_{N_K}$ by $\gamma_{N_K+1}$.
\end{enumerate}
\end{proposition}

The split and reduction are
\begin{equation}
\label{eq:s3_split}
a_0 := \operatorname{fl}_{\mathrm{bf16}}(a),\qquad
a_1 := \operatorname{fl}_{\mathrm{bf16}}(a-a_0),\qquad
a_2 := \operatorname{fl}_{\mathrm{bf16}}(a-a_0-a_1),
\end{equation}
\begin{equation}
\label{eq:outer_rtne}
\hat{y}_i = \bigoplus_{b=1}^{N_K}\!\Big(\big(\langle a_2^{(b)},w_i^{(b)}\rangle \oplus_{\mathrm{tc}} \langle a_1^{(b)},w_i^{(b)}\rangle\big) \oplus_{\mathrm{tc}} \langle a_0^{(b)},w_i^{(b)}\rangle\Big).
\end{equation}
Here $\oplus_{\mathrm{tc}}$ denotes accumulation within a tile and $\bigoplus$ denotes the outer RTNE reduction.

\paragraph{Exact splitting.}
Zero gives three zero slices. Otherwise write $a=\pm k2^{e-23}$ with $e=\lfloor\log_2|a|\rfloor\in[-110,127]$ and $2^{23}\le k<2^{24}$. The strict upper bound excludes the BF16 overflow midpoint. Rounding to BF16 gives $a_0=\pm q_0 2^{e-7}$ and leaves an exact FP32 residual $r_1=a-a_0$ on the grid $2^{e-23}$, with $|r_1|\le 2^{e-8}$.

If $r_1=0$ or $|r_1|=2^{e-8}$, then $a_1=r_1$. Otherwise $e_1=\lfloor\log_2|r_1|\rfloor\le e-9$. The BF16 spacing is $\max(2^{e_1-7},2^{-133})\le2^{e-16}$. Where the spacing is $2^{-133}$, $r_1$ is already representable since $e-23\ge-133$. In every case $r_2=r_1-a_1$ is an integer multiple of $2^{e-23}$ with $|r_2|\le2^{e-17}$. Its integer coefficient has magnitude at most $64$, so $a_2=r_2$ exactly, including BF16 subnormals.

The slice magnitudes satisfy
\[
|a_0|\le(1+2^{-8})|a|,\quad |a_1|\le(2^{-8}+2^{-17})|a|,\quad
|a_2|\le2^{-17}|a|,\quad \sum_r|a_r|\le(1+2^{-7}+2^{-15})|a|.
\]
Two BF16 significands have at most eight bits each, so their product fits in the $24$-bit FP32 significand.

\paragraph{Tile reduction.}
With unit roundoff $2u_{32}$ in the sequential RTZ model, the computed tile sum $\hat t_b$ satisfies
\begin{align*}
|\hat{t}_b-\langle a^{(b)},w_i^{(b)}\rangle| &\le \tilde{\gamma}_{3B_K}\sum_{r=0}^2\langle|a_r^{(b)}|,|w_i^{(b)}|\rangle \le (1+2^{-7}+2^{-15})\tilde{\gamma}_{3B_K}\|a^{(b)}\|_2\|w_i^{(b)}\|_2, \\
|\hat{t}_b| &\le \big(1+(1+2^{-7}+2^{-15})\tilde{\gamma}_{3B_K}\big)\|a^{(b)}\|_2\|w_i^{(b)}\|_2.
\end{align*}
Outer RTNE summation contributes at most $\gamma_{N_K}\sum_b|\hat t_b|$. Applying Cauchy--Schwarz across tiles gives Eq.~\eqref{eq:bf16s3_det}. Under independent mean-zero rounding, the typical growth of the outer error is $\mathcal O(\sqrt{N_K}u_{32})$, compared with $\mathcal O(N_Ku_{32})$ for coherent rounding errors~\citep{Higham2019,Ootomo2022}. \hfill$\square$

\subsubsection{Local Rounding Bounds}

\begin{lemma}[Coupled RMSNorm in FP32]
\label{lem:rmsnorm_round}
Consider the three RMSNorm branches in \S\ref{app:kl} in IEEE FP32 with $u=u_{32}=2^{-24}$, $\gamma_k=ku/(1-ku)$, $(2d+10)u\le\tfrac14$, and no overflow or underflow. With $v_x,\nu,\nu'$ as above, let $r_{\mathrm{rms}}=\|\Delta x\|_d/\nu'$. For $v_x>0$, write $\alpha=\langle x,\Delta x\rangle_d/v_x$, $\beta_{\mathrm{rad}}=1+\alpha$, $\Pi_x^\perp\Delta x=\Delta x-\alpha x$, and $\varrho=\nu/\sqrt{v_x}$. Then:
\begin{enumerate}[leftmargin=*,itemsep=2pt]
\item \emph{Zero increments.} If $\Delta x=0$, then $\widehat{\Delta(x/\nu)}=0$ in every branch.
\item \emph{(Branch~1: $v_x\ge\epsilon_{\mathrm{ln}}$, $\beta_{\mathrm{rad}},\hat{\beta}_{\mathrm{rad}}\ge 0$)} Under $\gamma_{2d+6}((1+r_{\mathrm{rms}})^2+\varrho r_{\mathrm{rms}})\le\tfrac{1}{30}$,
\[
\big\|\widehat{\Delta(x/\nu)}-\Delta(x/\nu)\big\|_2 \le C_1(r_{\mathrm{rms}},\varrho)\,\gamma_{2d+6}\,\frac{\|\Delta x\|_2}{\nu'},
\]
where $C_1(r_{\mathrm{rms}},\varrho)=\mathcal{O}((1+r_{\mathrm{rms}})^2+\varrho r_{\mathrm{rms}}(1+r_{\mathrm{rms}}))$ (with $C_1(1,\sqrt{2})\le 96$ on $\|\Delta x\|_d\le\tfrac{1}{2}\nu$, since ${\nu'}^2\ge(\sqrt{v_x}-\tfrac{1}{2}\nu)^2+\epsilon_{\mathrm{ln}}=(\tfrac{5}{4}-\varrho^{-1})\nu^2\ge\tfrac{1}{4}\nu^2$).
\item \emph{(Branch~2: $v_x\ge\epsilon_{\mathrm{ln}}$, $\beta_{\mathrm{rad}},\hat{\beta}_{\mathrm{rad}}<0$)} Under $\gamma_{2d+6}(1+r_{\mathrm{rms}})^2\le\tfrac{1}{20}$, $\|\widehat{\Delta(x/\nu)}-\Delta(x/\nu)\|_2\le 8(1+r_{\mathrm{rms}})^2\gamma_{2d+6}(\|\Delta x\|_2/\nu'+\|\Delta x\|_2/\nu)$.
\item \emph{(Branch~3: $v_x<\epsilon_{\mathrm{ln}}$)} $\|\widehat{\Delta(x/\nu)}-\Delta(x/\nu)\|_2\le 14\,\gamma_{d+5}\|\Delta x\|_2/\nu'$.
\item \emph{(Gain layer)} For $\mathcal{D}_{\mathrm{rms}}(x,\Delta x;\gamma_{\mathrm{rms}},\Delta\gamma_{\mathrm{rms}})=\Delta\gamma_{\mathrm{rms}}\odot(x/\nu)+(\gamma_{\mathrm{rms}}+\Delta\gamma_{\mathrm{rms}})\odot\Delta(x/\nu)$,
\[
\big\|\widehat{\mathcal{D}}_{\mathrm{rms}}-\mathcal{D}_{\mathrm{rms}}\big\|_2 \le C_{\mathrm{rms}}\,\gamma_{2d+6}\!\left(\|\gamma_{\mathrm{rms}}+\Delta\gamma_{\mathrm{rms}}\|_\infty\frac{\|\Delta x\|_2}{\nu'}+\|\Delta\gamma_{\mathrm{rms}}\odot(x/\nu)\|_2\right),
\]
which gives the direct-rounding bound (H1b) of Assumption~\ref{assump:h} under (H4).
\end{enumerate}
\end{lemma}

\begin{proof}
Zero increments give zero in each branch. For $v_x\ge\epsilon_{\mathrm{ln}}$, standard inner-product bounds~\citep{Higham2002} give
\begin{align*}
|\hat\alpha-\alpha|&\le\gamma_{2d+3}\|\Delta x\|_d/\sqrt{v_x},\\
\|\widehat{(\Pi_x^\perp\Delta x)}-\Pi_x^\perp\Delta x\|_d&\le\gamma_{2d+6}\|\Delta x\|_d,\\
|\hat r_\perp-\|\Pi_x^\perp\Delta x\|_d^2|&\le4\gamma_{2d+6}\|\Delta x\|_d^2,
\end{align*}
where $\hat r_\perp$ is the computed squared norm of the orthogonal component.

On branch~1, $\beta_{\mathrm{rad}}\sqrt{v_x}\le \nu'$ gives $|\hat \nu'-\nu'|\le3.5(1+r_{\mathrm{rms}})^2\gamma_{2d+6}\nu'$. The denominator $D_{\mathrm{rad}}=\nu\nu'(\beta_{\mathrm{rad}}\nu+\nu')$ has nonnegative terms and $\hat D_{\mathrm{rad}}\ge\tfrac23D_{\mathrm{rad}}$. Applying the bounds above to $\alpha(2+\alpha)\epsilon_{\mathrm{ln}}$ and $\|\Pi_x^\perp\Delta x\|_d^2$ in Eq.~\eqref{eq:rms}, with $\epsilon_{\mathrm{ln}}/(\nu\nu')\le1$, gives claim~2.

On branch~2 the radial terms have the same sign. If rounding changes the sign of $\beta_{\mathrm{rad}}$, both $|\beta_{\mathrm{rad}}|$ and $|\hat \beta_{\mathrm{rad}}|$ are bounded by $|\hat\alpha-\alpha|$ up to rounding of the addition, and the branches agree at $\beta_{\mathrm{rad}}=0$ to within $\mathcal O(\gamma_{2d+6}\|\Delta x\|_2/\nu')$.
On branch~3, apply $2\sqrt{v_x}+\|\Delta x\|_d\le3(\nu+\nu')$ to the formula without division by $v_x$. Rounding the two gain products and their sum then gives claim~5. Under independent mean-zero rounding, the dependence on $d$ improves probabilistically from $\mathcal O(du_{32})$ to $\mathcal O(\sqrt d\,u_{32})$~\citep{Higham2019}.
\end{proof}

\begin{lemma}[Row-gated attention in FP32]
\label{lem:attndiff_round}
Consider an unflagged causal attention row $i$ in Eq.~\eqref{eq:attn} with head dimension $d_h$ and sequence length $S$. Let $\tilde V_j=V_j-V_0$, $\tilde V'_j=\tilde V_j+\Delta V_j$, and define
\begin{align*}
M_S^{\mathrm{abs}}&=\max_{j\le i}|Q_i||K_j^\top|/\sqrt{d_h},&
M_{\tilde V}&=\max_{j\le i}\|\tilde V'_j\|_2,\\
M_{\Delta S}^{\mathrm{abs}}&=\max_{j\le i}\big(|\Delta Q_i||K_j^\top|+(|Q_i|+|\Delta Q_i|)|\Delta K_j^\top|\big)/\sqrt{d_h},&
M_{\Delta V}&=\max_{j\le i}\|\Delta V_j\|_2.
\end{align*}
Assume $2M_{\Delta S}^{\mathrm{abs}}\le c_{\max}$, $(S+d_h+8)(1+M_S^{\mathrm{abs}})u_{32}\le\tfrac18$, and $C_Z e^{c_{\max}}(1+M_S^{\mathrm{abs}})\gamma_{S+d_h}M_{\Delta S}^{\mathrm{abs}}\le\tfrac12$, where $C_Z$ is the rounding constant for $Z_i$. Then:
\begin{enumerate}[leftmargin=*,itemsep=2pt]
\item \emph{Zero increments.} If $(\Delta Q_i,\Delta K,\Delta V)=0$, then $\widehat{\Delta O}_i=0$.
\item \emph{Anchored values.} A common shift $V_j\mapsto V_j+\mu_V$ leaves $\tilde V_j$ unchanged. The error satisfies
\[
\big\|\widehat{\Delta O}_i-\Delta O_i\big\|_2 \le C_{\mathrm{attn}}(c_{\max})\,(1+M_S^{\mathrm{abs}})\,\gamma_{S+d_h}\!\left(M_{\Delta V} + M_{\Delta S}^{\mathrm{abs}}\,M_{\tilde{V}}\right),
\]
where $C_{\mathrm{attn}}(c_{\max})=\mathcal O((1+c_{\max})^2e^{2c_{\max}})$. On rows with the anchor disabled, use $M_{\tilde V}=\max_{j\le i}\|V'_j\|_2$ instead.
\item \emph{Direct rounding.} Under (H3)--(H4), $M_{\Delta S}^{\mathrm{abs}},M_{\Delta V}=\mathcal O(\eta)$ and $M_S^{\mathrm{abs}}=\mathcal O(1)$. Division by $\|\Delta h^{(l)}\|_2\ge c_h\eta s_l$ therefore gives (H1b) with a constant independent of $\eta$.
\end{enumerate}
\end{lemma}

\begin{proof}
Zero increments give $D_i=\tilde A'_i=Z_i=0$. For nonzero increments, dot-product and softmax rounding give
\begin{align*}
|\hat S_{ij}-S_{ij}|&\le\gamma_{d_h+1}M_S^{\mathrm{abs}},&
|\widehat{\Delta S}_{ij}-\Delta S_{ij}|&\le\gamma_{2d_h+4}M_{\Delta S}^{\mathrm{abs}},\\
|\hat P_{ij}-P_{ij}|&\le C_P P_{ij}\gamma_{S+d_h}(1+M_S^{\mathrm{abs}}).
\end{align*}
Horner evaluation of $\operatorname{expm1}$ near zero gives
$|\hat Z_i-Z_i|\le C_Z e^{c_{\max}}(1+M_S^{\mathrm{abs}})\gamma_{S+d_h}M_{\Delta S}^{\mathrm{abs}}\le\tfrac12$.
Since $Z_i\ge0$, the computed denominator is at least $\tfrac12$. Every term in the error of $\tilde A'_i-Z_i(\tilde O_i+D_i)$ contains a factor $M_{\Delta S}^{\mathrm{abs}}$, while the direct error in $D_i$ scales with $M_{\Delta V}$. Substitution into Eq.~\eqref{eq:attn} gives the stated bound.
\end{proof}

\begin{corollary}[Two FP16 slices with BF16 weights]
\label{cor:bf16w_slice}
Partition the inner dimension into $N_K$ tiles of width $B_K\in\{32,64\}$. Scale each nonzero tile by the powers of two
\[
s_{a,b}=2^{\lfloor\log_2\|a^{(b)}\|_\infty\rfloor},\qquad
s_{w,b}=2^{\lfloor\log_2\|w_i^{(b)}\|_\infty\rfloor}.
\]
Zero tiles contribute zero. Suppress $b$ and write $u=a^{(b)}/s_{a,b}$, $\tilde w=w_i^{(b)}/s_{w,b}$. Split $u=u_0+u_1+r_u$ with $u_0=\operatorname{fl}_{\mathrm{fp16}}(u)$ and $u_1=\operatorname{fl}_{\mathrm{fp16}}(u-u_0)$, and round $\tilde w$ to one FP16 slice $\tilde w_0=\tilde w-r_w$.
Assume exact scaling, sequential RTZ accumulation within tiles, outer FP32 RTNE reduction, $4B_Ku_{32}+N_Ku_{32}<\tfrac12$, and products and partial sums that are zero or in the normal FP32 range. If each nonzero weight tile has $R=\max_k|\tilde w_k|/\min_{k:\tilde w_k\ne0}|\tilde w_k|\le2^{14}$, then $r_w=0$ and
\[
|\hat{y}_i-\langle a,w_i\rangle| \le \Big((1+\gamma_{N_K})C_{\mathrm{trunc},a}u_{32} + \big(1+2^{-10}+C_{\mathrm{trunc},a}u_{32}\big)(1+\gamma_{N_K})\tilde{\gamma}_{2B_K} + \gamma_{N_K}\Big)\|a\|_2\|w_i\|_2,
\]
where $C_{\mathrm{trunc},a}=\sqrt{4+(B_K-1)/4}$ ($\le3.43$ for $B_K=32$ and $\le4.45$ for $B_K=64$).
If $R>2^{14}$, scaled weights may be subnormal in FP16. Set $\beta=\tfrac12\sqrt{B_K-1}$. Replace the first $C_{\mathrm{trunc},a}$ by $C_{\mathrm{trunc}}=C_{\mathrm{trunc},a}+(1+C_{\mathrm{trunc},a}u_{32})\beta$ ($\le6.22$ for $B_K=32$) and multiply the term containing $\tilde\gamma_{2B_K}$ by $1+\beta u_{32}$.
\end{corollary}

\begin{proof}
Scaling places each nonzero tile maximum in $[1,2)$. For $R\le2^{14}$, all nonzero scaled weights are normal in FP16. Their eight BF16 significand bits fit in the eleven FP16 bits.

\emph{Activation residual.}
For $|u_k|\ge2^{-2}$, let $e=\lfloor\log_2|u_k|\rfloor$. The first rounding leaves $|r_{1,k}|=|u_k-u_{0,k}|\le2^{e-11}$. Equality gives an exactly representable residual. Otherwise the residual exponent is at most $e-12$ when $r_{1,k}\ne0$. Rounding this residual gives $|r_{u,k}|\le2^{e-23}$ in the normal range and $|r_{u,k}|\le2^{-25}$ on the subnormal grid. Both bounds are at most $2u_{32}|u_k|$. For $|u_k|<2^{-2}$ the first residual is at most $2^{-14}$, so $|r_{u,k}|\le2^{-25}=u_{32}/2$. Since at most $B_K-1$ coordinates are this small and $\|u\|_2\ge1$,
\[
\|r_u\|_2^2\le4u_{32}^2\|u\|_2^2+\tfrac{B_K-1}{4}u_{32}^2
\le C_{\mathrm{trunc},a}^2 u_{32}^2\|u\|_2^2.
\]

\emph{Slice magnitudes.}
For $|u_k|\ge2^{-14}$, $|r_{1,k}|\le2^{-11}|u_k|$, so
$|u_{0,k}|+|u_{1,k}|\le(1+2^{-10})|u_k|+|r_{u,k}|$.
For smaller coordinates $|r_{1,k}|\le2^{-25}$, so RTNE gives $u_{1,k}=0$ and the same inequality holds. Taking norms yields
\[
\||u_0|+|u_1|\|_2\le(1+2^{-10}+C_{\mathrm{trunc},a}u_{32})\|u\|_2.
\]

\emph{Weight residual.}
For $R>2^{14}$, at most $B_K-1$ weights incur subnormal rounding, each by at most $u_{32}/2$. Thus $\|r_w\|_2\le\beta u_{32}\|\tilde w\|_2$, $\|\tilde w_0\|_2\le(1+\beta u_{32})\|\tilde w\|_2$, and
\[
|\langle u_0+u_1,r_w\rangle|\le(1+C_{\mathrm{trunc},a}u_{32})\beta u_{32}\|u\|_2\|\tilde w\|_2.
\]
Adding the truncation terms to the inner RTZ and outer RTNE bounds and applying Cauchy--Schwarz across tiles gives the result.
\end{proof}

\begin{corollary}[Two-slice attention products]
\label{cor:attn_2s}
For nonzero FP32 operands $a,b$ of length $K\in\{d_h,B_c\}$, scale by $s_a=2^{\lfloor\log_2\|a\|_\infty\rfloor}$ and $s_b=2^{\lfloor\log_2\|b\|_\infty\rfloor}$. Split $u=a/s_a=u_0+u_1+r_u$ and $v=b/s_b=v_0+v_1+r_v$ as in Corollary~\ref{cor:bf16w_slice}. The attention kernel computes
\[
\widehat{\langle a,b\rangle}_{\mathrm{2S}}=
\big((\widehat{\langle u_0,v_0\rangle}+\widehat{\langle u_0,v_1\rangle})+\widehat{\langle u_1,v_0\rangle}\big)(s_a s_b).
\]
A zero operand gives zero. Under exact scaling, the sequential RTZ model with $2Ku_{32}<\tfrac12$, and products and sums that are zero or normal in FP32,
\[
\begin{aligned}
\big|\widehat{\langle a,b\rangle}_{\mathrm{2S}}-\langle a,b\rangle\big|
&\le \Big(\big(4+(2+C_{\mathrm{trunc}}(K)u_{32})C_{\mathrm{trunc}}(K)\big)u_{32} \\[-2pt]
&\qquad + \alpha_K^2\big(\tilde{\gamma}_K+\gamma_2(1+\tilde{\gamma}_K)\big)\Big)\|a\|_2\|b\|_2 =: C_{\mathrm{2S}}(K)\,u_{32}\|a\|_2\|b\|_2,
\end{aligned}
\]
where $C_{\mathrm{trunc}}(K)=\sqrt{4+(K-1)/4}$ and $\alpha_K=1+2^{-10}+C_{\mathrm{trunc}}(K)u_{32}$.
For scores ($K=d_h$) and values ($K=B_c$, $N_c=\lceil S/B_c\rceil$ tiles), Lemma~\ref{lem:attndiff_round} still gives (H1b) under the corresponding small-error conditions. Replace the two score bounds by
\[
M_S^{\ell_2}=\max_{j\le i}\frac{\|Q_i\|_2\|K_j\|_2}{\sqrt{d_h}},\qquad
M_{\Delta S}^{\ell_2}=\max_{j\le i}\frac{\|\Delta Q_i\|_2\|K_j\|_2+\|Q'_i\|_2\|\Delta K_j\|_2}{\sqrt{d_h}},
\]
and $\gamma_{S+d_h}$ by $\mathcal O((C_{\mathrm{2S}}(d_h)+C_{\mathrm{2S}}(B_c)\sqrt{B_c}+N_c)u_{32})$.
\end{corollary}

\begin{proof}
Write $C=C_{\mathrm{trunc}}(K)$. Corollary~\ref{cor:bf16w_slice} gives $\|r_u\|_2\le Cu_{32}\|u\|_2$ and the same bound for $v$. For $|u_k|\ge2^{-13}$, the first residual is bounded by the representable FP16 value $2^{\lfloor\log_2|u_k|\rfloor-11}$, so $|u_{1,k}|\le2^{-11}|u_k|$. Otherwise the residual is at most $2^{-25}$ and rounds to zero. Hence the omitted product satisfies
\[
|\langle u_1,v_1\rangle|\le2^{-22}\|u\|_2\|v\|_2=4u_{32}\|u\|_2\|v\|_2.
\]
The remaining truncation error is $\langle u_0+u_1,r_v\rangle+\langle r_u,v\rangle$, bounded in magnitude by $(2+Cu_{32})Cu_{32}\|u\|_2\|v\|_2$.
The sum of absolute products over the three retained pairs is at most
$\langle|u_0|+|u_1|,|v_0|+|v_1|\rangle\le\alpha_K^2\|u\|_2\|v\|_2$.
Each inner product incurs the factor $\tilde\gamma_K$, and two FP32 additions contribute $\gamma_2(1+\tilde\gamma_K)$. Exact rescaling restores $\|a\|_2\|b\|_2$.

For a value tile with coefficient vector $p^{(b)}$, apply the bound columnwise. The error norm is at most
\[
C_{\mathrm{2S}}(B_c)u_{32}\|p^{(b)}\|_2\|V^{(b)}\|_F
\le C_{\mathrm{2S}}(B_c)\sqrt{B_c}\,u_{32}\|p^{(b)}\|_1\max_{j\in b}\|V_j\|_2.
\]
Summing the tiles in FP32 gives the factor $(1+\gamma_{N_c})C_{\mathrm{2S}}(B_c)\sqrt{B_c}\,u_{32}+\gamma_{N_c}$ multiplying $\|p\|_1\max_{j\le i}\|V_j\|_2$. The two coefficient rows satisfy $\|P_i\|_1=1$ and $\|P_i\odot\operatorname{expm1}(c_i)\|_1\le2e^{c_{\max}}M_{\Delta S}^{\ell_2}$, as required in Lemma~\ref{lem:attndiff_round}.
\end{proof}

\begin{corollary}[Exact conversion of FP8 weights]
\label{cor:fp8_embed}
Every finite \texttt{float8\_e4m3fn} code is exactly representable in FP16 and BF16. Nonzero codes are normal in both formats. With one FP32 block scale per tile, Proposition~\ref{prop:bf16s3} and Corollary~\ref{cor:bf16w_slice} hold with $\gamma_{N_K+1}$ in place of $\gamma_{N_K}$.
\end{corollary}

\begin{proof}
The $252$ finite nonzero codes have magnitudes from $2^{-9}$ to $448$ and at most four significand bits. Even the FP8 subnormals $m2^{-9}$ ($m=1,\dots,7$) exceed the smallest normal FP16 and BF16 values. Both signed zeros also convert exactly.

The checkpoint stores one FP32 scale per $128\times128$ block. Aligned tiles of width $B_K=64$ and height $B_N\in\{64,128\}$ share a single scale $\sigma_b$. Multiply the tile sum by $\sigma_b$ for three slices or $s_{a,b}\sigma_b$ for two, where $s_{a,b}$ is a power of two. For products and partial sums that are zero or normal in FP32, this adds at most one rounding step per tile. The scaled norm bound is
\[
\sum_b|\sigma_b|\,\|a^{(b)}\|_2\|w_q^{(b)}\|_2\le\|a\|_2\|W_i\|_2,
\qquad W_i^{(b)}=\sigma_b w_q^{(b)}.
\]
Power-of-two block scales retain $\gamma_{N_K}$.
\end{proof}

\subsubsection{Propagation Through the Network}

\paragraph{Proof of Theorem~\ref{thm:bound}.}
Before the first updated layer $l^*$, both exact and computed increments vanish, so we set $\varepsilon_l=0$. For $l\ge l^*$, write $h,\Delta h$ for the incoming states and suppress the common argument $\Delta\theta_l$. In an MoE layer, fix the endpoint expert sets and smoothly extend each branch by evaluating its gate weights and experts on that fixed support. By (H2) these extensions agree with the actual branches at the exact and computed endpoints. Use them also at the auxiliary state $(\hat h,\Delta h)$ and take the bounds in (H1a) on these extensions. No new routing decision is made at the auxiliary state. Adding and subtracting two exact evaluations gives
\begin{equation}
\label{eq:prop_recur_exact}
\begin{aligned}
\widehat{\Delta h}^{(l)}-\Delta h^{(l)}
&=\underbrace{\widehat{\mathcal D}_l(\hat h,\widehat{\Delta h})-\mathcal D_l(\hat h,\widehat{\Delta h})}_{\text{direct rounding }r_{\mathrm{dir}}}\\
&\quad+\underbrace{\mathcal D_l(\hat h,\widehat{\Delta h})-\mathcal D_l(\hat h,\Delta h)}_{\text{tangent transport }r_{\mathrm{tan}}}
+\underbrace{\mathcal D_l(\hat h,\Delta h)-\mathcal D_l(h,\Delta h)}_{\text{base drift }r_{\mathrm{base}}}.
\end{aligned}
\end{equation}

Assume inductively that $\varepsilon_{l-1}\le1$, so $\|\widehat{\Delta h}\|_2\le2\|\Delta h\|_2$. Condition (H1b) bounds the first term by $c_{\mathrm{dir},l}u_{32}\|\Delta h^{(l)}\|_2$. The local bounds above (Proposition~\ref{prop:bf16s3}, Lemmas~\ref{lem:rmsnorm_round}--\ref{lem:attndiff_round}, and Corollaries~\ref{cor:bf16w_slice}--\ref{cor:fp8_embed}) describe the contributions of linear layers, normalization, and attention to this term. By (H1a), the second term is at most $L_{\mathrm{tan},l}\varepsilon_{l-1}\|\Delta h\|_2$ in norm.

For the third term, suppose the base layer has local Lipschitz constant $L_l$ and local rounding error at most $a_l u_{32}s_l$. Starting from $\|e_{\mathrm{base}}^{(0)}\|_2\le B_0u_{32}s_0$, induction gives $\|e_{\mathrm{base}}^{(l)}\|_2\le B_lu_{32}s_l$ with
\[
B_l=a_l+L_l(s_{l-1}/s_l)B_{l-1}.
\]
Set $g(v)=\mathcal D_l(\hat h,v)-\mathcal D_l(h,v)$. Split $r_{\mathrm{base}}=g(0)+[g(\Delta h)-g(0)]$. Let $M_{\mathrm{param},l}$ and $L_{\mathrm{base},l}$ bound the coupling of base drift to the parameter and activation increments, respectively. Since $\mathcal D_l(h,0;0)=0$, (H1a), (H3), and (H4) give
\begin{align*}
\|g(0)\|_2 &\le M_{\mathrm{param},l}B_{l-1}u_{32}s_{l-1}C_\theta\eta, \\
\|g(\Delta h^{(l-1)})-g(0)\|_2 &\le L_{\mathrm{base},l}B_{l-1}u_{32}s_{l-1}C_h\eta s_{l-1}.
\end{align*}
Divide by $\|\Delta h^{(l)}\|_2\ge c_h\eta s_l$. The factor $\eta$ cancels, leaving
\[
c_{\mathrm{base},l} := \frac{B_{l-1}}{c_h}\,\frac{s_{l-1}}{s_l}\,\big(M_{\mathrm{param},l}C_\theta + C_h L_{\mathrm{base},l}s_{l-1}\big)
\]
and the recurrence
\[
\varepsilon_l\le\kappa_l\varepsilon_{l-1}+u_{32}(c_{\mathrm{dir},l}+c_{\mathrm{base},l}).
\]
Iterating from $\kappa_{l^*}=0$ gives Eq.~\eqref{eq:bound}. The hypothesis that this bound stays at most one at each depth closes the induction.
Applying the same argument to the final RMSNorm and output projection yields $\|\widehat{\Delta z}-\Delta z\|_2\le C_{\mathrm{head}}u_{32}\eta$. If $\|\Delta z\|_2\ge c_z\eta$, then $\varepsilon_{\mathrm{logit}}=\mathcal O(u_{32})$. \hfill$\square$

\begin{corollary}[Cross-cell MoE extension]
\label{cor:moe_cross}
Consider a switch from $\mathcal E$ to $\mathcal E'$ at layer $l$. Assume (H1a)--(H3), including correct support recovery at both endpoints, and the hypotheses of Theorem~\ref{thm:bound} at layers preceding the switch. Write $\Delta h^{(l)}=\Delta h_{\rm fix}+J$ and assume $d_l=\|\Delta h^{(l)}\|_2>0$. Require the fixed-support error to be at most $C_{\rm fix}u_{32}d_l$ and the jump to satisfy
\[
 (L_{\mathrm{jump}}B_{l-1}+c_{\mathrm{dir},J})s_{l-1}/d_l\le C_{\mathrm{jump}} .
\]
At and after the switch assume bounded relative gains and error coefficients at the actual nonzero increment scales, with the induction condition maintained at each depth. Then the jump adds at most $u_{32} C_{\mathrm{jump}}$ in local relative error, and the propagated relative error remains $\mathcal O(u_{32})$.
\end{corollary}

\paragraph{Proof of Corollary~\ref{cor:moe_cross}.}
Write $F_{\mathcal E}$ for the layer with fixed support $\mathcal E$ and a prime for updated weights. Split the increment into $F'_{\mathcal E}(x')-F_{\mathcal E}(x)$ and the jump $J=F'_{\mathcal E'}(x')-F'_{\mathcal E}(x')$. For a nonzero fixed branch satisfying the same-cell hypotheses through layer $l$, its relative bound suffices when $\|\Delta h_{\rm fix}\|_2/d_l$ is bounded. For a zero branch use the stipulated absolute error bound directly. The jump includes any change in normalization for retained experts as well as entries and exits in Eq.~\eqref{eq:moe}. Include its input sensitivity in $L_{\mathrm{tan},l}$. At fixed increment assume
\begin{align*}
\|J(\hat x,\Delta x)-J(x,\Delta x)\|_2 &\le L_{\mathrm{jump}}B_{l-1}u_{32}s_{l-1},\\
\|r_{\mathrm{dir}}(J)\|_2 &\le c_{\mathrm{dir},J}u_{32}s_{l-1}.
\end{align*}
This split is analytical. In the implementation of Eq.~\eqref{eq:moe}, $c_{\mathrm{dir},J}$ covers extra rounding from the support change, including subtraction of retained routing weights. Shared experts follow the same-cell bound. The additional relative error is at most
\[
u_{32}(L_{\mathrm{jump}}B_{l-1}+c_{\mathrm{dir},J})\frac{s_{l-1}}{\|\Delta h^{(l)}\|_2}
\le u_{32} C_{\mathrm{jump}}.
\]
For example, the jump condition holds if $\|\Delta h^{(l)}\|_2\ge c_{\mathrm{cross}}\|J\|_2$ and $\|J\|_2\ge c_Js_{l-1}$ for positive uniform constants.

After a jump, use the actual scale $\delta_l=\|\Delta h^{(l)}\|_2/s_l$ in place of the upper bound in (H4). For nonzero increments the recurrence then uses
\[
\kappa_l=L_{\mathrm{tan},l}\frac{\delta_{l-1}s_{l-1}}{\delta_l s_l},\qquad
c_{\mathrm{base},l}=\frac{B_{l-1}s_{l-1}}{\delta_l s_l}
\left(M_{\mathrm{param},l}C_\theta\eta+L_{\mathrm{base},l}s_{l-1}\delta_{l-1}\right).
\]
With bounded gains, the same recurrence propagates the extra error. The weighted readout bound below applies when $\|e_d\|_{L^2(P)}/\sqrt{\operatorname{Var}_P(d)}=\mathcal O(u_{32})$ for the post-change logit response $d$ and error $e_d$. \hfill$\square$

\subsubsection{How a common perturbation affects a mixed response}
\begin{lemma}[A shared smooth perturbation]\label{lem:shared}
For fixed weight directions $a,m$, let a common perturbation of the response map be $E(q)$, with $\|DE\|,\|D^2E\|\le Ku$ on a neighborhood of the parallelogram spanned by $ta,tm$. Use $E(q)-E(0)$ as the error in each increment. Suppose the exact response map is $C^2$, the distribution $p$ is fixed, $0<u\le 1$, and the readout is exact. The mixed response changes by $O(ut^2)$ and the signed correction by $O(ut^3)$.
\end{lemma}
\begin{proof}
Twice applying the fundamental theorem of calculus yields
\[
 E(t(a+m))-E(ta)-E(tm)+E(0)
 =t^2\int_0^1\!\!\int_0^1 D^2E(t\xi a+t\zeta m)[a,m]\,d\xi\,d\zeta .
\]
Thus the perturbation $f$ to $r_{\rm int}$ is $O(ut^2)$, while the perturbation $e$ to the sum $y$ is $O(ut)$. For $\Phi(y,r)=F_p(y+r)-F_p(y)$ the gradient in $y$ is $g(y+r)-g(y)$, and that in $r$ is $g(y+r)$. Along the segment from $(y,r)$ to $(y+e,r+f)$ these are $O(t^2)$ and $O(t)$ by bounded curvature, $g(0)=0$, $y=O(t)$ and $r=O(t^2)$. Integrating along that segment proves the second bound.
\end{proof}
The lemma isolates a contribution that can arise from a common perturbation of the base trajectory. Sharing a base logit vector alone imposes no smoothness on the errors across evaluations. Separate rounding, perturbed base probabilities and changes in routing require their own estimates.

\subsubsection{Readout Stability and Sequence Averaging}

\begin{proposition}[Readout stability]
\label{prop:instantiation}
At position $j$, let $d=\Delta z_j$, $\sigma^2=\operatorname{Var}_{p_j}(d)\ge c_{\mathrm{var}}\eta^2$ and $\rho_{\mathrm{cm}}=|\mathbb E_{p_j}d|/\sigma$. Along the segment to the computed logits, assume response norm $\|d_t\|_2\le C_z\eta$ and centered radius at most $R_{\max}$, with negligible underflow tails. On the primary branch ($1+\hat m_j>\tfrac12$, $|\hat m_j-m_j|<\tfrac14$, $\gamma_{\log_2 V}\rho_{\mathrm{cm}}\le1$), Eq.~\eqref{eq:kl} satisfies
\begin{equation}
\label{eq:kl_rel_bound}
\begin{aligned}
|\widehat{D}{-}D^*|/D^* &\le C_{\mathrm{KL}}\big(\varepsilon_{\mathrm{logit}}{+}B_{\mathrm{logit}}u_{32}\big) + c_{\mathrm{read}}u_{32} \\[-2pt]
&\quad + \mathcal{O}\!\big((1{+}R_{\max})e^{R_{\max}}(1{+}\rho_{\mathrm{cm}})\gamma_{\log_2 V}^2\big)
\end{aligned}
\end{equation}
uniformly in $\eta$. At $j$, $B_{\mathrm{logit}}u_{32}$ bounds base-logit drift. Direct $L^2(p_j)$ error control avoids converting relative $\ell_2$ error via $\|d\|_2/\sigma$.
\end{proposition}

\paragraph{Proof of Proposition~\ref{prop:instantiation}: logit sensitivity.}
At one position, write $d=\Delta z$, $P=\operatorname{softmax}(z)$, $Q=\operatorname{softmax}(z+d)$, and $c=d-\mathbb E_P[d]\mathbf1$.
Let $e_z=\hat z-z$ and $e_d=\hat d-d$. Assume $\|e_z\|_2\le B_{\mathrm{logit}}u_{32}$. Along $z_t=z+t e_z$, $d_t=d+t e_d$ for $0\le t\le1$, take $\|d_t\|_2\le C_z\eta$ and $\|d_t-\mathbb E_{\operatorname{softmax}(z_t)}[d_t]\mathbf1\|_\infty\le R_{\max}$. Then $\|e_d\|_2=\varepsilon_{\mathrm{logit}}\|d\|_2\le C_z\varepsilon_{\mathrm{logit}}\eta$ at this position. A relative $\ell_2$ bound alone does not preserve the same centered radius.
The exact KL is $D^*=G(z,d)=\log\mathbb E_P[e^d]-\mathbb E_P[d]$. Since $\sum_i\partial P_i/\partial z_j=0$,
\[
\frac{\partial G}{\partial z_j}
=\sum_i\frac{\partial P_i}{\partial z_j}\left(\frac{e^{c_i}}{\mathbb E_P[e^c]}-1-c_i\right)
=\tfrac12\operatorname{Cov}_P(\mathbf1_j,c^2)+\mathcal O(\|c\|^3).
\]
Thus for bounded centered radius $\|c\|_\infty\le R_{\max}$, $\|\nabla_zG\|_2\le L_z\|d\|_2^2$ and $\|\nabla_dG\|_2=\|Q-P\|_2\le L_d\|d\|_2$.

\paragraph{Lower bound on KL.}
Let $\psi(t)=\log\mathbb E_P[e^{tc}]$ and $dP_t/dP=e^{tc-\psi(t)}$. Since $\psi(0)=\psi'(0)=0$ and $\psi''(t)=\operatorname{Var}_{P_t}(c)$,
\[
D^*=\psi(1)=\int_0^1(1-t)\operatorname{Var}_{P_t}(c)\,dt.
\]
For $\omega=\max_i c_i-\min_i c_i\le2R_{\max}$, the density ratio is at least $e^{-t\omega}$. Minimizing $\mathbb E_{P_t}[(c-a)^2]$ over constants $a$ gives $\operatorname{Var}_{P_t}(c)\ge e^{-t\omega}\operatorname{Var}_P(c)$. Jensen's inequality for the density $2(1-t)$ on $[0,1]$, with mean $1/3$, yields
\begin{equation}
\label{eq:kl_lower_tilt}
D^* \ge \tfrac{1}{2}\!\left(\int_0^1 2(1-t)e^{-t\omega}\,dt\right)\!\operatorname{Var}_P(c) \ge \tfrac{1}{2}e^{-\omega/3}\operatorname{Var}_P(c) \ge \tfrac{1}{2}e^{-R_{\max}}\operatorname{Var}_P(c) \ge \tfrac{1}{2}e^{-R_{\max}}c_{\mathrm{var}}\eta^2.
\end{equation}

\paragraph{Two FP32 centering passes.}
Fix position $j$ and let $\mu=\mathbb E_{p_j}[d]$, $\sigma=\sqrt{\operatorname{Var}_{p_j}(d)}$, and $\rho_{\mathrm{cm}}=|\mu|/\sigma\le C_z/\sqrt{c_{\mathrm{var}}}$. Write $\gamma_{\log_2 V}$ for $\gamma_{\lceil\log_2 V\rceil+1}$ in a tree reduction. For a block of $B_{\mathrm{blk}}$ threads that accumulate local sums before the tree reduction, use depth $\lceil V/B_{\mathrm{blk}}\rceil+\lceil\log_2 B_{\mathrm{blk}}\rceil$ instead.

The first inner product gives $|\hat\mu-\mu|\le\gamma_{\log_2 V}(1+\rho_{\mathrm{cm}})\sigma$ for fixed probabilities. Rounding the subtraction gives
\[
\hat c=d-\hat\mu\mathbf1+e_{\mathrm{sub}},\qquad
\|e_{\mathrm{sub}}\|_{L^2(p_j)}\le u_{32}\big(1+\gamma_{\log_2 V}(1+\rho_{\mathrm{cm}})\big)\sigma.
\]
The common shift $\hat\mu$ leaves KL unchanged. By the mean-value theorem and Eq.~\eqref{eq:kl_lower_tilt}, the relative contribution of $e_{\mathrm{sub}}$ is bounded to first order by $2e^{2R_{\max}}u_{32}(1+\gamma_{\log_2 V}(1+\rho_{\mathrm{cm}}))$.

The second pass estimates the residual mean $m_j=\mathbb E_{p_j}[\hat c]=\mu-\hat\mu+\mathbb E_{p_j}[e_{\mathrm{sub}}]$. Write $\hat m_j=\operatorname{fl}(\langle\hat p_j,\hat c\rangle)=m_j+\delta_m$. Since the second inner product uses centered values, probability rounding and reduction give
\[
|m_j|=\mathcal O\big(\gamma_{\log_2 V}(1+\rho_{\mathrm{cm}})\sigma\big),\qquad
|\delta_m|=\mathcal O\big(\gamma_{\log_2 V}(1+\gamma_{\log_2 V}\rho_{\mathrm{cm}})\sigma\big).
\]

\paragraph{Effect of the residual mean.}
Set $r_j=\mathbb E_{p_j}[\phi_2(\hat c)]$ and $f(m)=\log(1+m+r_j)-m$. Then $f(m_j)=D_{\hat c}:=D_{\mathrm{KL}}(p_j\|\operatorname{softmax}(z_j+\hat c))$. Taylor's theorem gives, for some $\xi$ between $m_j$ and $\hat m_j$,
\begin{equation}
\label{eq:f_mvt_split}
f(\hat{m}_j)-f(m_j) = -\frac{r_j}{1+m_j+r_j}\,\delta_m - \frac{m_j}{1+m_j+r_j}\,\delta_m - \frac{1}{2(1+\xi+r_j)^2}\,\delta_m^2.
\end{equation}
Let $r_{\hat c}:=\mathbb{E}_{p_j}[\phi_2(\hat c-m_j\mathbf{1})]\ge 0$, so $D_{\hat c}=\log(1+r_{\hat c})$ and $1+m_j+r_j=\mathbb{E}_{p_j}[e^{\hat c}]=e^{m_j+D_{\hat c}}$, yielding the exact identity
\begin{equation}
\label{eq:r_exact_id}
r_j = e^{m_j}\operatorname{expm1}(D_{\hat c}) + \phi_2(m_j)
\quad\Longrightarrow\quad
\frac{r_j}{(1+m_j+r_j)D_{\hat c}}|\delta_m| = \frac{1-e^{-D_{\hat c}}}{D_{\hat c}}|\delta_m| + \frac{\phi_2(m_j)}{e^{m_j+D_{\hat c}}D_{\hat c}}|\delta_m|.
\end{equation}
Since $(1-e^{-D_{\hat c}})/D_{\hat c}\le1$, the first term is at most $|\delta_m|$ and enters $c_{\mathrm{read}}u_{32}$. For the second term, take $R_{\max}$ to bound the centered radii of $c_j$, $\hat c-m_j\mathbf1$, and the interpolation path used below. The primary branch has $1+\hat m_j>\tfrac12$ and $|\delta_m|<\tfrac14$, hence $1+m_j,1+\xi>\tfrac14$.
Using $(1+u)\log(1+u)\ge u$ for $u\ge0$ and $\phi_2(x)\ge\tfrac12e^{-R_{\max}}x^2$ for $x\ge-R_{\max}$ gives
\begin{align}
\phi_2(m_j)e^{-m_j} &= \int_0^{m_j} u e^{-u}\,du \le \frac{e^{3/4}}{2}\,m_j^2, \label{eq:phi2_em_bound} \\
e^{D_{\hat c}} D_{\hat c} &= (1+r_{\hat c})\log(1+r_{\hat c}) \ge r_{\hat c} \ge \tfrac{1}{2}e^{-R_{\max}}\operatorname{Var}_{p_j}(\hat c). \label{eq:edc_var_lb}
\end{align}
Since $\sqrt{\operatorname{Var}_{p_j}(\hat c)}\ge\sigma-\|e_{\mathrm{sub}}\|_{L^2(p_j)}$, Eqs.~\eqref{eq:phi2_em_bound}--\eqref{eq:edc_var_lb} bound the second term of Eq.~\eqref{eq:r_exact_id} by
\[
e^{3/4+R_{\max}}\frac{m_j^2|\delta_m|}{\operatorname{Var}_{p_j}(\hat c)}
=\mathcal O\big(R_{\max}e^{R_{\max}}(1+\rho_{\mathrm{cm}})^2\gamma_{\log_2 V}^3\big).
\]
For $\gamma_{\log_2 V}\rho_{\mathrm{cm}}\le1$, one factor $(1+\rho_{\mathrm{cm}})\gamma_{\log_2 V}$ is bounded. The last two terms of Eq.~\eqref{eq:f_mvt_split}, divided by $D_{\hat c}$, contribute at most
\[
\frac{4|m_j\delta_m|+8\delta_m^2}{D_{\hat c}}
=\mathcal O\big(e^{R_{\max}}(1+\rho_{\mathrm{cm}})\gamma_{\log_2 V}^2\big).
\]

\paragraph{Remaining readout error.}
The summands $p_{j,v}\phi_2(\hat c_v)$ are nonnegative, so tree summation incurs relative error at most $\gamma_{\log_2 V}$. On the primary branch assume the absolute KL error from underflow below $2^{-126}$ is at most $\mathcal O(u_{32}c_{\mathrm{var}}\eta^2)$; \S\ref{app:kl} gives the separate FP64 tail criterion.
For the other entries, $|\hat p_{j,v}-p_{j,v}(\hat z_j)|\le C_{\mathrm{sm}}\gamma_{\log_2 V+4}p_{j,v}(\hat z_j)$ gives a relative KL contribution of order $e^{2R_{\max}}\gamma_{\log_2 V}$. Including the subtraction, Horner evaluations, $\operatorname{log1pmx}$, and $\operatorname{log1p}$ gives $c_{\mathrm{read}}=\mathcal O(e^{2R_{\max}}\log_2 V)$ for tree reduction, with the corresponding depth substitution for block reduction.

\paragraph{Combining propagation and readout errors.}
Apply the mean-value theorem along $(z_j+t e_z,d+t e_d)$, $0\le t\le1$, with the uniform centered-radius bound above. Taking the sensitivity constants over this segment gives
\[
|\nabla_z G\cdot e_z+\nabla_d G\cdot e_d|
\le (L_z B_{\mathrm{logit}}u_{32}+L_d\varepsilon_{\mathrm{logit}})C_z^2\eta^2.
\]
Dividing by Eq.~\eqref{eq:kl_lower_tilt} cancels $\eta^2$. Adding the readout terms gives Eq.~\eqref{eq:kl_rel_bound} with $C_{\mathrm{KL}}=2e^{R_{\max}}C_z^2\max(L_d,L_z)/c_{\mathrm{var}}$.

\paragraph{Probability-weighted errors.}
Converting an unweighted error bound gives $\|e_d\|_{L^2(p_j)}/\sigma\le\varepsilon_{\mathrm{logit}}\|d\|_2/\sigma$. Direct weighted control avoids the factor $\|d\|_2/\sigma$. In fact, since $\mathbb E_P[e^c]\ge1$ and $|e^c-1|\le e^{R_{\max}}|c|$,
\[
|\langle Q-P,e_d\rangle|\le e^{R_{\max}}\sigma\|e_d\|_{L^2(P)},\qquad
|\langle\nabla_zG,e_z\rangle|=\mathcal O(e^{R_{\max}}\sigma^2\|e_z\|_\infty).
\]
Dividing by $D^*\ge\tfrac12e^{-R_{\max}}\sigma^2$ gives a multiplier of order $e^{2R_{\max}}$ independent of vocabulary size.

\paragraph{Sequence-mean KL.}
For uniform per-position bounds, the relative error of the mean is bounded by the largest local bound, since the exact KLs are nonnegative. For stacked responses, sum absolute errors before dividing: $\sum_j\|d_{t,j}\|_2\|e_{d,j}\|_2\le\|d_t\|_F\|e_d\|_F$. Thus $\sup_t\|d_t\|_F\le\sqrt T C_z\eta$ gives the same propagation estimate under the per-position base bound with $\varepsilon_{\mathrm{logit}}=\|e_d\|_F/\|d\|_F$. Using $|\mu_j|\le C_z\eta$ in the residual-mean terms gives an absolute centering error of order $e^{R_{\max}}\gamma_{\log_2 V}^2 C_z^2\eta^2$ per position. Sum the absolute error bounds and the lower bounds on $D_j^*$ separately. It then suffices that
\[
\frac1T\sum_{j=1}^T\operatorname{Var}_{p_j}(\Delta z_j)\ge c_{\mathrm{var}}\eta^2.
\]
The relative centering remainder for the sequence mean is $\mathcal O(e^{2R_{\max}}(C_z^2/c_{\mathrm{var}})\gamma_{\log_2 V}^2)$. \hfill$\square$

\subsection{Routing Changes and Near Ties}
\label{app:moe-gates}

On Qwen1.5-MoE-A2.7B we tested eight directions at each of six scales,
$\eta\in\{10^{-6},10^{-5},10^{-4},10^{-3},5\times10^{-3},2\times10^{-2}\}$.

At $S=256$ and $512$, thresholds $0.5\%$ above and below the reference KL gave $96/96$ and $94/96$ correct decisions respectively for DeltaPass32. The two false accepts at $S=512$ underestimated KL by $77.4\%$ and $2.19\%$. For each of four probes with relative error above $10^{-3}$ the router logit error exceeded the FP64 margin at the first disagreement. The mixed error theorem assumes fixed routing.
\subsection{Measuring Local Error and Its Amplification}

For two $2{,}048$-token conversations on Qwen2.5-14B we compared FP32 and FP64 rotary tables~\citep{Su2024} at fixed update scale.
We evaluated Eq.~\eqref{eq:prop_recur_exact} on the full hidden tensor of each layer. Define the local error in units of FP32 roundoff and the gain along the observed error direction by
\[
 c_{\mathrm{loc},l}=
 \frac{\|r_{\mathrm{dir}}^{(l)}+r_{\mathrm{base}}^{(l)}\|_2}{u_{32}\|\Delta h^{(l)}\|_2},
 \quad
 \hat\kappa_l^{\mathrm{step}}=
 \frac{\|\mathcal D_l(\hat h^{(l-1)},\widehat{\Delta h}^{(l-1)})
       -\mathcal D_l(\hat h^{(l-1)},\Delta h^{(l-1)})\|_2}
      {\varepsilon_{l-1}\|\Delta h^{(l)}\|_2}.
\]
We estimate the cumulative gain through the remaining layers by $G_{l\to L}^{\mathrm{rel}}=\prod_{k=l+1}^{L}\hat\kappa_k^{\mathrm{step}}$ along this trajectory. Table~\ref{tab:ulp-decomp} compares the resulting bound with the observed final error. At the peak within layers $23$--$31$ of the \emph{Second} conversation in Table~\ref{tab:ulp-decomp}, the normalized norms of base drift and direct rounding were $2{,}368$ and $36.9$ with FP32 RoPE, and $1{,}859$ and $39.0$ with FP64 RoPE.

\begin{table}[htbp]
\centering
\caption{Full-sequence hidden-state error for FP32 DeltaPass against FP64 ($S=2048$, $\eta=10^{-7}$). The bound is $u_{32}\sum_l G_{l\to L}^{\mathrm{rel}}c_{\mathrm{loc},l}$. The three terms in Eq.~\eqref{eq:prop_recur_exact} reconstructed the error vector with zero measured residual.}
\label{tab:ulp-decomp}
\small
\begin{tabular*}{\textwidth}{@{\extracolsep{\fill}}llrrrrr@{}}
\toprule
Conversation & RoPE & $\varepsilon_L$ & Bound & Bound$/\varepsilon_L$ & $\max_l G_{l\to L}^{\mathrm{rel}}$ & $\max_l c_{\mathrm{loc},l}$ \\
\midrule
Second & FP32 & $4.08\times10^{-4}$ & $2.09\times10^{-3}$ & $5.13$ & $4.17$ & $2{,}364$ \\
Second & FP64 & $4.30\times10^{-4}$ & $1.78\times10^{-3}$ & $4.13$ & $3.10$ & $1{,}859$ \\
Eighth & FP32 & $1.07\times10^{-4}$ & $3.94\times10^{-4}$ & $3.69$ & $1.27$ & $2{,}276$ \\
Eighth & FP64 & $7.31\times10^{-5}$ & $1.89\times10^{-4}$ & $2.58$ & $1.16$ & $1{,}124$ \\
\bottomrule
\end{tabular*}
\end{table}

\FloatBarrier
\section{Protocols and Reference Checks}
\label{app:protocols}

We disable TF32 and use fixed inputs. On 512-token passages we average over positions $447$--$510$. On longer passages we use positions $1983$--$2046$ of a $2{,}048$-token passage (zero indexed). Single-adapter comparisons split one rank-$16$ update. Appendix~\ref{app:additional} also combines two independently trained adapters. 

\paragraph{Reference reliability.}
Independent FP64 forms base and updated endpoints separately. DeltaPass64 propagates finite changes. For dual-reference tests we use the maximum of $10^{-15}$, the absolute discrepancy in $N$ between these paths and available alternate-readout discrepancies. A reference must exceed ten times this noise estimate in absolute value. Section~\ref{app:heldout} specifies the separate center test. Passage, step and scale counts describe repeated observations within each training run.

\paragraph{Evaluation paths.}
Matched-Backend evaluates the endpoints separately with the same kernels and CumulantKL as DeltaPass32. Output-Subtracted adds a computed increment back to the base logits in FP32 and subtracts the base. In the mixed comparisons the three-response control uses the same FP32 primitives as Mixed DeltaPass. DeltaPass32 uses sliced products. The fixed input and the base probability are shared across output encodings.

\paragraph{Reproducibility.}
The source archive contains all LaTeX sources and figures. Accompanying CPU verification materials include a small Transformer block, exact coordinate-rounding tests, the three analytic splits, and exported observations verifying the numerical summaries, projection checks, 24-point timing and 230-point accuracy summaries across Tables~\ref{tab:factor}--\ref{tab:efficiency} and Figs.~\ref{fig:overview}, \ref{fig:roundpath}, \ref{fig:switch} and \ref{fig:projection}. Training, full-model execution and new GPU timings require the model weights and execution environment.
\subsection{Double precision on small Transformers}
\label{app:profiles}
\begin{figure}[htbp]
\centering
\includegraphics[width=.74\linewidth]{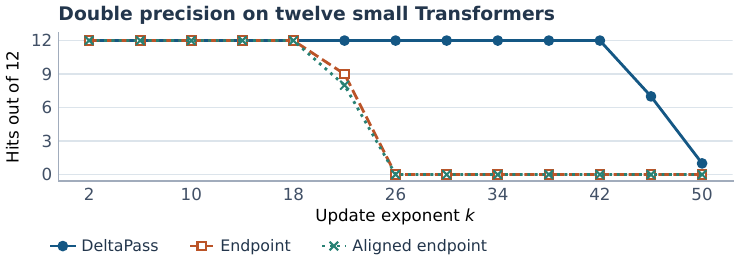}
\caption{\textbf{Finite resolution in FP64.} Each marker counts same-sign measurements within $10\%$ of a 130-decimal-digit reference at $t=2^{-k}$. Lines connect tested scales. The two endpoint methods coincide at every sampled exponent except $22$.}
\label{fig:profiles}
\end{figure}
\paragraph{A reference beyond FP64.} We use $t=2^{-k}$.
We sampled twelve two-layer causal Transformers with one head, width four, SwiGLU width eight, vocabulary size eight, identity rotary factors and RMSNorm offset $2^{-16}$. We drew weights and rank-one adapter factors independently from integers $-16,\ldots,16$ divided by $32$. The two updates scale the attention and MLP branches by the same $t$. We read the final position of $(0,1,2,3)$. An independent scalar implementation forms all four networks and computes KL with 130 decimal digits. Repeating at 95 digits agreed to within $10^{-25}$ in relative error for the joint increment, $D$ and $N$.

All three CPU methods use FP64 and the same stable KL readout. The ordinary endpoint method computes base, individual and joint logits separately, keeping each low-rank branch explicit. A second endpoint method aligns the softmax, value centering and normalization operations with the DeltaPass base stream and reproduces its base logits bit for bit. DeltaPass64 carries the changes alongside that stream.

\paragraph{What remains accurate when the correction is lost?}
At $k=30$, the median relative error of ordinary endpoint subtraction was $8.36\times10^{-7}$ for $D$ and $1.004\times10^3$ for $N$. Aligning the base gave $1.846\times10^3$ for $N$. DeltaPass64 reduced the median error in $N$ to $6.16\times10^{-7}$. All twelve DeltaPass64 measurements passed. The absolute corrections ranged from $6.13\times10^{-32}$ to $6.69\times10^{-28}$.

All three methods passed on every model through $k=18$. At each sampled $k$ from $26$ through $42$, only DeltaPass64 passed on all twelve models and the two endpoint methods had zero hits. The DeltaPass64 count then fell to seven at $46$ and one at $50$. The loss of resolution at the smallest scales reflects the remaining subtraction of two approximate KL values; direct mixed propagation in FP64 resolves all $12/12$ of these random two-layer models at $k=54$ (App.~\ref{app:mixedtests}).

\FloatBarrier
\section{Interaction Geometry and Resolution}
\label{app:interactions}

\subsection{A fixed mixed coefficient}\label{app:heldout}\label{app:paired-response}
For each run take $s_{\rm ref}=\min(1/8,\sqrt{5\times10^{-6}/K})$ with $K$ the larger FP64 drift on its two calibration passages at training scale. We compute projections by nested FP64 forward differentiation. Of eight 64-step updates, two use Text-to-SQL and three use GSM8K on Qwen2.5-14B, and three use GSM8K on Llama-3.1-8B. The forecast criterion is correct sign and $|P-Y|/\max(|P|,|Y|)\le 0.25$.
\paragraph{Fixed-product design (Fig.~\ref{fig:directional}b).}
We used two disjoint held-out validation passages for all eight runs. Nested FP64 automatic differentiation at the base gave $h_a=\langle v_a,w\rangle_p$ and $h_m=\langle v_m,w\rangle_p$. With $h_a h_m\ne0$, set $M=\max(|h_a|,|h_m|)$, $x_0=h_m/M$, $y_0=-h_a/M$, $x_\lambda=\lambda x_0$, $y_\lambda=y_0/\lambda$ for $\lambda\in\{1/2,1,2\}$. The initial coefficients had opposite signs in 14 of 16 pairs. Reweighting preserves each sign and the product $x_0y_0$, fixing the leading terms of $r_{\mathrm{int}}$ and $S$. At $s=s_{\rm ref}/16$ the prediction follows from
\[
 N_\lambda=s^3x_\lambda y_\lambda(x_\lambda h_a+y_\lambda h_m)+\mathcal O(s^4)
 =-s^3(h_a^2h_m^2/M^3)(\lambda-\lambda^{-1})+\mathcal O(s^4).
\]
We recorded the predictions for both passages before evaluating any finite step.

\paragraph{Reference and scoring.}
Independent and DeltaPass64 estimates define the noise scale $n_\lambda=\max(10^{-15},|N_{\mathrm{ind}}-N_{\mathrm{cpl}}|,n_{\mathrm{ind}},n_{\mathrm{cpl}})$. We require their mixed vectors to agree within $1\%$ and the relative shift $\max_{\lambda\in\{1/2,2\}}\|r_\lambda-r_1\|_p/\|r_1\|_p$ to be at most $20\%$. All 16 pairs met both conditions (median shift $0.35\%$, maximum $3.56\%$). Each side must satisfy $|N_\lambda|>10n_\lambda$. At the center we test suppression: for $B_{\rm side}=\min_{\lambda\in\{1/2,2\}}(|N_\lambda|-n_\lambda)>0$, require $(|N_1|+n_1)/B_{\rm side}\le0.25$.

\paragraph{Testing the prediction.}
All $29$ resolved sides met the forecast criterion (median error $0.17\%$, maximum $10.87\%$). The joint sign and suppression test passed on $14/16$ pairs and both passages of $6/8$ runs. Llama Run~2 had two unresolved sides on passage $97$. Run~3 had one on passage $96$.

\paragraph{Measuring the residual.}
At $10\%$ relative error with FP64 as denominator, DeltaPass32 recovered $27/29$ sides and Three-Slice Endpoints $0/29$ (correct signs $29/29$ and $15/29$; median errors $0.31\%$ and $3{,}208\%$). DeltaPass met the tolerance on both sides in $12/16$ pairs. The two misses ranked first and third in increasing $|\chi|$ ($5.73\times10^{-7}$ and $2.88\times10^{-6}$).

\paragraph{Holding the weights fixed.}
The Text-to-SQL updates cover steps $0$--$64$ and the GSM8K updates cover steps $9$--$73$, each evaluated on two disjoint validation passages. We tokenize separately for each model and hold the weights fixed across passages.

\paragraph{Changing the grouping.}
For Fig.~\ref{fig:directional}c we use the first Text-to-SQL run on a WikiText-2~\citep{Merity2017WikiText} validation passage (64 steps, batch size eight, learning rate $5\times10^{-4}$). Grouping 336 projection increments into attention and MLP changes $C/D$ from $2.30$ to $1.44$ at training scale with $D$ fixed. In this pure-FP64 two-group split, $(D-A)/D=(C-A)/D+(D-C)/D$ evaluates to $+6.54\%=+50.92\%-44.38\%$ at $64$ steps ($A=4.729\times10^{-2}$, $C=7.305\times10^{-2}$, $D=5.060\times10^{-2}$) and $+24.77\%=+49.12\%-24.35\%$ at $16$ steps. On the second Qwen2.5-14B Text-to-SQL run, the corresponding pure-FP64 two-group decompositions are $+25.57\%=+44.05\%-18.48\%$ at $64$ steps ($+25.55\%=+54.53\%-28.98\%$ at $16$ steps), reversing sign to $+44.48\%=+36.11\%+8.37\%$ when the $64$-step update is scaled to match single-step drift. For the $336$-projection scaling ladder we sum the individual logit changes in FP64. At $s_0=0.074667$ and three successive halvings we obtain $(C-A)/s^2=0.07724,0.07649,0.07613,0.07596$ and $(D-C)/s^3=-0.04986,-0.05835,-0.06381,-0.06657$.
\subsection{Endpoint controls}\label{app:matched-detail}
\paragraph{Per-size breakdown of the matched-backend scaling sweep.}

Table~\ref{tab:dual-scale-detail} uses two $16$-step Text-to-SQL runs per size at learning rate $10^{-5}$, two held-out WikiText-2 passages and seven scales. Let $b$ be the larger centered RMS logit error of the two responses defining $C,D$. At $1/64$ the median within-pair $b(t)/b(1)$ was $0.0158$ for DeltaPass, $0.265$ for Output-Subtracted and $0.924$ for Matched-Backend. The latter can reuse the same base logits when forming differences. Its updated endpoints undergo separate forward evaluation. On the $14$B and $32$B subset DeltaPass measured $56/56$ corrections and Matched-Backend $14/56$.

The per-size counts appear in Table~\ref{tab:dual-scale-detail} (\S\ref{sec:scale-sweep}); median centered RMS errors $b$ for Matched-Backend were $1.8123\times 10^{-4}$ ($7$B), $8.5481\times 10^{-6}$ ($14$B) and $7.1823\times 10^{-6}$ ($32$B).

\paragraph{Unscaled steps.}
Across the first two AdamW steps of nine separate Text-to-SQL runs (three per size, four passages each), DeltaPass32 measured $72/72$ signed corrections within $10\%$, versus $5/72$ for Native FP32 Endpoints. Both measured each of $A,C,D$ within $1\%$ on the same $67$ points.
\paragraph{A fixed direction at 72B.}
For three 16-step Qwen2.5-72B Text-to-SQL runs (AdamW, learning rate $10^{-5}$, two held-out WikiText-2 passages), the median relative error of the reverse half-step forecast from FP64 fell from $85.10\%$ to $7.77\%$ as the forward scale fell from $1$ to $1/16$. At the smaller scale, DeltaPass32 measured $6/6$ corrections at positive steps within $10\%$ and Matched-Backend measured $1/6$. Forecasting the reverse step from the positive reading gave $5/6$ hits for both FP64 and DeltaPass32, and $2/6$ for Matched-Backend.
\FloatBarrier
\section{Representation and Reverse Forecasts}
\label{app:rep-prec}

\subsection{Output sensitivity and layer-exit encoding}

These tests reuse the six runs in Table~\ref{tab:dual-scale-detail}. Table~\ref{tab:scale-bits} reports the increment-mantissa bit-compensation grid ($10,13,16$ fraction bits). Table~\ref{tab:cond-table} rounds only the output. Figure~\ref{fig:leakage} rounds after each layer with FP32 arithmetic inside layers. With $\delta=1,1/32,\sqrt t/32,t/32$ the final layerwise counts at $1/64$ were $0,4,9,12$ out of twelve. Across all six runs, square-root leakage reduced the empirical error slope below fixed leakage on every run (six-run slopes spanned $-0.035$ to $0.870$); adding three fraction bits recovered $12/12$ hits at $1/64$.
\begin{table}[htbp]
\centering
\caption{Increment-mantissa rounding at each layer exit ($12$ run--passage pairs per scale; all four variants have relative errors of at most $1\%$ in each of $A,C,D$ on $12/12$). Cells give same-sign / $10\%$ hit / median $|e_N|$. Per-trajectory $\log_2|e_N|$ secant slopes across $t\in\{1,1/64\}$: fixed M10 $0.805$--$1.094$; diagonal M10$\to$M13$\to$M16 $-0.224$ to $+0.267$.}
\label{tab:scale-bits}
\footnotesize\renewcommand{\arraystretch}{0.92}
\begin{tabular*}{\textwidth}{@{\extracolsep{\fill}}rrrrr@{}}
\toprule
Scale $t$ & FP32 DP (M23) & M10 & M13 & M16 \\
\midrule
$1$    & $12/12\ (0.0213\%)$ & $12/12\ (2.382\%)$  & $12/12\ (0.248\%)$ & $12/12\ (0.0484\%)$ \\
$1/8$  & $12/12\ (0.130\%)$  & $11/5\ (12.915\%)$  & $12/12\ (1.443\%)$ & $12/12\ (0.191\%)$ \\
$1/64$ & $12/12\ (0.394\%)$  & $9/0\ (93.125\%)$   & $12/7\ (9.130\%)$  & $12/12\ (2.263\%)$ \\
\bottomrule
\end{tabular*}
\end{table}

\begin{table}[htbp]
\centering
\caption{Direct output codeword conditioning growth $\log_2(\kappa_\delta(1/64)/\kappa_\delta(1))$, $B_\delta$ shift (Eq.~\eqref{eq:kappa_factor}; $1/|\chi|$ six-run median $+6.02$ bits across all encodings), $k=6$ median $\kappa_\delta$, and output-only BF16 error across all six $7$B--$32$B runs ($216$ rows). Primary run medians average the two passages within each run before taking the six-run median; $12$-pair medians are descriptive. Every run satisfied $\mathrm{Fixed}>\mathrm{Root}>\mathrm{Scaled}$ with $\Delta\log_2\kappa_{\mathrm{Fixed}}-\Delta\log_2\kappa_{\mathrm{Root}}\in[2.975,3.004]$ bits.}
\label{tab:cond-table}
\footnotesize\renewcommand{\arraystretch}{0.92}
\begin{tabular*}{\textwidth}{@{\extracolsep{\fill}}lrrrrrr@{}}
\toprule
Encoding ($\delta$) & Ref. & 6-run med. & 12-pair med. & $\Delta\log_2 B_\delta$ (6-run) & Med.\ $\kappa_\delta$ ($k=6$) & Output BF16 $|e_N|$ (hits$/12$) \\
\midrule
Independent ($1$) & $6$ & $+6.020$ & $+6.007$ & $-0.006$ & $124{,}288$ & $1{,}195.5\%$ ($0$) \\
Half-residual ($1/2$) & $6$ & $+6.020$ & $+6.008$ & $-0.006$ & $62{,}145$ & $570.7\%$ ($0$) \\
Fixed leak ($1/32$) & $6$ & $+5.947$ & $+6.024$ & $-0.114$ & $3{,}886$ & $39.61\%$ ($1$) \\
Root leak ($\sqrt{t}/32$) & $3$ & $+2.949$ & $+3.025$ & $-3.115$ & $487.6$ & $5.005\%$ ($11$) \\
Scaled leak ($t/32$) & $0$ & $+0.022$ & $+0.005$ & $-5.996$ & $63.31$ & $0.628\%$ ($12$) \\
Paired ($0$) & $0$ & $+0.061$ & $+0.031$ & $-5.968$ & $14.27$ & $0.158\%$ ($12$) \\
\bottomrule
\end{tabular*}
\end{table}

\subsection{Two sources of forecast error}

Suppose $N(s)=c_\nu s^\nu+O(|s|^{\nu+1})$ with $c_\nu\ne0$. Set $\gamma_\nu=(-1/2)^\nu$ and $Y=N(-t/2)$. The ideal forecast is $P_*=\gamma_\nu N(t)$. A method $m$ supplies a measured input, giving $P_m=\gamma_\nu\widehat N_m(t)$. Its signed error splits exactly as
\begin{equation}\label{eq:split}
 P_m-Y=\underbrace{(P_*-Y)}_{L\ \text{(local law)}}
 +\underbrace{(P_m-P_*)}_{M_m\ \text{(measurement)}} .
\end{equation}

The first term reflects finite-step approximation and the second inherits measurement error.
\subsection{Predictions from known directions}

On six $14$B and $32$B GSM8K runs we constructed a near-orthogonal direction ($\langle v,w\rangle_p\approx 0$) and a mirror flipping its MLP coefficient. We fixed directions and forecasts from positive steps before evaluating the same passages at $s=-1/32$, extrapolating $N(1/16)$ by $+1/16$ near orthogonality and $-1/8$ on the mirror.
\begin{table}[ht!]
\centering
\caption{\textbf{Forecasting a reverse step with known directions.} Six $14$B and $32$B GSM8K runs each contribute two passages. We report median exponents $q_n$ (near) and $q_m$ (mirror) from $q=\log_2|N(1/16)/N(1/64)|/2$. Forecasts use only $N(1/16)$, multiplied by $+1/16$ for the near-orthogonal direction and $-1/8$ for its mirror. Both predictions must match the sign of independent FP64 at $-1/32$ and fall within the $25\%$ forecast tolerance.}
\label{tab:parity-main}
\small
\renewcommand{\arraystretch}{1.04}
\setlength{\tabcolsep}{3.5pt}
\resizebox{.49\linewidth}{!}{%
\begin{tabular}{@{}lccc@{}}
\toprule
Forward readout & Near / mirror $q$ & $q_n>q_m$ & Both hits \\
\midrule
Independent FP64 & $4.004$ / $3.018$ & $12/12$ & $12/12$ \\
\rowcolor{dprow}\textbf{DeltaPass32} & $4.017$ / $3.005$ & $12/12$ & $11/12$ \\
Indep.\ BF16 coding & $1.995$ / $2.776$ & $3/12$ & $0/12$ \\
Paired BF16 coding & $3.757$ / $3.007$ & $12/12$ & $9/12$ \\
\bottomrule
\end{tabular}}
\end{table}

At fixed BF16 width, pairing recovered the exponent ordering on $12/12$ pairs and raised paired forecasts from $0/12$ to $9/12$ (Table~\ref{tab:parity-main}). Uniform cubic, uniform quartic and swapped rules scored $0/12$ even in FP64. Yet at $1/64$ paired BF16 hit $12/12$ signed mirror values and $0/12$ signed near values. Two near signs were wrong. Ignoring sign gave $1/12$ near hits. 
We froze each of six GSM8K updates immediately after training. Each model size uses three disjoint blocks of $128$ examples with AdamW (batch size eight, learning rate $10^{-5}$, $16$ steps), evaluated with the saved FP32 adapter on two held-out passages. Central differences with step $1/128$ estimate the projections for choosing the directions. Changing the FP64 reference left the direct classifications unchanged. 
\paragraph{Conditioning on matched directions.}
We evaluated output sensitivity on these same directions at $1/16$ and $1/64$. We checked gradients along worst-case componentwise perturbations by central differences at $2^{-12}$ and $2^{-14}$. We averaged $\log_2(\kappa(1/64)/\kappa(1/16))$ across passages within each run.
\paragraph{Conditioning near cancellation.}
Across these six GSM8K runs, exact pairing left a larger condition number on the near-orthogonal direction than on its mirror at $1/64$. From $1/16$ to $1/64$, the median run-level increase in $\log_2\kappa_0$ was $2.037$ bits on the near-orthogonal direction and $0.021$ on its mirror. Switching to $\delta=t^2/32$ changed the near-orthogonal condition number by less than $0.23\%$ at $1/64$ on all twelve pairs.
The largest relative error of the directional derivative check for the $336$ output encodings was $2.70\times 10^{-8}$. At $1/64$, BF16 rounding only at the paired output gave $4/12$ near-orthogonal and $12/12$ mirror hits, compared with $0/12$ and $12/12$ for repeated layer-exit rounding.

\FloatBarrier
\section{Measuring Interactions in Practice}
\label{app:additional}
\subsection{Independently trained adapters}
For the timed comparisons we use Qwen2.5-Instruct BF16 weights, FP64 rotary factors, TF32 disabled and positions $1983$--$2046$ of $2{,}048$ tokens.

In two independent Text-to-SQL and GSM8K adapter pairs on Qwen2.5-14B, two passages and six signed scales gave $24/24$ direct hits for DeltaPass32, $15/24$ for Output-Subtracted and $11/24$ for Matched-Backend. In one passage the signed correction changed sign twice across the positive scales.

\FloatBarrier
\subsection{Which passage warrants closer inspection?}
\label{app:triage}

A researcher can inspect one of four passages after a training step. We asked which passage has the largest $|N|$ and how much the sum of the attention and MLP logit changes overstates or understates the joint KL. We used the first two unscaled steps of six new Text-to-SQL LoRA runs on Qwen2.5-14B-Instruct. The twelve requests use disjoint sets of four WikiText-2 validation blocks of $2{,}048$ tokens, with the readout positions in Appendix~\ref{app:protocols}. The two FP64 references agreed on every winner. Each winning margin exceeded ten times the sum of the top two noise estimates.

\begin{table}[ht]
\centering
\caption{\textbf{Locating and measuring the largest interaction.} A location hit requires selecting the correct passage in all three rounds. A quantitative hit also requires the correct sign and at most $10\%$ relative error on that passage in every round. Times sum the twelve per-request medians. Screening costs include all FP64 recomputation and reranking.}
\label{tab:triage}
\small
\begin{tabularx}{.92\linewidth}{@{}Xrrr@{}}
\toprule
Method & Location /12 & Quantitative /12 & Seconds \\
\midrule
Three-Slice Endpoints & 6 & 1 & 273.34 \\
Matched-Backend & 9 & 1 & 597.19 \\
Native FP32 endpoints & 8 & 1 & 656.84 \\
Rank by $D$ alone & 9 & --- & 327.90 \\
Native $D$, recheck top one in FP64 & 9 & 9 & 530.93 \\
Native $D$, recheck top two in FP64 & 12 & 12 & 733.95 \\
Native $D$, recheck top three in FP64 & 12 & 12 & 936.86 \\
Three-slice $|N|$, recheck top two in FP64 & 10 & 10 & 679.42 \\
Streaming FP64 & 12 & 12 & 811.94 \\
\rowcolor{dprow}\textbf{DeltaPass32} & \textbf{12} & \textbf{12} & \textbf{473.41} \\
\bottomrule
\end{tabularx}
\end{table}

\paragraph{Cost at a fixed accuracy requirement.}
We warmed each method on separate blocks and rotated execution order on one exclusive A100 80 GB PCIe per run. Timing starts with resident inputs and includes synchronization and selection. It excludes loading, training, reference construction and subsequent inspection. The fastest alternative achieving $12/12$ accuracy screened by native FP32 $D$ and recomputed $N$ in Streaming FP64 on two passages; DeltaPass32 matched its $12/12$ accuracy across all six runs in $35.50\%$ less time. Changing the FP64 reference preserved the result.

\paragraph{When drift and interaction disagree.}

Both references identified the same three ranking disagreements (requests $7$, $8$ and $11$): ranking by $D$ selected blocks $18$, $43$ and $46$, while ranking by $|N|$ selected blocks $6$, $19$ and $22$. Relative to the true peak-interaction block, the $D$-selected block carried $1.311\times$, $1.398\times$ and $1.495\times$ more drift yet retained only $93.86\%$, $4.76\%$ and $0.553\%$ of the peak $|N|$, respectively. In request $7$ ($10^{-9}$ nats), block $18$ had $D=109.857, N=0.774$ versus block $6$ with $D=83.773, N=0.824$ (DeltaPass32 estimated $0.775$ and $0.822$). In the sharpest disagreement (request $11$), independent FP64 gave $|N|=1.993\times 10^{-10}$ on block $46$ versus $3.605\times 10^{-8}$ on block $22$.

Unlike heuristic $D$-based top-$k$ screening, DeltaPass32 evaluates every passage's signed interaction directly without relying on a fixed shortlist budget.

\FloatBarrier
\section{Finite mixed propagation and its resolution}\label{app:mixed}

\paragraph{Domain and arithmetic for Theorem~\ref{thm:mixed}.}
Fix the graph, dimensions, reduction lengths, weights and update directions. Take $0<t\le t_0\le1$. Work in a compact neighborhood of the exact scaled states, with fixed masks and routes, bounded exponential arguments on active entries and positive lower bounds for square-root arguments, absolute denominators and arguments of logarithms. Each attention row has an active key. Constants may depend on these bounds, depth and dimensions. For $s=(1,t,t,t^2)$ assume input and parameter errors in channel $i$ bounded in norm by $C u s_i$. This treats stored base weights as the problem data. A low-rank update applies its scale explicitly and its factors have bounded norm. We assume no harmful overflow or underflow.

Use a fixed norm in each finite-dimensional space. For addition assume an absolute error bounded by $Cu$ times the sum of operand norms. Products and contractions have error at most $Cu$ times the product of norms, including fixed reduction factors. Division and square root use the usual bounded relative error model on the stated domain. Require $O(u)$ absolute error for bounded exponentials and $O(u|x|)$ for \(\operatorname{expm1}(x)\) and \(\operatorname{log1p}(x)\) near zero. Require $O(ux^2)$ for $\phi_2(x)$ and $\operatorname{log1pmx}(x)$. Here $u$ can include approximation error and depends on the implementation. In particular, a quantized boundary or a fused kernel needs its own error check.

\paragraph{Local rules.}
For a bilinear operation denoted by juxtaposition, take inputs $(x,a,b,r)$ and $(y,c,d,s')$. The output is
\[
 \big(xy,\ ay+(x+a)c,\ by+(x+b)d,\
 r(y+c+d)+(x+a+b+r)s'+ad+bc\big).
\]
Expand at each corner to verify the formula. Substitution of a weight tensor gives Eq.~\eqref{eq:mixedlinear}. For each LoRA term apply the fixed low-rank factors to the other increment plus $r$ before multiplication by the $O(t)$ scale. The base bias enters the base channel alone. Fixed linear maps, sums and rotations act componentwise.

For a scalar function write the output as $(y,c,d,s')$. The single change $d$ uses the expression for $c$ with $b$ in place of $a$. Set $X=x+a+b+r$ and $E(z)=\operatorname{expm1}(z)$. Then
\[
\begin{array}{c|c|c|c}
 y&c& s' &\text{identity}\\ \hline
 e^x& yE(a)&y[E(a)E(b)+e^{a+b}E(r)] & e^{X}=e^xe^ae^be^r\\[3pt]
 1/x&-ay/(x+a)&-(ad+bc+r(y+c+d))/X & X(y+c+d+s')=1\\[3pt]
 \sqrt{x}&a/(\sqrt{x+a}+y)&(r-2cd)/(\sqrt X+y+c+d)& (y+c+d+s')^2=X
\end{array}
\]
The reciprocal row sets the mixed component of the product to zero. For the square root, subtract $(y+c+d)^2$ from $X$ and rationalize. No numerator of a mixed rule requires subtraction of first-order quantities.

For RMSNorm form the mean square by the product rule, shift its base by the stabilizer, take the square root and reciprocal, then multiply by the input and fixed gain. For SiLU use $x/(1+e^{-x})$ or $xe^x/(1+e^x)$, choosing one algebraically equivalent branch for all corners from the base. For softmax shift every corner by the same base row maximum, exponentiate, sum, invert and multiply. Inactive exponentials are exact zeros in every channel. Treat any common shift as fixed during the comparison, since the exact normalized result is independent of it. Attention uses the bilinear rule for both $QK^\top$ and $PV$. A common value anchor may be removed from the base and added back there because the exact probabilities sum to one at every corner.

\paragraph{Scaled induction.}
Put $a=tA$, $b=tB$, $r=t^2R$ and scale the other input similarly. Divide each output by its channel scale. Every mixed product contains either a mixed factor or two first-order factors. In the exponential row the apparent divisions reduce to $E(tA)/t$ and $E(t^2R)/t^2$, whose derivatives in $A,R$ are bounded exponentials. The other rows have bounded denominators and derivatives after scaling. The arithmetic bounds thus give an absolute local error $C_l u$ in scaled coordinates, including for a sum with a small result. Holding a common softmax shift or sigmoid branch fixed gives the same exact corner map for either choice. For the maximum scaled error $e_l$ up to node $l$, the mean value inequality gives
\[
 e_l\le K_l e_{l-1}+C_l u,\qquad K_l\ge1,\qquad
 e_L\le e_0\prod_{l=1}^L K_l+u\sum_{l=1}^L C_l\prod_{j=l+1}^L K_j .
\]
For sufficiently small $u$ this induction stays in the assumed neighborhood. Consequently the logit errors have scales $O(u),O(ut),O(ut),O(ut^2)$, and the base probability error is $O(u)$.

\paragraph{Direct readout.}
Use $c,d$ now for the centered logit changes in Eq.~\eqref{eq:mixedread}. Shift invariance permits any exact centering constants. With exact probabilities,
\[
 \mathbb E_p[e^{c+d}]-\mathbb E_p[e^c]=\mathbb E_p[e^c(d+\phi_2(d))]=\mu+W_* .
\]
Thus $\log(1+Q_*)-\mu$ equals the expression in Eq.~\eqref{eq:mixedread}. For the numerical evaluation, centering with perturbed probabilities and finite reductions changes $c,d$ by $O(ut),O(ut^2)$. In particular, $\mu$ has absolute error $O(ut^2)$ even though it vanishes under exact centering. The quantities $m,\bar{m}$ have errors $O(ut)$. Since $\phi_2'(d)=e^d-1=O(t^2)$, its propagated and local errors are $O(ut^4)$. Hence $W_*$ and $\bar{m}\mu$ have errors $O(ut^3)$, including the effect of perturbing the averaging weights. The denominator $1+\bar{m}$ is bounded away from zero, so $Q_*=O(t^2)$ with error $O(ut^2)$. The derivative of $\operatorname{log1pmx}(Q_*)$ is $-Q_* /(1+Q_*)=O(t^2)$, yielding $O(ut^4)$ error in this term. The other term has error $O(ut^3)$, preserved by averaging over positions. Division by the stated signal scales proves both relative bounds. At a zero of $N$ the absolute bound still applies.

\paragraph{Polynomial accuracy.}
The reference implementation uses degree-eight Taylor polynomials with the quadratic factor explicit. For $|x|<0.01$ the exponential remainder divided by $x^2$ is bounded by $e^{0.01}0.01^7/9!$. For $|x|<0.005$ the analogous logarithm bound is $0.005^7/[9(1-0.005)]$. Both are below binary64 unit roundoff. Horner evaluation adds $O(ux^2)$ error. Outside these fixed neighborhoods the direct subtractions satisfy this form with constants depending on the cutoffs and domain. For other precisions one must include the remainder in $u$ or increase the degree.

\paragraph{Sensitivity across two scales.}
For fixed base probabilities and encoded responses $z_i$ at scale $t_i$, let $G_i=z_i\odot\nabla_{z_i}N_i/N_i$. The first variation of $q$ under relative perturbations $\epsilon_i$ is
\[
 \delta q=(G_1^\top\epsilon_1-G_2^\top\epsilon_2)/\log(t_1/t_2).
\]
For centered perturbations with identity covariance at each scale, the RMS sensitivity under the same perturbation vector divided by that under independent vectors is
$\|G_1-G_2\|_2/(\|G_1\|_2^2+\|G_2\|_2^2)^{1/2}$ when defined. This follows by squaring the first variation and taking expectations. When both scales share one nonzero multiplicative error, it cancels from $\widehat q-q=(L_{1/16}-L_{1/64})/\log 4$ (where $L_s=\log|\widehat N(s)/N(s)|$). Empirically, however, near-direction log errors for production DeltaPass32 had sample correlations $-0.844$ on Qwen ($8$ pairs) and $0.138$ on Llama ($7$ pairs). Pairwise ordering holds whenever the reference gap $m=q_{\mathrm{near}}-q_{\mathrm{mirror}}$ satisfies $m-|\Delta q_n|-|\Delta q_m|>0$; across all $15$ pairs this margin stayed at least $0.3264$ for DeltaPass32 (max relative gap distortion $62.94\%$) and $0.5508$ for direct Mixed DeltaPass (max distortion $0.86\%$), under both FP64 references.

\subsection{Tests of mixed propagation}\label{app:mixedtests}
\paragraph{Interventions and references.}
We trained rank-16 LoRA adapters (multiplier $32/16$) on all seven projections per layer for 16 AdamW steps with batch size eight, learning rate $10^{-5}$ and zero weight decay. Each run used 128 GSM8K training examples. The 2,048-token panel uses four Qwen2.5-14B-Instruct runs. The 512-token panel uses four new runs per family on Qwen2.5-14B-Instruct and Llama-3.1-8B-Instruct, with the same four training blocks across families. In each panel we used two held-out passages per run and averaged KL over the 64 positions preceding the last token.

We split attention and MLP updates. On each passage base FP64 derivatives estimated the two tangents and the mixed coefficient by centered evaluations at $\pm1/128$. For their Fisher projections $h_a,h_b$ onto the mixed coefficient we normalized $(h_b,-h_a)$ by its largest absolute entry. We excluded zero or nonfinite constructions, coefficients below $1/16$ in absolute value, or residual projections larger than $10^{-5}$ times the mirror projection in absolute value. The mirror negates the MLP coefficient. The natural direction uses $(1,1)$. These are finite-scale probes of near orthogonality. Any surviving cubic term may dominate at a smaller scale.

The 512-token panel used $t=1,1/4,1/16,1/32,1/64$. One excluded direction and its mirror left 230 positive and 60 negative readings, all above the dual-reference noise floor. The largest relative error over the checked $A,C,D$ components (including $D$ from $y+r$) was $0.00826\%$. At $1/64$, Mixed DeltaPass improved over DeltaPass32 on three Qwen and two Llama runs, and over the matched three-response control by six Qwen and three Llama hits across four and three runs. Both methods in Table~\ref{tab:factor} hit every natural and mirror point at this scale. Both FP64 references yield the same decisions.

Across all five scales, DeltaPass32 hit $113/120$ Qwen and $108/110$ Llama readings. All nine misses occurred near orthogonality at $1/32$ or $1/64$. Mixed propagation with direct contrast hit $120/120$ and $110/110$.

\paragraph{Readout and precision.}
In the matched FP32 implementation, the three-response method with either readout gave $2/8$ on Qwen and $4/7$ on Llama. Propagating the mixed channel with two KL evaluations gave $8/8$ and $6/7$. The direct contrast added one Llama hit. On the 2,048-token panel, rounding the three increment channels of the mixed method to BF16 after every layer reduced near hits to $0/8$. Pairing at a layer exit and carrying a mixed response through the layer have the same exact output coordinates at zero leakage, but they perform different arithmetic.

For a smaller-scale test we used twelve random Transformers in FP64 at $2^{-54}$ against 130-decimal-digit endpoints. In a separate FP32 test on the last two layers of Qwen2.5-0.5B we used six updates, two short texts and scale $2^{-20}$ against two FP64 paths. In each test Mixed DeltaPass with direct readout scored $12/12$ and the other three combinations scored $0/12$.

\paragraph{Target sensitivity and automatic differentiation.}
On the two-layer suffix we scaled the six updates by 100 to define unit scale, used a fixed prefix and measured the final token. Across the 12 natural pairs from $1/16$ to $1/256$, RMS sensitivity of $N$ grew by $3.998$--$4.006$ more bits in three-response coordinates than in mixed coordinates (per-run summaries). The shared-to-independent ratio for the mixed exponent was $0.206\%$--$0.724\%$. Four constructed near-orthogonal pairs satisfied the coefficient-range criterion. On these four pairs, a fourth-order expansion from nested FP64 directional derivatives and direct Mixed DeltaPass both scored $4/4$ across all four intermediate scales ($1/4, 1/16, 1/64, 1/256$); at unit scale they scored $3/4$ versus $4/4$, at $1/4096$ they scored $4/4$ versus $0/4$, and at $2^{-16}$ they scored $1/1$ versus $0/1$ with three pairs below the dual-reference noise threshold ($137/140$ observations passed the dual-reference threshold overall).

At the output of the full 14B model, on the first passage of each 512-token run, the median growth of the worst-case relative condition number per halving from $1/16$ to $1/64$ was $1.013$ versus $-0.006$ bits for natural $N$, $2.014$ versus $1.015$ near orthogonality and $0.992$ versus $0.001$ on the mirror (three responses versus mixed). These output perturbations hold $p$ fixed.

\begin{table}[htbp]
\centering
\caption{\textbf{Cost of 24 measurements on A100.} Four Qwen2.5-14B runs, three directions, two scales ($1/16, 1/64$), 512 tokens, one exclusive A100 per run. Hits require all three repetitions to pass (all methods score $20/20$ on the other $20$ points); times sum per-point medians and memory is peak allocated GiB.}
\label{tab:cost}
\small
\setlength{\tabcolsep}{3.2pt}
\begin{tabularx}{.84\linewidth}{@{}Xrrrrr@{}}
\toprule
Method & Near $1/64$ & All $/24$ & Sec. & GiB & vs.\ FP64\\
\midrule
DeltaPass32 & 1/4 & 21/24 & 50.22 & 29.02 & ---\\
Mixed DeltaPass (FP32 linear) & 4/4 & 24/24 & 95.93 & 31.76 & $0.99\times$\\
\rowcolor{dprow}\textbf{Mixed DeltaPass} & \textbf{4/4} & \textbf{24/24} & \textbf{46.32} & \textbf{29.60} & $\mathbf{2.05\times}$\\
Mixed DeltaPass (batched) & 4/4 & 24/24 & 46.33 & 29.70 & $2.05\times$\\
Streaming FP64 & 4/4 & 24/24 & 95.04 & 34.93 & $1.00\times$\\
\bottomrule
\end{tabularx}
\end{table}

\paragraph{Cost and merges.}
Timing reused the four Qwen runs and their first 512-token passage across three directions and two scales ($1/16, 1/64$), rotating method order for three repetitions on an exclusive A100 per run (TF32 disabled). Totals sum per-point median synchronized times from update assembly through the scalar result, excluding direction search, loading and warmup; across all five methods the three-repetition jitter median was $0.13\%$--$0.31\%$. Using DeltaPass's shared three-slice BF16 outer-RTNE kernel (App.~Prop.~\ref{prop:bf16s3}) on each of the four channels, \textbf{Mixed DeltaPass} finishes all $24/24$ points in $46.32$~s ($11.50$--$11.66$~s per run vs.\ $23.56$--$23.92$~s for Streaming FP64; $2.05\times$ faster on $4/4$ runs) and $29.60$~GiB ($15.3\%$ below FP64's $34.93$~GiB), with near-orthogonal $1/64$ median error $0.196\%$ (max $0.228\%$). Batching the four channels into one kernel call matched sequential per-channel evaluation bitwise across all $72$ paired scalars ($46.33$~s, $29.70$~GiB). Ablating the linear kernel back to eager FP32 projections (casting BF16 weights to FP32) spent $79.8\%$ of wall time on SIMT linear projections ($3{,}135.6$ of $3{,}928.0$~ms at near-orthogonal $1/64$, versus $1{,}109.6$~ms with three-slice BF16—a $2.83\times$ linear speedup with non-linear time invariant at $792$--$795$~ms), taking $95.93$~s and $31.76$~GiB with $0.691\%$ median error. Across all eight Qwen and Llama runs ($230$ points, five scales), sequential per-channel three-slice Mixed DeltaPass preserved $230/230$ hits for both readouts ($120/120$ Qwen, $110/110$ Llama; identical hit decisions under both FP64 references) and lowered the 15-pair near-orthogonal median error across $t\in\{1,1/4,1/16,1/32,1/64\}$ to $0.0011\%, 0.0083\%, 0.0350\%, 0.0625\%, 0.1195\%$ (max $0.2959\%$ at $1/64$ with direct readout; $0.3627\%$ median and $5.793\%$ max with two KLs).

For same-task merges we paired the four adapters within each family without reuse and measured each pair on two further passages at $1,1/4,1/16,1/64$. The joint path concatenated the rank-16 factors into rank 32. The mixed path applied both cross terms in Eq.~\eqref{eq:mixedlinear}. DeltaPass32 and FP32-linear Mixed DeltaPass (both readouts) each hit all $16/16$ points per family.

\paragraph{Offline tier selection during a sweep.}
We replayed all $16$ natural, $15$ small-projection and $15$ mirror directions with valid positive-scale measurements. Using DeltaPass32 readings $\widehat N_{1/4}$ and $\widehat N_{1/16}$, the rule selects direct Mixed DeltaPass for $\widehat N_{1/4}\widehat N_{1/16}\le 0$ or $\log_4|\widehat N_{1/4}/\widehat N_{1/16}|\ge 3.5$ when they share a sign. Across the $46$ directions, the rule triggered $20$ upgrades ($15$ small-projection, $3$ natural and $2$ mirror), recovering all $7$ DeltaPass32 misses ($5$ on Qwen and $2$ on Llama across five runs) while $13$ upgrades acted on readings already within tolerance; it retained fast DeltaPass32 on $26/31$ natural or mirror directions ($13/16$ natural, $13/15$ mirror) and on all $8/8$ same-task merge measurements (two passages per adapter pair). Both FP64 references gave identical decisions throughout. Table~\ref{tab:cost} times fixed directions separately.

\subsection{Interventions along the computation}\label{app:stages}

\paragraph{Layer exits.}
On the 92 cases at $t\in\{1/16,1/64\}$ (16 natural, 15 small-projection and 15 mirror per scale) with direct readout, four-pass FP64 reference vectors agree with both independent and DeltaPass64 references within $2.47\times10^{-6}$ relative error.

We intervened on the mixed recurrence at the midpoint alone or after every block. For single changes $a,b$ and mixed change $r$ in FP32, set $y_{64}=a_{64}+b_{64}$, form $j_{32}=\mathrm{FP32}(y_{64}+r_{64})$, then store $\mathrm{FP32}((j_{32})_{64}-y_{64})$ as the incoming mixed response to the next block. The base and single changes agreed bitwise across all three versions of the recurrence. All four methods resolved the 77 cases outside the small-projection $1/64$ comparison. On the remaining 15, the median relative errors were $13.873\%$ for independent propagation, $0.441\%$ for mixed propagation, $0.398\%$ for one recoding and $0.592\%$ for recoding at every exit.

\paragraph{Stage switches.}
We compare the six depth-switch schedules in Fig.~\ref{fig:switch} on the same $15$ inputs. At a switch from joint to mixed propagation we formed $r=j-(a+b)$ in FP32. At the reverse switch we formed $j=(a+b)+r$ in FP32. The midpoint follows block 24 of 48 for Qwen and block 16 of 32 for Llama. The head is the vocabulary projection after the final normalization. The single changes are available in all schedules. Each switch includes its conversion.

With the final normalization and head in mixed arithmetic, carrying mixed propagation through all preceding blocks added five Qwen hits across four runs and three Llama hits across three runs relative to switching after the blocks. With the independent head held fixed, mixed propagation through final normalization added four Qwen hits across three runs and two Llama hits across two runs. All six schedules preserved the sign on every case.

\paragraph{Signed error decomposition.}
Let $N_0$ denote the direct FP64 reference, $N_1$ the FP64 readout on the computed $y,r$ at the reference base probabilities, $N_2$ the same readout with base probabilities formed in FP64 from the FP32 base logits, and $N_3$ the working FP32 result. Then
\[
 N_3-N_0=(N_1-N_0)+(N_2-N_1)+(N_3-N_2).
\]
Equation~\eqref{eq:projecterrors} linearizes the first term. For the offline projection analysis in \S\ref{sec:proj} we used the reference gradients and actual FP32 response errors. On the independent path, $L_r$ had the sign of the measured error in all 15 cases and differed from it by at most $0.810\%$ of $|N_0|$. The two paths in the opening example are the independent and mixed computations for the second passage of the first Llama run. Their signed readings were $-2.57405\times10^{-13}$ and $-1.56342\times10^{-12}$, with reference $-1.55819\times10^{-12}$ nats per position.

\paragraph{Two scales of error.}
Across the $15$ small-projection cases at $t=1/64$, the realized second-order cross term $|e^\top H f|/|N|$ stayed at most $0.003051\%$ under independent FP32 propagation and at most $0.000145\%$ under mixed propagation, while $L_r$ tracked the sign of the measured error on all $15/15$ independent-path cases ($12/15$ under mixed propagation); the deterministic path in Appendix~\ref{app:roundpath} isolates the second-order coupling regime by design.

\end{document}